\documentclass[11pt]{article}

\usepackage{geometry}
\usepackage{microtype}
\usepackage[T1]{fontenc}
\usepackage{lmodern}
\usepackage{parskip}

\usepackage{amsmath}
\usepackage{amssymb}
\usepackage{mathtools}
\usepackage{amsthm}
\usepackage{bm}
\usepackage{dsfont}
\usepackage{mathrsfs}
\newcommand{\optsub}[1]{\if\relax\detokenize{#1}\relax\else,#1\fi}

\newcommand{\bs}{\boldsymbol}
\newcommand{\R}{\mathbb{R}}
\newcommand{\PP}{\mathbb{P}}
\newcommand{\EE}{\mathbb{E}}
\newcommand{\ind}[1]{\mathds{1}\{#1\}}
\newcommand{\intset}[1]{[#1]}                 
\DeclareMathOperator{\Tr}{Tr}                 
\DeclareMathOperator{\rank}{rank}

\DeclareMathOperator*{\argmin}{arg\,min}
\newcommand{\abs}[1]{\lvert #1\rvert}
\DeclareMathOperator{\Diag}{Diag}             
\newcommand{\qk}[1]{q_{#1}}                   
\newcommand{\Zdual}{\bs{Z}}                   
\newcommand{\Id}{\mathbf{I}}                  
\newcommand{\Zero}{\mathbf{0}}                
\newcommand{\Low}{\mathrm{low}}
\newcommand{\Up}{\mathrm{up}}

\newcommand{\ip}[2]{\langle #1,#2\rangle}               
\newcommand{\ipH}[3][\Hk]{\langle #2,#3\rangle_{#1}}    
\newcommand{\norm}[1]{\lVert #1\rVert}
\newcommand{\nuc}[1]{\lVert #1\rVert_{\star}}            
\newcommand{\fro}[1]{\lVert #1\rVert_{F}}                

\newcommand{\Sym}[1]{\mathbb{S}^{#1}}         
\newcommand{\Spsd}[1]{\mathbb{S}_{+}^{#1}}    
\newcommand{\SymOp}[1]{\mathcal{S}(#1)}       
\newcommand{\SpsdOp}[1]{\mathcal{S}_{+}(#1)}  
\newcommand{\StcOp}[1]{\mathcal{S}_{+}^{1}(#1)}  

\newcommand{\X}{\mathcal{X}}                  
\newcommand{\Dn}{\mathcal{D}_{n}}             
\newcommand{\ctr}{m}                          
\newcommand{\tv}{v}                           
\newcommand{\TV}{V}                           

\newcommand{\kernel}{k}                       
\newcommand{\Hk}{\mathcal{H}}                 
\newcommand{\fmap}{\phi}                      
\newcommand{\kvec}{\mathbf{k}}                
\newcommand{\Kmat}{\mathbf{K}}                
\newcommand{\rk}{r}                           
\newcommand{\Vfac}{\mathbf{V}}                
\newcommand{\Phib}{\bs{\Phi}}                 

\newcommand{\RKHSname}{RKHS}                  
\newcommand{\kSoSname}{kSoS}                  
\newcommand{\rkhsel}{\omega}                  
\newcommand{\alphav}{\bs{\alpha}}             
\newcommand{\gfun}[1]{f_{#1}}                 
\newcommand{\gfin}[1]{\tilde{f}_{#1}}         
\newcommand{\lamg}{\lambda_{g}}               
\newcommand{\Aop}{\mathcal{A}}                
\newcommand{\Amat}{\mathbf{A}}                
\newcommand{\ffun}[1]{f_{#1}}                 
\newcommand{\ffin}[1]{\tilde{f}_{#1}}         
\newcommand{\lamone}[1][]{\lambda_{1\optsub{#1}}}  
\newcommand{\lamtwo}[1][]{\lambda_{2\optsub{#1}}}  
\newcommand{\Reg}{\Omega}
\newcommand{\Regf}[1]{\Omega_{#1}}            
\newcommand{\Al}{\Amat_{\Low}}
\newcommand{\Au}{\Amat_{\Up}}
\newcommand{\Aopl}{\Aop_{\Low}}
\newcommand{\Aopu}{\Aop_{\Up}}
\newcommand{\alphal}{\alphav_{\Low}}
\newcommand{\Phil}{\Phib_{\Low}}
\newcommand{\Phiu}{\Phib_{\Up}}

\newcommand{\Chat}{\widehat{C}}               
\newcommand{\mub}{\bs{\mu}}                   
\newcommand{\mut}[2][]{\mu_{#2\optsub{#1}}}   
\newcommand{\muc}{\bar{\mu}}                  
\newcommand{\muw}{\bar{w}}                    
\newcommand{\bfun}{\mathbf{f}}                
\newcommand{\fc}[1]{f_{#1}}                   
\newcommand{\Tmat}{\bs{\Gamma}}               
\newcommand{\Trow}[1]{\bs{\Gamma}_{#1}}       
\newcommand{\Mset}{\mathcal{M}}               
\newcommand{\thet}{\theta}                    
\newcommand{\Thet}{\Theta}                    
\newcommand{\featT}{u}                        
\newcommand{\featv}{\mathbf{u}}               
\newcommand{\ipT}[2]{\langle #1,#2\rangle_{\Thet}}  
\newcommand{\normT}[1]{\lVert #1\rVert_{\Thet}}

\newcommand{\bw}{b}                           
\newcommand{\lampin}{\lambda}                 
\newcommand{\pinball}{\rho_{\tau}}            
\newcommand{\Mtau}{M_{\tau}}                  
\newcommand{\score}{s}                        
\newcommand{\sigt}{\sigma_{t}}                

\newcommand{\sigS}[1]{\sigma^{\Sigma}_{#1}}   
\newcommand{\dcu}[1]{F_{#1}}                  
\newcommand{\dcv}[1]{G_{#1}}                  
\newcommand{\thetk}[1]{\thet^{(#1)}}          
\newcommand{\subg}{\xi}                       
\newcommand{\Thetk}[1]{\Thet_{#1}}            
\newcommand{\Bccp}{\mathcal{B}_{\mathrm{ccp}}} 
\newcommand{\Accp}{\mathcal{A}_{\mathrm{ccp}}} 
\newcommand{\dcg}{g}                          
\newcommand{\dch}{h}                          
\newcommand{\Vsp}{\mathcal{V}}                
\newcommand{\creg}{c_{\Reg}}                  
\newcommand{\Fobj}{F}                         
\newcommand{\Qmaj}{Q}                         
\newcommand{\indT}{\iota_{\Thet}}              
\newcommand{\dimV}{p}                         
\newcommand{\mreg}{m_{\Reg}}                  
\newcommand{\Qk}{Q_{k}}                       
\newcommand{\subgq}{\bs{\zeta}}               
\newcommand{\wk}{\bs{w}}                      
\newcommand{\LipG}{L}                         
\newcommand{\Ik}[1]{I^{t-1}_{#1}}             
\newcommand{\Ikb}[2]{I^{t-1}_{#1,#2}}         
\newcommand{\Ncone}[1]{N_{#1}}                
\newcommand{\thetbar}{\bar{\thet}}            
\newcommand{\thetstar}{\thet^{\star}}         

\newcommand{\thethat}{\hat{\thet}}            
\newcommand{\cnorm}[1]{c_{\mathcal{H}_{#1}}}                        
\newcommand{\Ldens}{p_{\mathrm{max}}}                        
\newcommand{\pdens}{p}                        
\newcommand{\Vmax}{V_{\max}}                  
\newcommand{\Ivset}{I}                        
\newcommand{\Oop}{\mathcal{O}}                
\newcommand{\Oproj}{\mathcal{P}}              
\newcommand{\Sop}{S}                          
\newcommand{\omegabar}{\bar{\rkhsel}}         
\newcommand{\alphabar}{\bar{\alphav}}         
\newcommand{\hw}{q}                           
\newcommand{\uzbar}{\bar{F}_{0}}              
\newcommand{\qa}{\hw_{\alpha}}                
\newcommand{\Egood}{E_{1}}                    
\newcommand{\Eqa}{E_{\alpha}}                 
\newcommand{\Nexc}{N_{\alpha}}                
\newcommand{\rad}{a}                          
\newcommand{\Rad}{\widehat{\mathfrak{R}}_{\Ssamp}} 
\newcommand{\Fcl}{\mathcal{F}}                
\newcommand{\Gcl}{\mathcal{G}}                
\newcommand{\Ssamp}{S}                       
\newcommand{\Scl}{\mathscr{S}}                
\newcommand{\Lcl}{\mathcal{L}}                
\newcommand{\Psig}{\Psi_{\gamma}}             
\newcommand{\Fev}{E_{2}}                      

\newcommand{\nuv}{\bs{\nu}}                   
\newcommand{\loss}{L}                         
\newcommand{\Risk}{\mathcal{R}}               
\newcommand{\crisk}{c}                        
\newcommand{\Riskn}{\widehat{\mathcal{R}}_{n}} 
\newcommand{\Meas}{\mathrm{Meas}(\X)}        
\newcommand{\Rstar}{\Risk^{\star}}            
\newcommand{\mus}{\mub^{\star}}               
\newcommand{\muso}[1]{\mu^{\star}_{#1}}       
\newcommand{\Fmod}{\mathcal{F}}               
\newcommand{\Rmod}{\Risk^{\star}_{\Fmod}}       
\newcommand{\Cstar}{C^{\star}}                
\newcommand{\wstar}{w^{\star}}                
\newcommand{\wmin}{w_{\min}}                  
\newcommand{\pmin}{p_{\min}}                  
\newcommand{\covs}{\alpha^{\star}}               
\newcommand{\covh}{\hat{\alpha}_{n}}               
\newcommand{\Lone}{L_{1}(P_X)}                

\usepackage{graphicx}
\usepackage{booktabs}
\usepackage{subcaption}
\usepackage{xcolor}

\usepackage[authoryear,round]{natbib}
\usepackage{etoc}

\usepackage{hyperref}
\usepackage[capitalize,noabbrev]{cleveref}



\theoremstyle{plain}
\newtheorem{theorem}{Theorem}
\newtheorem{proposition}[theorem]{Proposition}
\newtheorem{lemma}[theorem]{Lemma}
\newtheorem{corollary}[theorem]{Corollary}

\theoremstyle{definition}

\newtheorem{assumption}[theorem]{Assumption}
\theoremstyle{remark}
\newtheorem{remark}[theorem]{Remark}

\crefname{assumption}{Assumption}{Assumptions}

\title{Non-crossing prediction intervals with kernel sum-of-squares}
\author{%
Louis Allain\\
  Safran Tech, CREST\\
  \texttt{louis.allain@safrangroup.com}
  \and
  Sébastien Da Veiga\\
  CREST, CNRS, ENSAI\\
  \texttt{sebastien.da-veiga@ensai.fr}
}
\date{\today}

\begin{document}
\etocdepthtag.toc{mainpart}
\maketitle

\begin{abstract}
  Prediction intervals should cover the response at a desired level while remaining as narrow as possible.
  Existing approaches either target coverage through a relaxed loss, at the risk of crossing intervals, or through hard constraints, at the cost of full coverage or an extra calibration step.
  In this work, we introduce a kernel sum-of-squares framework that guarantees non-crossing intervals by design, covering both centered intervals around a given point prediction and a new non-centered model.
  Within this framework, we formulate both a soft-regularized and a hard-constrained learning problem as difference-of-convex programs, solvable via the concave-convex procedure.
  Although standard convergence theory for the concave-convex procedure does not apply directly, we exploit the structure of our formulations to prove convergence to a stationary point of the original problems.
  We further establish out-of-sample coverage guarantees without requiring any calibration set: training-conditional coverage for the hard-constrained problem, and asymptotic conditional coverage up to a bias for the soft-regularized one.
  Finally, we derive dual formulations to scale both problems to larger samples and propose a hyperparameter selection criterion targeting adaptivity. Experiments on synthetic and real-world datasets confirm that our methods achieve competitive coverage with narrower, non-crossing intervals.
\end{abstract}

\section{Introduction}
\label{sec:introduction}

Machine learning models now drive decisions in high-stakes applications, from autonomous driving and medicine to manufacturing and forecasting.
Such decisions must come with a reliable measure of uncertainty.
In regression, where a response $Y\in\R$ is predicted from an input $X\in\X$, this measure takes the form of a prediction interval $[\ell(X),u(X)]$, which should meet three requirements.
It should achieve \emph{coverage}: for a user-defined level $1-\alpha$, $\PP\bigl(Y\in[\ell(X),u(X)]\bigr)\ge1-\alpha$.
It should also be \emph{informative}, that is, as narrow as possible.
Finally, it should be \emph{adaptive}: wide where the data are noisy, and narrow elsewhere.
These last two requirements are distinct, since the narrowest intervals may sacrifice coverage in noisy regions to stay narrow in the others.

The classical approach estimates the conditional quantiles of orders $\alpha/2$ and $1-\alpha/2$, and inherits from quantile regression its simplicity and asymptotic coverage \citep{koenker1978regression}.
However, the resulting intervals are equally-tailed: they leave $\alpha/2$ of the probability in each tail, whereas, for skewed noise, the narrowest interval with the same coverage leaves more in the longer one \citep{zhu2019hdi,pouplin2024relaxed}.
Moreover, the two quantiles, estimated separately, may cross.
Alternatively, learning all quantiles jointly and selecting the narrowest pair \citep{tagasovska2019single} is costly, and this selection may degrade coverage at test time as pointed out by \citet{pouplin2024relaxed}.
This calls for learning problems that do not rely on quantile estimation, in which informativeness is targeted by minimizing the mean width, and coverage either through the loss or through hard constraints.

Coverage was first targeted through the loss with an empirical estimate of the coverage \citep{khosravi2011lower,pearce2018high,salem2020prediction}, which is non-differentiable and thus hard to optimize.
\citet{pouplin2024relaxed} instead apply the pinball loss to the product of the distances to the two endpoints, with a mean width regularization.
This removes the median-centering constraint of quantile regression to yield more informative intervals, but these are no longer centered around a point prediction.
Since the loss is symmetric in the two endpoints, the learned functions may also cross, and the interval is recovered by their pointwise minimum and maximum, which exhibits non-smoothness at every crossing point.
Finally, their coverage result only holds in-sample and requires several realizations of $Y$ at the same input.
The Tube loss of \citet{anand2026tube} penalizes responses outside the interval as the pinball loss does, and those inside it according to their side of a split point set by a parameter $r$.
It is however discontinuous at this point unless $r=1/2$, and $r$ strongly affects the results while coverage is only guaranteed after a calibration step.
Here, we build on the loss of \citet{pouplin2024relaxed}, but make the intervals non-crossing by design, so that the endpoints keep the regularity of the model and centering becomes a choice of parametrization rather than a constraint.
Without any calibration, our intervals achieve asymptotic conditional coverage, that is, coverage at each input, asymptotically, up to a bias induced by the width penalty.
Such a conditional guarantee requires distributional assumptions, since it is out of reach in finite samples without them \citep{vovk2012conditional,foygelbarber2021limits}.

Hard constraints instead enforce the desired coverage on the training data while minimizing the mean width, at the cost of a non-convex problem.
\citet{liang2022universal,allain2025scalable,allain2026asymmetric} circumvent this by targeting $100\%$ coverage on the training data, and then bring the coverage down to the desired level with a custom \citep{liang2022universal} or conformal \citep{allain2025scalable,allain2026asymmetric} calibration step.
Their intervals are non-crossing by design, but unfortunately full coverage makes them sensitive to outliers, which such $100\%$ intervals must contain.
Recently in the multi-output setting, \citet{braun2026minimum} target the desired level directly and show that their problem is a difference-of-convex (DC) program. But the convergence of their optimization algorithm is not established, and their coverage ultimately relies on conformal calibration.
Here, we relax the full coverage constraint of \citet{allain2026asymmetric} in the same way and, without any calibration, obtain training-conditional coverage \citep{vovk2012conditional,bian2023training} at level $1-\alpha$, up to a vanishing term: with high probability over the training data, the intervals cover new observations at the desired level.
Like those of quantile regression, our guarantees are not exact for a finite sample.
When exact finite-sample guarantees are needed, any of these methods, ours included, can be wrapped in conformal prediction \citep{vovk2005algorithmic,angelopoulos2026theoretical}, at the cost of a calibration set or of additional computation.

On the other hand, following \citet{liang2022universal,allain2025scalable,allain2026asymmetric}, we obtain non-crossing by design from the kernel sum-of-squares (kSoS) framework \citep{marteauferey2020nonparametric}.
Such kSoS functions are non-negative everywhere by construction, while keeping the expressiveness and finite-dimensional representation of kernel methods.
Modeling the intervals with non-negative kSoS functions leads to two types of intervals.
\emph{Centered intervals} \citep{allain2026asymmetric} are built from two deviations, below and above a given point prediction.
\emph{Non-centered intervals}, which we introduce in this paper, are built from a single kSoS width above a learned lower bound, and no longer depend on the quality of a given predictive model.
Since these models are linear in their parameters, the DC structure of the loss and of the constraint carries over to all our learning problems, which we solve with the concave-convex procedure (CCP).
Although the standard CCP convergence theory of \citet{lanckriet2009convergence} does not apply directly to these problems, their structure allows us to prove that the iterates actually converge to a stationary point.

Our contributions are as follows:
\begin{itemize}
  \item We propose soft-regularized and hard-constrained formulations for both centered and non-centered intervals, all non-crossing by design.
  \item We show that all four problems are DC programs, and exploit their structure to prove that their CCP iterates converge to a stationary point, although the standard CCP convergence theory does not apply directly.
  \item Without any calibration set, we derive out-of-sample coverage guarantees: training-conditional coverage at level $1-\alpha$, up to a vanishing term, for the hard-constrained problems, and asymptotic conditional coverage up to a bias for the soft-regularized ones.
  \item For practical use, we derive dual formulations, which scale to larger samples, and select the kernel lengthscales to target adaptivity, the third requirement of a good prediction interval, with the criterion of \citet{allain2026asymmetric}.
\end{itemize}

\Cref{sec:intervals} presents the two interval types and the two learning problems, and proves our convergence and coverage results.
\Cref{sec:implementation} derives the dual problems we solve in practice and presents the hyperparameter selection criterion we adopt.
\Cref{sec:experiments} reports numerical experiments for hard-constrained and soft-regularized learning problems on several practical test cases.

\section{Non-crossing prediction intervals with kernel sum-of-squares}
\label{sec:intervals}

Throughout the paper, we observe a sample $\Dn=\{(x_i,y_i)\}_{i\in\intset{n}}$ of $n$ i.i.d.\ draws of a random pair $(X,Y)$ with distribution $P$ on $\X\times\R$, where $\intset{n}=\{1,\ldots,n\}$, from which we learn a prediction interval $\Chat(x)$ for every $x\in\X$.
We consider two types of intervals, both built from two functions $f_{\Low}$ and $f_{\Up}$:
\begin{equation*}
  \Chat(x)=\bigl[\ctr(x)-f_{\Low}(x),\ \ctr(x)+f_{\Up}(x)\bigr]
  \qquad\text{and}\qquad
  \Chat(x)=\bigl[f_{\Low}(x),\ f_{\Low}(x)+f_{\Up}(x)\bigr].
\end{equation*}
In \emph{centered intervals} (left), $\ctr:\X\to\R$ is a given point prediction, typically a mean model learned beforehand, and $f_{\Low},f_{\Up}:\X\to[0,+\infty)$ are the non-negative deviations below and above it.
In \emph{non-centered intervals} (right), $f_{\Low}:\X\to\R$ is a real-valued lower bound and $f_{\Up}:\X\to[0,+\infty)$ is the non-negative width of the interval.

Centered intervals, introduced by \citet{allain2026asymmetric}, always contain the point prediction and can be asymmetric around it.
They thus quantify the uncertainty around the prediction itself, which is valuable when a point prediction is needed for decision making.
Non-centered intervals require no point prediction, which makes the model simpler: a poor mean model can no longer affect the intervals, and a single non-negative function is learned instead of two, which is usually cheaper.
Both types actually fit into a single model: we can write each interval around a center $\ctr$, with $\ctr\equiv0$ for non-centered intervals, as
\begin{equation}
  \label{eq:interval}
  \Chat(x)=\bigl[\ctr(x)+\mut{1}(x),\ \ctr(x)+\mut{2}(x)\bigr],
\end{equation}
where $(\mut{1},\mut{2})=(-f_{\Low},f_{\Up})$ for centered intervals and $(\mut{1},\mut{2})=(f_{\Low},f_{\Low}+f_{\Up})$ for non-centered ones.
Then $Y\in\Chat(X)$ if and only if the new target $\TV=Y-\ctr(X)$ lies in $[\mut{1}(X),\mut{2}(X)]$, and on the sample, the targets are $\tv_i=y_i-\ctr(x_i)$, for $i\in\intset{n}$.
The rest of this section thus builds learning problems on \Cref{eq:interval}, regardless of the interval type.

\subsection{Learning problems and their difference-of-convex structure}
\label{sec:problems}

To model the non-negative functions, we use the kernel sum-of-squares (\kSoSname{}) framework of \citet{marteauferey2020nonparametric}, and the real-valued lower bound is modeled with standard kernel methods.
We write $\Sym{\rk}$ for the set of real symmetric matrices of size $\rk$ and $\Spsd{\rk}\subset\Sym{\rk}$ for the positive semi-definite (PSD) ones.
For a real Hilbert space $\Hk$, $\SymOp{\Hk}$ denotes the set of bounded self-adjoint operators on $\Hk$, $\SpsdOp{\Hk}$ the PSD ones and $\StcOp{\Hk}$ the trace-class ones.
We write $\nuc{\cdot}$ for the nuclear norm and $\fro{\cdot}$ for the Frobenius norm, of both matrices and operators.
Let $\kernel:\X\times\X\to\R$ be a symmetric positive semi-definite kernel, with reproducing kernel Hilbert space (\RKHSname{}) $\Hk$ and canonical feature map $\fmap:\X\to\Hk$.
Real-valued functions are parametrized by $\rkhsel\in\Hk$ and non-negative functions by a PSD operator $\Aop\in\SpsdOp{\Hk}$, with their usual regularizations, weighted by $\lamg,\lamone,\lamtwo>0$:
\begin{equation}
  \label{eq:inf-fun}
  \begin{aligned}
    \gfun{\rkhsel}(x) &= \ipH{\fmap(x)}{\rkhsel}, &\qquad \Regf{\rkhsel} &= \lamg\norm{\rkhsel}_{\Hk}^{2},\\
    \ffun{\Aop}(x) &= \ipH{\fmap(x)}{\Aop\fmap(x)}, & \Regf{\Aop} &= \lamone\nuc{\Aop}+\lamtwo\fro{\Aop}^{2}.
  \end{aligned}
\end{equation}
Since $\Aop$ is PSD, $\ffun{\Aop}(x)\ge0$ for every $x\in\X$, so non-negativity holds everywhere by construction.
Each interval involves two functions, each with its own kernel, indexed by $\Low$ and $\Up$.
Every object then carries the subscript of its kernel, $\bullet\in\{\Low,\Up\}$, for instance $\kernel_{\bullet}$, $\Hk_{\bullet}$ and $\lamone[\bullet]$.
For centered intervals, the two deviations are \kSoSname{} functions, with parameters $\Aopl\in\SpsdOp{\Hk_{\Low}}$ and $\Aopu\in\SpsdOp{\Hk_{\Up}}$.
For non-centered intervals, the lower bound is an \RKHSname{} function, with parameter $\rkhsel_{\Low}\in\Hk_{\Low}$, and the width is a \kSoSname{} function, with parameter $\Aopu\in\SpsdOp{\Hk_{\Up}}$:
\begin{equation*}
  \begin{aligned}
    \mut{1}(x)&=-\ffun{\Aopl}(x),\\
    \mut{2}(x)&=\ffun{\Aopu}(x),
  \end{aligned}
  \qquad\qquad
  \begin{aligned}
    \mut{1}(x)&=\gfun{\rkhsel_{\Low}}(x),\\
    \mut{2}(x)&=\gfun{\rkhsel_{\Low}}(x)+\ffun{\Aopu}(x).
  \end{aligned}
\end{equation*}
In both cases, the interval width $\mut{2}-\mut{1}$ is a \kSoSname{} function or a sum of two, so both interval types are non-crossing by design.
The interval is regularized by the sum of the regularizations \eqref{eq:inf-fun} of its two functions, and its endpoints are linear in their parameters, which will be key to keep the DC structure of our problems.

We now introduce two learning problems for these intervals, which apply to both interval types and only differ in how they target coverage.
In both, informativeness is measured by the mean width of the intervals on the sample, weighted by $\bw>0$, and $\Reg$ denotes the sum of the regularizations in \Cref{eq:inf-fun} of the two functions of the interval.
The infima are taken over the parameters of these two functions, $(\Aopl,\Aopu)$ for centered intervals and $(\rkhsel_{\Low},\Aopu)$ for non-centered ones.

With a \emph{soft regularization}, following \citet{pouplin2024relaxed}, let $\lampin>0$ be the weight of the coverage term, $\tau=1-\alpha$, and $\pinball(z)=\max\bigl(\tau z,(\tau-1)z\bigr)$ the pinball loss.
The soft-regularized problem reads
\begin{equation}
  \label{eq:pb-soft}
  \inf\quad
  \frac{\bw}{n}\sum_{i=1}^{n}\bigl(\mut{2}(x_i)-\mut{1}(x_i)\bigr)
  +\frac{\lampin}{n}\sum_{i=1}^{n}\pinball\Bigl(\bigl(\tv_i-\mut{1}(x_i)\bigr)\bigl(\tv_i-\mut{2}(x_i)\bigr)\Bigr)
  +\Reg,
\end{equation}
where the product $(\tv-\mut{1}(x))(\tv-\mut{2}(x))$ is non-positive if and only if $\tv\in[\mut{1}(x),\mut{2}(x)]$ when the intervals do not cross.

With a \emph{hard constraint}, we apply the relaxation of \citet{braun2026minimum} to the full-coverage problem of \citet{allain2026asymmetric}: instead of all sample points, the intervals only need to cover a fraction $1-\alpha$ of them.
Let $t=\lfloor\alpha n\rfloor+1$, and let $\sigt$ denote the $t$-th largest value of a finite multiset.
The hard-constrained problem reads
\begin{equation}
  \label{eq:pb-hard}
  \inf\quad
  \frac{\bw}{n}\sum_{i=1}^{n}\bigl(\mut{2}(x_i)-\mut{1}(x_i)\bigr)+\Reg
  \qquad\mathrm{s.t.}\qquad
  \sigt\Bigl(\bigl(\max\bigl(\mut[\thet]{1}(x_i)-\tv_i,\ \tv_i-\mut[\thet]{2}(x_i)\bigr)\bigr)_{i\in\intset{n}}\Bigr)\le 0,
\end{equation}
with the score $\score(x,\tv)=\max\bigl(\mut{1}(x)-\tv,\ \tv-\mut{2}(x)\bigr)$, which is non-positive if and only if $\tv\in[\mut{1}(x),\mut{2}(x)]$.
The constraint allows at most $t-1=\lfloor\alpha n\rfloor$ positive scores, so that $\frac{1}{n}\sum_{i=1}^{n}\ind{\score(x_i,\tv_i)\le0}\ge1-\frac{\lfloor\alpha n\rfloor}{n}\ge1-\alpha$.
The coverage on the sample is thus at least $1-\alpha$ instead of the full coverage of \citet{allain2026asymmetric}.

Interestingly, both problems share a similar structure, along three points: they admit a finite-dimensional representation, they write as difference-of-convex problems and they can be solved using the concave-convex procedure.

First, both problems admit a finite-dimensional representation. As stated, Problems~\eqref{eq:pb-soft} and \eqref{eq:pb-hard} are optimized over functions of \RKHSname{}s and over operators, and are thus intractable in practice.
However, their objective and constraint depend on these functions only through their values on the sample, so that a representer theorem applies.
For a kernel $\kernel$, let $\Kmat\in\Spsd{n}$ be the kernel matrix, $[\Kmat]_{ij}=\kernel(x_i,x_j)$, and $\kvec(x)=\bigl(\kernel(x_1,x),\ldots,\kernel(x_n,x)\bigr)^{\top}\in\R^{n}$ the kernel vector at $x\in\X$.
Let $\Kmat=\Vfac^{\top}\Vfac$, with $\Vfac\in\R^{\rk\times n}$ and $\rk=\rank(\Kmat)$, and define the empirical feature map $\Phib(x)=(\Vfac\Vfac^{\top})^{-1}\Vfac\,\kvec(x)\in\R^{\rk}$.
The finite-dimensional functions, parameterized by $\alphav\in\R^{\rk}$ and $\Amat\in\Spsd{\rk}$, are
\begin{equation}
  \label{eq:fin-fun}
  \begin{aligned}
    \gfin{\alphav}(x) &= \Phib(x)^{\top}\alphav, &\qquad \Regf{\alphav} &= \lamg\norm{\alphav}_{2}^{2},\\
    \ffin{\Amat}(x) &= \Phib(x)^{\top}\Amat\,\Phib(x), & \Regf{\Amat} &= \lamone\nuc{\Amat}+\lamtwo\fro{\Amat}^{2}.
  \end{aligned}
\end{equation}

\begin{theorem}[Representer theorem]
  \label{thm:representer}
  For both interval types, Problem~\eqref{eq:pb-soft} admits a solution, and so does Problem~\eqref{eq:pb-hard} if its feasible set is non-empty, whose functions have the finite-dimensional form of \Cref{eq:fin-fun}: each \RKHSname{} function is $\gfin{\alphav}$ with $\alphav\in\R^{\rk}$, and each \kSoSname{} function is $\ffin{\Amat}$ with $\Amat\in\Spsd{\rk}$, built on its own kernel.
\end{theorem}
\citet{marteauferey2020nonparametric} proved this result for a single \kSoSname{} function, and \citet{allain2026joint} extended it to several \RKHSname{} and \kSoSname{} functions learned jointly.
The proof for our problems, which builds on the latter, is given in \cref{app:representer}.
We thus gather the parameters of the two finite-dimensional functions of the interval in $\thet\in\Thet$, with
\begin{equation*}
  \begin{aligned}
    \thet&=(\Al,\Au)\in\Thet=\Spsd{\rk_{\Low}}\times\Spsd{\rk_{\Up}} &\quad&\text{(centered)},\\
    \thet&=(\alphal,\Au)\in\Thet=\R^{\rk_{\Low}}\times\Spsd{\rk_{\Up}} &&\text{(non-centered)},
  \end{aligned}
\end{equation*}
and write $\mut[\thet]{1}$, $\mut[\thet]{2}$, $\score_{\thet}$ and $\Reg(\thet)$ for the corresponding endpoints, score and regularization.
The parameters are compared with the usual inner product $\ipT{\cdot}{\cdot}$ on this product space, built from the Euclidean inner product on vectors and the Frobenius inner product on matrices, and $\normT{\cdot}$ denotes the induced norm.
By \cref{thm:representer}, both problems can be solved over $\thet\in\Thet$ without loss of optimality, and from now on Problems~\eqref{eq:pb-soft} and \eqref{eq:pb-hard} will denote these finite-dimensional problems.

Second, both problems are difference-of-convex programs. The finite-dimensional problems are tractable, but still non-convex. They are, however, difference-of-convex (DC) programs, which minimize a difference of two convex functions, possibly under a constraint of the same form, and whose structure can be exploited.
Let $\Vsp$ be the space obtained by replacing the PSD cones by the symmetric matrices in the definition of $\Thet$, equipped with this inner product, so that the convex functions below, and their subgradients, are defined on a whole vector space.
We consider DC programs of the form
\begin{equation}
  \label{eq:dc-program}
  \inf_{\thet\in\Thet}\quad\dcu{0}(\thet)-\dcv{0}(\thet)
  \qquad\mathrm{s.t.}\qquad
  \dcu{1}(\thet)-\dcv{1}(\thet)\le0,
\end{equation}
where $\dcu{0},\dcv{0},\dcu{1},\dcv{1}:\Vsp\to\R$ are convex, but not necessarily differentiable.
This form covers both a DC objective without constraint ($\dcu{1}=\dcv{1}=0$) and a convex objective with a DC constraint ($\dcv{0}=0$), which are the cases of Problems~\eqref{eq:pb-soft} and \eqref{eq:pb-hard}, respectively, as we show below.

The key ingredient is that both function types are linear in their parameter, so that the endpoints $\mut[\thet]{1}(x)$ and $\mut[\thet]{2}(x)$ are linear in $\thet$ for every $x\in\X$.
Moreover, the matrices in $\Thet$ are PSD, so their nuclear norm equals their trace, which makes $\Reg$ convex and differentiable.

For the \emph{soft-regularized problem}, the argument of the pinball loss is a difference of two convex quadratic functions of $\thet$, since $(\tv-\mut[\thet]{1}(x))(\tv-\mut[\thet]{2}(x))=\dcg_{\thet}(x,\tv)-\dch_{\thet}(x,\tv)$, with $\dcg_{\thet}(x,\tv)=\tfrac14(2\tv-\mut[\thet]{1}(x)-\mut[\thet]{2}(x))^{2}$ and $\dch_{\thet}(x,\tv)=\tfrac14(\mut[\thet]{2}(x)-\mut[\thet]{1}(x))^{2}$.
Combined with the identity $\pinball(a-b)=\max(a,b)-\bigl(\tau b+(1-\tau)a\bigr)$, for $a,b\in\R$, this writes Problem~\eqref{eq:pb-soft} in the form of \Cref{eq:dc-program}, with $\dcu{1}=\dcv{1}=0$ and
\begin{equation*}
  \begin{aligned}
    \dcu{0}(\thet)&=\frac{\bw}{n}\sum_{i=1}^{n}\bigl(\mut[\thet]{2}(x_i)-\mut[\thet]{1}(x_i)\bigr)+\frac{\lampin}{n}\sum_{i=1}^{n}\max\bigl(\dcg_{\thet}(x_i,\tv_i),\ \dch_{\thet}(x_i,\tv_i)\bigr)+\Reg(\thet),\\
    \dcv{0}(\thet)&=\frac{\lampin}{n}\sum_{i=1}^{n}\Bigl(\tau\,\dch_{\thet}(x_i,\tv_i)+(1-\tau)\,\dcg_{\thet}(x_i,\tv_i)\Bigr).
  \end{aligned}
\end{equation*}
The convex part $\dcu{0}$ is not differentiable, because of the maximum, whereas $\dcv{0}$ is quadratic in $\thet$, and thus differentiable.

For the \emph{hard-constrained problem} and $i\in\intset{n}$, the score $\score_{\thet}(x_i,\tv_i)=\max\bigl(\mut[\thet]{1}(x_i)-\tv_i,\ \tv_i-\mut[\thet]{2}(x_i)\bigr)$ is a maximum of two affine functions of $\thet$, and is thus convex in $\thet$. For $s\in\mathbb{R}^n$, we let $s_{(1)}\ge\dots\ge s_{(n)}$ be its entries sorted in nonincreasing order, repeated according to multiplicity and for $k\in\{0,\dots,n\}$, we denote the sum of the $t$-th largest values as $\sigS{k}(s)=\sum_{j\le k}s_{(j)}=\max_{|I|=k}\sum_{i\in I}s_i$ (so $\sigS{0}=0$).
As noted by \citet{braun2026minimum}, the $t$-th largest value is the difference of two such sums, $\sigt(s)=s_{(t)}=\sigS{t}(s)-\sigS{t-1}(s)$, and the sum of the $k$ largest values of convex functions is convex.
Problem~\eqref{eq:pb-hard} is thus of the form of \Cref{eq:dc-program}, with $\dcv{0}=0$ and
\begin{equation*}
  \begin{gathered}
    \dcu{0}(\thet)=\frac{\bw}{n}\sum_{i=1}^{n}\bigl(\mut[\thet]{2}(x_i)-\mut[\thet]{1}(x_i)\bigr)+\Reg(\thet),\\
    \dcu{1}(\thet)=\sigS{t}\bigl(\bigl(\score_{\thet}(x_i,\tv_i)\bigr)_{ i\in\intset{n}}\bigr),
    \qquad
    \dcv{1}(\thet)=\sigS{t-1}\bigl(\bigl(\score_{\thet}(x_i,\tv_i)\bigr)_{ i\in\intset{n}}\bigr).
  \end{gathered}
\end{equation*}
The objective $\dcu{0}$ is convex and differentiable, whereas $\dcu{1}$ and $\dcv{1}$ are convex but not differentiable.

Finally, both problems can be solved with the concave-convex procedure (CCP) of \citet{yuille2003concave}, a simpler alternative to the DC algorithm of \citet{phamdinh1997convex}, derived directly from a majorization argument.
The CCP linearizes the concave parts $-\dcv{0}$ and $-\dcv{1}$ of Equation~\eqref{eq:dc-program} along the iterates.
Starting from a feasible $\thetk{0}\in\Thet$, it builds a sequence $(\thetk{k})_{k\ge0}$ as follows.
Since $\dcv{j}$ is convex and finite on $\Vsp$, it is subdifferentiable at the current iterate $\thetk{k}$, and for any subgradient $\subg_{j}^{(k)}\in\partial\dcv{j}(\thetk{k})$, convexity gives $\dcv{j}(\thet)\ge\dcv{j}(\thetk{k})+\ipT{\subg_{j}^{(k)}}{\thet-\thetk{k}}$ for all $\thet\in\Thet$.
Replacing $\dcv{j}$ by this linear lower bound gives, for $j\in\{0,1\}$, the convex function
\begin{equation*}
  \Qmaj_{j}(\thet;\thetk{k})=\dcu{j}(\thet)-\dcv{j}(\thetk{k})-\ipT{\subg_{j}^{(k)}}{\thet-\thetk{k}},
\end{equation*}
which majorizes $\dcu{j}-\dcv{j}$ on $\Thet$ and coincides with it at $\thetk{k}$.
The CCP then solves the convex subproblem
\begin{equation}
  \label{eq:ccp}
  \thetk{k+1}\in\argmin_{\thet\in\Thet}\quad\Qmaj_{0}(\thet;\thetk{k})
  \qquad\mathrm{s.t.}\qquad
  \Qmaj_{1}(\thet;\thetk{k})\le0.
\end{equation}
Its feasible set is a convex inner approximation of the feasible set of Equation~\eqref{eq:dc-program} that contains $\thetk{k}$, so all iterates remain feasible.
Moreover, the CCP is a majorization-minimization algorithm, so the objective is non-increasing along the iterates: $\dcu{0}(\thetk{k+1})-\dcv{0}(\thetk{k+1})\le\Qmaj_{0}(\thetk{k+1};\thetk{k})\le\Qmaj_{0}(\thetk{k};\thetk{k})=\dcu{0}(\thetk{k})-\dcv{0}(\thetk{k})$.

For the \emph{soft-regularized problem}, there is no constraint, and only the objective is linearized.
Since $\dcv{0}$ is differentiable, its only subgradient at $\thetk{k}$ is its gradient $\nabla\dcv{0}(\thetk{k})$, and, dropping the terms that do not depend on $\thet$, the CCP subproblem \eqref{eq:ccp} reads
\begin{equation}
  \label{eq:ccp-soft}
  \thetk{k+1}=\Accp(\thetk{k})\in\argmin_{\thet\in\Thet}\quad\dcu{0}(\thet)-\ipT{\nabla\dcv{0}(\thetk{k})}{\thet},
\end{equation}
where the notation $\Accp$ follows \citet[Section~4]{lanckriet2009convergence}.

For the \emph{hard-constrained problem}, the concave part of the objective vanishes, and only the constraint is linearized.
Since $\dcv{1}$ is not differentiable, we take one subgradient $\subg_{1}^{(k)}\in\partial\dcv{1}(\thetk{k})$, and the CCP subproblem \eqref{eq:ccp} reads
\begin{equation}
  \label{eq:ccp-hard}
  \thetk{k+1}=\Bccp(\thetk{k})\in\argmin_{\thet\in\Thet}\quad\dcu{0}(\thet)
  \quad\mathrm{s.t.}\quad
  \dcu{1}(\thet)-\dcv{1}(\thetk{k})-\ipT{\subg_{1}^{(k)}}{\thet-\thetk{k}}\le0,
\end{equation}
where the notation $\Bccp$ follows \citet[Section~4.1]{lanckriet2009convergence}.

For both problems and both interval types, each CCP iteration thus amounts to solving a convex problem, along which the iterates remain feasible and the objective is non-increasing.
This does not guarantee, however, that the iterates themselves converge, which we study in \cref{sec:guarantees}.

\subsection{Convergence and coverage guarantees}
\label{sec:guarantees}

This section gathers our main theoretical results: for each problem, we establish the convergence of the CCP iterates and out-of-sample coverage guarantees, for both interval types.

First, a non-increasing objective does not, by itself, make the CCP iterates converge, and the general theory of \citet{lanckriet2009convergence} does not apply here: it requires some of the functions $\dcu{j}$ and $\dcv{j}$ to be differentiable, whereas $\dcu{0}$ is not for the soft-regularized problem and $\dcv{1}$ is not for the hard-constrained one.
We show that the specific structure of our problems nonetheless yields the convergence of the whole sequence of iterates to a stationary point of the original DC problem.
Our convergence results hold under the following two general assumptions.

\begin{assumption}[Regularization]
  \label{ass:reg}
  $\Reg$ is a semi-algebraic, differentiable and $\mreg$-strongly convex function on $\Thet$, for some $\mreg>0$, and there exists $\creg>0$ such that $\normT{\thet}^{2}\le\creg\,\Reg(\thet)$ for all $\thet\in\Thet$.
\end{assumption}

\begin{assumption}[Finite dimension]
  \label{ass:finite-dim}
  $\Thet$ is a semi-algebraic closed convex cone, contained in a finite-dimensional space $\Vsp\subset\R^{\dimV}$, for some $\dimV\in\mathbb{N}$, equipped with the inner product $\ipT{\cdot}{\cdot}$.
\end{assumption}

For both interval types, our regularization satisfies \Cref{ass:reg} as soon as $\lamg,\lamtwo>0$ and \Cref{ass:finite-dim} because $\Thet$ is built from Euclidean spaces and cones of PSD matrices.

For the \emph{soft-regularized problem}, under \cref{ass:reg,ass:finite-dim}, the objective of Problem~\eqref{eq:pb-soft} is semi-algebraic, which allows us to show that the whole sequence of iterates converges, using the framework of \citet{attouch2013convergence}, without any assumption on the kernels.

\begin{theorem}[Convergence of CCP iterates for the soft-regularized problem]
  \label{thm:convergence-soft}
  Assume \cref{ass:reg,ass:finite-dim}, and let $\thetk{0}\in\Thet$.
  Then the sequence of CCP iterates $(\thetk{k})_{k\ge0}$ defined by $\thetk{k+1}=\Accp(\thetk{k})$ converges to a point $\thethat\in\Thet$, which is a stationary point of Problem~\eqref{eq:pb-soft}, for both interval types.
\end{theorem}

An important observation is that, even when it applies, the general theory of \citet{lanckriet2009convergence} only guarantees that the limit points of the iterates are stationary, whereas our \cref{thm:convergence-soft} ensures that the whole sequence converges. The proof, given in \cref{app:convergence-soft}, actually relies on the structure induced by \cref{ass:reg,ass:finite-dim}, which our problems satisfy at no cost.

For the \emph{hard-constrained problem}, the CCP subproblem~\eqref{eq:ccp-hard} depends on the current iterate only through the chosen subgradient, which can be taken among finitely many values. But interestingly, with a specific choice of subgradient, we can show convergence in a finite number of iterations, provided that the constraints of the CCP subproblems are qualified, which requires the following additional assumption.

\begin{assumption}[Normalized Mat\'ern kernels on a compact domain]
  \label{ass:kernel}
  The input space $\X\subset\R^{d}$ is compact, and $\kernel_{\Low}$ and $\kernel_{\Up}$ are Mat\'ern kernels normalized so that $\kernel_{\Low}(x,x)=\kernel_{\Up}(x,x)=1$ for all $x\in\X$.
\end{assumption}

This assumption provides a strictly feasible point for every CCP subproblem, and thus the qualification of their constraints.
It may look restrictive, but Mat\'ern kernels are among the most widely used kernels in practice, and their smoothness parameter makes them very versatile.

\begin{theorem}[Convergence of CCP iterates for the hard-constrained problem]
  \label{thm:convergence-hard}
  Let $t\ge2$, assume \cref{ass:reg,ass:finite-dim,ass:kernel}, and let $\thetk{0}\in\Thet$ be feasible for Problem~\eqref{eq:pb-hard}.
  Then the sequence of CCP iterates $(\thetk{k})_{k\ge0}$ defined by $\thetk{k+1}=\Bccp(\thetk{k})$ attains a stationary point of Problem~\eqref{eq:pb-hard}, for both interval types, after at most $\binom{n}{t-1}2^{t-1}$ iterations for a specific subgradient $\subg_{1}^{(k)}$.
\end{theorem}
The proof and the expression of the specific subgradient $\subg_{1}^{(k)}$ are given in \cref{app:convergence-hard}, and the bound on the number of iterations is a worst case: in practice, we observe that the CCP stops after a few iterations. Also note that we only consider $t\ge2$ here, since when $t=1$ the constraint of Problem~\eqref{eq:pb-hard} is convex ($\sigS{0}=0$) and we recover the full-coverage setting of \citet{allain2026asymmetric}. In practice, under \cref{ass:kernel} the interval with constant endpoints $-\hw$ and $\hw$ on the sample is feasible as soon as $\hw\ge\sigt\{\abs{\tv_i}:\ i\in\intset{n}\}$, which gives a simple initialization. 

Finally, let us stress that for both problems, the attained point is stationary but not necessarily a global minimizer, which cannot be guaranteed in general for non-convex problems.

We now turn to the out-of-sample coverage of the learned intervals, that is, their coverage for a new pair $(X,Y)\sim P$ independent of $\Dn$.
Both coverage results rely on the following assumption.

\begin{assumption}[Fixed center]
  \label{ass:fixed-center}
  The center $\ctr$ does not depend on the sample $\Dn$.
\end{assumption}

It holds trivially for non-centered intervals (since $\ctr\equiv0$), and for centered intervals as soon as the point prediction is learned on a separate sample.
The pairs $(x_i,\tv_i)$ are then i.i.d.\ copies of $(X,\TV)$.

For the \emph{soft-regularized problem}, the coverage is conditional on $X$, up to a bias.
As usual in statistical learning theory, we analyze the learned intervals through an oracle, the minimizer of the population counterpart of the objective: we first derive the coverage of the oracle, and then show that the coverage of the learned intervals converges to it.
At a given input $x$, the endpoints take values $\nuv=(\nu_1,\nu_2)$ in the set $\Mset=\{\nuv\in\R^{2}:\ \nu_1\le0\le\nu_2\}$ for centered intervals and $\Mset=\{\nuv\in\R^{2}:\ \nu_1\le\nu_2\}$ for non-centered ones.
The population counterpart of the objective of Problem~\eqref{eq:pb-soft} at $x\in\X$ is the conditional risk $\crisk(x,\nuv)=\EE\Bigl[\bw\,(\nu_2-\nu_1)+\lampin\,\pinball\bigl((\TV-\nu_1)(\TV-\nu_2)\bigr)\ |\ X=x\Bigr]$.
Let us now state and comment on several assumptions required to establish coverage guarantees for the soft-regularized problem.
We start with one assumption on the targets.

\begin{assumption}[Bounded targets with continuous conditional density]
  \label{ass:bounded-density}
  There exists $\Vmax<\infty$ such that $\abs{\TV}\le\Vmax$ almost surely.
  Moreover, for all $x\in\X$, the conditional distribution of $\TV$ given $X=x$ admits a density $\pdens(x,\cdot)$ with respect to the Lebesgue measure, supported in $[-\Vmax,\Vmax]$, and $(x,\tv)\mapsto\pdens(x,\tv)$ is continuous.
  Combined with \cref{ass:kernel}, under which $\X$ is compact, the continuity of $\pdens$ ensures that $\Ldens=\max_{\X\times[-\Vmax,\Vmax]}\pdens<+\infty$.
\end{assumption}

Bounded targets keep the conditional risk finite, since its pinball term is quadratic in $\TV$, and the continuity of the density makes the conditional risk continuously differentiable.
This allows us to characterize the oracle interval by its first-order optimality conditions, from which its coverage is derived.
In practice, this assumption is mild for continuous responses as most practical quantities of interest are bounded.
It does, however, exclude unbounded noise as well as discrete or mixed responses, for which no density exists.
The next three assumptions are about the oracle interval.

\begin{assumption}[Unique pointwise minimizer]
  \label{ass:unique-min}
  For every $x\in\X$, the conditional risk $\nuv\mapsto\crisk(x,\nuv)$ has a unique minimizer on $\Mset$.
\end{assumption}

This is a standard identifiability assumption: it ensures that the oracle is well defined, and we call \emph{oracle} the pair of endpoints $\mus=(\muso{1},\muso{2})$ formed by these minimizers, and write $\wstar=\muso{2}-\muso{1}$ for its width.
The test-conditional coverages of the oracle and of the learned intervals are
\begin{equation*}
  \covs(x)=\PP\bigl(\muso{1}(x)\le\TV\le\muso{2}(x)\mid X=x\bigr),
  \quad
  \covh(x)=\PP\bigl(\mut[\thethat]{1}(x)\le\TV\le\mut[\thethat]{2}(x)\mid X=x,\Dn\bigr).
\end{equation*}

\begin{assumption}[Non-degenerate oracle]
  \label{ass:oracle}
  For all $x\in\X$, the oracle lies in the interior of $\Mset$, its width satisfies $\wstar(x)\ge\wmin>0$, and the conditional density is positive at its endpoints, $\pdens\bigl(x,\muso{1}(x)\bigr)>0$ and $\pdens\bigl(x,\muso{2}(x)\bigr)>0$.
  Moreover, we assume $\wmin^{2}\,\pmin>2\bw/\lampin$, where $\pmin$ is defined as $\pmin=\min_{x\in\X}\min\bigl\{\pdens\left(x,\muso{1}(x)\right),\ \pdens\left(x,\muso{2}(x)\right)\bigr\}$, and is positive under \cref{ass:kernel,ass:bounded-density,ass:unique-min}.
\end{assumption}

Overall, this assumption mainly requires the noise not to vanish, and its last condition holds as soon as $\bw/\lampin$ is small, that is, precisely when the coverage bias of the oracle in \cref{thm:coverage-soft} is small, which is the regime of interest.

\begin{assumption}[Global minimizer]
  \label{ass:global-min}
  The learning procedure returns a global minimizer $\thethat$ of the objective of Problem~\eqref{eq:pb-soft} over $\Thet$.
\end{assumption}

This assumption is standard in the statistical analysis of regularized empirical risk minimization, but it is not guaranteed by the CCP, which only reaches a stationary point (\cref{thm:convergence-soft}).
The coverage result below thus describes the statistical behavior of the learning problem itself, rather than of a specific solver.

\begin{theorem}[Test-conditional coverage for the soft-regularized problem]
  \label{thm:coverage-soft}
  Assume \cref{ass:fixed-center,ass:kernel,ass:bounded-density,ass:unique-min,ass:oracle,ass:global-min}, for either interval type.
  \begin{enumerate}
    \item \textbf{Coverage of the oracle.} For all $x\in\X$, $\covs(x)=1-\alpha-\frac{2\bw}{\lampin\,\wstar(x)}$.
    \item \textbf{Consistency of the coverage.} If all regularization parameters are equal to $n^{-\gamma}$, with $0<\gamma<\tfrac12$, then
    \begin{equation*}
      \EE\Bigl[\bigl|\covh(X)-\covs(X)\bigr|\ \Bigm|\ \Dn\Bigr]\ \xrightarrow[n\to+\infty]{\ \PP\ }\ 0.
    \end{equation*}
  \end{enumerate}
\end{theorem}

In other words, asymptotically, the test-conditional coverage of the learned intervals converges to that of the oracle, which equals the nominal level $1-\alpha$ up to the bias $2\bw/(\lampin\,\wstar(X))$.
The proof, given in \cref{app:coverage-soft}, also shows the convergence of the learned endpoints to the oracle, and provides a non-asymptotic bound on its excess risk.

For the \emph{hard-constrained problem}, the constraint only enforces the coverage level $1-\alpha$ on the sample.
We show that this coverage carries over to a new observation, with high probability over the sample, which is a training-conditional guarantee.
We state the result under the following assumption.

\begin{assumption}[Upper-bounded conditional density]
  \label{ass:density}
  There exists $\Ldens<\infty$ such that, for almost every $x\in\X$, the conditional distribution of $\TV$ given $X=x$ admits a density with respect to the Lebesgue measure, bounded above by $\Ldens$.
\end{assumption}

This assumption is much weaker than \cref{ass:bounded-density}: the targets need not be bounded, and the density needs not be continuous.

\begin{theorem}[Training-conditional coverage for the hard-constrained problem]
  \label{thm:coverage-hard}
  Let $\alpha\in(0,1)$, $t=\lfloor\alpha n\rfloor+1$ and $\delta\in(0,1)$.
  Assume \cref{ass:fixed-center,ass:kernel,ass:density}, and initialize the CCP at the interval with constant endpoints $-\hat{\hw}$ and $\hat{\hw}$ on the sample, where $\hat{\hw}=\sigt\{\abs{\tv_i}:\ i\in\intset{n}\}$.
  Then there exist constants $\rad_{\Low},\rad_{\Up}>0$, independent of $n$, such that for any $n\ge\tfrac{2}{\alpha^{2}}\log(2/\delta)$ and for both interval types, with probability at least $1-\delta$ over the draw of $\Dn$,
  \begin{equation*}
    \PP\bigl(Y\in\Chat(X)\mid\Dn\bigr)
    \ \ge\ 1-\alpha-4\sqrt{\Ldens\,(\rad_{\Low}+\rad_{\Up})}\;n^{-1/4}-3\sqrt{\frac{\log(4/\delta)}{2n}}.
  \end{equation*}
\end{theorem}

In other words, with high probability over the sample, the learned interval covers a new observation at level $1-\alpha$, up to a term vanishing as $n^{-1/4}$.
This guarantee requires much weaker assumptions than \cref{thm:coverage-soft}, and it is of a different nature: it applies directly to the parameter $\thethat$ returned by the CCP, without assuming that it is a global minimizer, and it holds for every sample size, with an explicit rate and without bias.
In exchange, the coverage is averaged over $X$, whereas \cref{thm:coverage-soft} controls it at each input.
The proof, given in \cref{app:coverage-hard}, first establishes the result for any interval whose endpoints lie, with high probability, in a class of controlled Rademacher complexity, and then shows that this holds for both interval types, with $\rad_{\Low}$ and $\rad_{\Up}$ the radii of the corresponding balls.
It also shows that, without \cref{ass:density}, a slightly inflated interval achieves the same guarantee with a term vanishing as $n^{-1/2}$.

To summarize, in this section we introduced prediction intervals with non-negative functions, which prevent crossing by design, both for the centered intervals of \citet{allain2026asymmetric} and for the new non-centered ones. On this model, we build a soft-regularized and a hard-constrained problem, which both admit a finite-dimensional representation and are DC programs. Importantly, we prove that their CCP iterates converge to a stationary point, and that the learned intervals enjoy out-of-sample coverage guarantees without any calibration set, although asymptotically. Now, in \cref{sec:implementation}, we explain how to solve the CCP subproblems efficiently and how to select the hyperparameters.

\section{Practical implementation}
\label{sec:implementation}

Both CCP subproblems introduced before are convex, but their PSD constraints make off-the-shelf conic solvers prohibitive as $n$ grows. In \Cref{sec:dual}, we first derive dual formulations without PSD constraints, which allow to handle problems with $n\approx 1000$ training samples, a setting where conic solvers cannot be applied. On the other hand, up to now the learning problems we introduced only target coverage and informativeness, and the key adaptivity property mentioned in the introduction was left out. But our kernel setting still has degrees of freedom, the kernel hyperparameters and in particular the lengthscales: \Cref{sec:hyperparameter-selection} presents a selection criterion to tune them for adaptivity.

\subsection{Dual formulation}
\label{sec:dual}

\citet{marteauferey2020nonparametric} first derived a Fenchel dual of \kSoSname{} learning problems, without PSD constraint, and \citet{allain2026joint} later extended it to problems with several \RKHSname{} and \kSoSname{} functions.
Following their work, we can derive the corresponding duals of our subproblems.

Both CCP subproblems~\eqref{eq:ccp-soft} and \eqref{eq:ccp-hard} minimize, over $\thet\in\Thet$, the regularization $\Reg(\thet)$ plus a convex function of the endpoint values on the sample.
Their duals thus have one pair of scalar variables $(\gamma_{1,i},\gamma_{2,i})$ per sample point, and the regularization only appears through its Fenchel conjugate on $\Thet$, $\Reg^{\star}(\Zdual)=\sup_{\thet\in\Thet}\ipT{\Zdual}{\thet}-\Reg(\thet)$ for $\Zdual\in\Vsp$.
This conjugate is explicit and differentiable for our choice of regularization in \cref{eq:inf-fun} \citep{allain2026joint}, and it accounts for the PSD constraints of $\Thet$, so that the duals no longer have such constraints. The dual variables enter this conjugate through $\Zdual(\bs{\gamma}_1,\bs{\gamma}_2)\in\Vsp$, defined for $\bs{\gamma}_1,\bs{\gamma}_2\in\R^{n}$ by
\begin{equation*}
  \begin{aligned}
    \Zdual(\bs{\gamma}_1,\bs{\gamma}_2)&=\Bigl(\Vfac_{\Low}\Diag\bigl(\bs{\gamma}_1-\tfrac{\bw}{n}\bigr)\Vfac_{\Low}^{\top},\ \Vfac_{\Up}\Diag\bigl(\bs{\gamma}_2-\tfrac{\bw}{n}\bigr)\Vfac_{\Up}^{\top}\Bigr) &\quad&\text{(centered)},\\
    \Zdual(\bs{\gamma}_1,\bs{\gamma}_2)&=\Bigl(\Vfac_{\Low}(\bs{\gamma}_2-\bs{\gamma}_1),\ \Vfac_{\Up}\Diag\bigl(\bs{\gamma}_2-\tfrac{\bw}{n}\bigr)\Vfac_{\Up}^{\top}\Bigr) &&\text{(non-centered)}.
  \end{aligned}
\end{equation*}

\begin{proposition}[Duals of the CCP subproblems]
  \label{prop:ccp-duals}
  For both interval types, the following holds.
  \begin{enumerate}
    \item The dual of the soft-regularized subproblem~\eqref{eq:ccp-soft} is
      \begin{equation*}
        \sup_{\bs{\gamma}_1,\bs{\gamma}_2\in\R^{n}}
        \ \sum_{i=1}^{n}(\gamma_{2,i}-\gamma_{1,i})\tv_i-\frac{n}{\lampin}\sum_{i=1}^{n}\max\bigl(\gamma_{1,i}^{2},\gamma_{2,i}^{2}\bigr)-\Reg^{\star}\bigl(\Zdual(\bs{\gamma}_1,\bs{\gamma}_2)+\nabla\dcv{0}(\thetk{k})\bigr).
      \end{equation*}
    \item The dual of the hard-constrained subproblem~\eqref{eq:ccp-hard}, with $\qk{k}=\dcv{1}(\thetk{k})-\ipT{\subg_{1}^{(k)}}{\thetk{k}}$, is
      \begin{equation*}
        \sup_{\substack{\eta\ge0,\ \gamma_{1,i},\gamma_{2,i}\ge0,\ \gamma_{1,i}+\gamma_{2,i}\le\eta\\ \sum_{i=1}^{n}(\gamma_{1,i}+\gamma_{2,i})=t\eta}}
        \ \sum_{i=1}^{n}(\gamma_{2,i}-\gamma_{1,i})\tv_i-\eta\,\qk{k}-\Reg^{\star}\bigl(\Zdual(\bs{\gamma}_1,\bs{\gamma}_2)+\eta\,\subg_{1}^{(k)}\bigr).
      \end{equation*}
  \end{enumerate}
  In both cases, strong duality holds, and the solution of the subproblem is $\thetk{k+1}=\nabla\Reg^{\star}(\Zdual^{\star})$, where $\Zdual^{\star}$ is the argument of $\Reg^{\star}$ at any dual solution.
\end{proposition}

The proof, which relies on \citet[Theorem~3.2]{allain2026joint}, is given in \cref{app:duals-proof}. Both duals have $2n$ scalar variables, plus $\eta$ for the hard-constrained subproblem, have no PSD constraint, and can be solved easily with proximal (soft) or projected (hard) accelerated gradient methods. More precisely, the dual of the soft-regularized subproblem is unconstrained, with a non-smooth but separable term whose proximal operator can be derived (\cref{lem:prox-soft} in \cref{app:duals-proof}). Instead, the dual of the hard-constrained subproblem only has some linear inequality and one linear equality constraints, which define a capped simplex with an explicit projection operator (\cref{lem:proj-hard} in \cref{app:duals-proof}).

Since the empirical feature map is built from a factorization $\Kmat=\Vfac^{\top}\Vfac$ with $\rk=\rank(\Kmat)$, the duals remain valid when the kernel matrices are rank-deficient. Observe also that $\Reg^{\star}$ actually involves a potentially expensive eigendecomposition: in practice, if the matrix is full rank with $r=n$ or if $r$ is large, this can be mitigated through traditional kernel low-rank approximations built with $\widehat{\rk}<\rank(\Kmat)$ (with \textit{e.g.} Nyström or Random Fourier Features). This drastically reduces the cost per iteration, since the matrices involved are of size $\widehat{\rk}\times\widehat{\rk}$ instead of $n\times n$ (in the worst full rank case).

\subsection{Hyperparameter selection}
\label{sec:hyperparameter-selection}

Both soft and hard problems with either centered or non-centered intervals all depend on hyperparameters: the width weight $\bw$, the regularization weights $\lamg$, $\lamone[\bullet]$, $\lamtwo[\bullet]$ and the kernel lengthscales, while the soft-regularized one also involves the coverage weight $\lampin$. As previously observed in \citet{allain2025scalable,allain2026asymmetric}, the regularization weights actually have a minor effect and we thus fix them to $1$, while the impact of the width weight is compensated by the influence of the lengthscales, so that it suffices to fix $\bw$. For the soft-regularized problem, we take $\lampin$ large enough for $\bw/\lampin$ to be small, the regime in which the coverage bias of \cref{thm:coverage-soft} is small and \cref{ass:oracle} holds.
We therefore only select the kernel lengthscales, which will drive the adaptivity of the intervals.

In previous work on prediction intervals, adaptivity is usually targeted through a dependence measure. \citet{feldman2021improving} first proposed to add to the training objective a dependence measure between the width and the coverage indicator, such as the Pearson correlation or the Hilbert-Schmidt independence criterion (HSIC) \citep{gretton2005measuring}, and \citet{pouplin2024relaxed} also include the former in theirs. Here, we adopt instead a different approach, inspired by \citet{allain2026asymmetric}, where such a dependence measure serves as a criterion to select the hyperparameters. More precisely, since exact distribution-free conditional coverage is out of reach \citep{vovk2012conditional,foygelbarber2021limits}, we target the coverage on neighborhoods $\omega_X\subset\X$ of the input space with $\PP(X\in\omega_X)\ge\delta_X$, for some $\delta_X\in(0,1]$,
\begin{equation*}
  p(\omega_X)=\PP\bigl(Y\in\Chat(X)\mid\Dn,\ X\in\omega_X\bigr).
\end{equation*}
In split conformal prediction, \citet{deutschmann2024adaptive} bound it from below with the mutual information between the inputs and the conformity score, which is hard to estimate, especially in high dimension.
For a general asymmetric score $\score(x,\tv)=\max\bigl(\mut{1}(x)-\tv,\ \tv-\mut{2}(x)\bigr)$, \citet{allain2026asymmetric} replace it with a dependence measure between one-dimensional variables, and obtain
\begin{equation*}
  p(\omega_X)\ \ge\ 1-\alpha-\frac{1}{\delta_X}\sqrt{1-\frac{\kappa_1}{1-\kappa_2\,\mathrm{HSIC}(R,W)}},
\end{equation*}
where $R=\bigl|\TV-\muc(X)\bigr|$ is the absolute residual to the center $\muc=\frac12(\mut{1}+\mut{2})$ of the interval, $W=\mut{2}(X)-\mut{1}(X)$ is its width, the HSIC is computed with a bounded characteristic kernel, and $\kappa_1,\kappa_2>0$ do not depend on the intervals. From this inequality, we see that the coverage can be made closer to the target by maximizing the HSIC: this is intuitive, since we expect more adaptivity if the residuals and the width exhibit strong dependence. We thus select the kernel lengthscales that maximize the empirical HSIC between $R$ and $W$. This maximizes the lower bound, used here as a heuristic, and favors intervals whose width follows the residuals. This criterion has proved effective at selecting adaptive intervals in \citet{allain2025scalable,allain2026asymmetric}, and is cheap to compute and numerically stable. In our numerical experiments below, the HSIC is computed on a validation set independent of the training set (with the energy kernel on min-max rescaled variables \citep{sejdinovic2013equivalence}) for faster computations, although it should be selected by cross-validation for practical scenarios.

\section{Numerical experiments}
\label{sec:experiments}

We now illustrate the benefits of our two \kSoSname{} learning problems on three practical settings. First, we focus on conformal prediction with centered intervals and show that imposing the nominal coverage $1-\alpha$ directly in the hard-constraint problem produces narrower conformalized bands than the strategy of \cite{allain2026asymmetric}, which imposes $100\%$ coverage and is sensitive to outliers. Then, we study how the hard-constraint problem yields narrower intervals with equal coverage when compared to standard quantile regression (QR) and simultaneous quantile regression (SQR). For the soft-regularized problem, we also demonstrate that the non-crossing property of the \kSoSname{} parameterization improves the prediction intervals over the neural networks of \cite{pouplin2024relaxed}. Finally, unlike \cite{pouplin2024relaxed}, our centered formulation takes an arbitrary predictive model as the center of the intervals, and we illustrate this property on a simple illustration.\\

All methods based on \RKHSname{} and \kSoSname{} functions use the Matérn $5/2$ kernel, the same low-rank approximation of the kernel matrices (truncated SVD, with the rank selected so that the relative trace error is below a threshold $99.99\%$), and the same hyperparameter selection with HSIC on a validation set. The optimization problems are solved with the CCP algorithm, initialized at constant values, with a stopping criterion based on the relative difference of the optimized parameters along two consecutive iterates.

\subsection{Illustration for conformal prediction: removing sensitivity to outliers}
\label{sec:experiments-cp}

We compare two ways of building bands of minimum width around a given predictive model $m$ before a conformal calibration step: (a) \emph{ours}, which solves the hard-constraint centered problem  with the nominal empirical coverage $1-\alpha'$ (by default $\alpha'=\alpha$) on the proper training set, and (b) the strategy of \cite{allain2026asymmetric}, which imposes $100\%$ coverage. The two methods use the same class of \kSoSname{} functions $f_{\Low},f_{\Up}$, the same kernel and the same low-rank approximation, so that the only difference is the way the coverage requirement is handled. In both cases the predictive model is a simple kernel median regression trained on an independent dataset. \\

Here, we focus on the real-word regression datasets studied in \cite{allain2026asymmetric}, where the predictive model $m$ is a Gaussian process with anisotropic Matérn $5/2$ kernel. To measure the performance of prediction bands, we consider mean width and to measure adaptivity, we rely on the worst-set coverage ($\mathrm{WSC}$) introduced by \citet{thurin2025optimal}:  \(\min_{l=1,\ldots,L} \mathbb{P}(Y_{N+1}\in\widehat{C}_{\mathcal{D}_N}(X_{N+1}) \lvert X_{N+1}\in \mathcal{R}_l)\) where \(\{\mathcal{R}_l\}_{l=1,\ldots,L}\) is a partition of \(\mathcal{X}\).  Following \cite{allain2026asymmetric}, we use the combined WSC ($\mathrm{WSC}^{c}$) which aggregates low and up coverage estimations. Table \ref{tab:meanwidth_realworld} reports the obtained mean widths and $\mathrm{WSC}^{c}$ with a target $\alpha=0.1$: the results show that imposing the nominal coverage $1-\alpha$ directly in the training problem yields bands that are narrower, after conformal calibration, than those obtained by imposing full coverage, without impacting adaptivity ($\mathrm{WSC}^{c}$ should be close to $1-\alpha/2=0.95$).

\begin{table}[ht]
\centering
\begin{tabular}{l|cc|cc}
    \toprule
    & \multicolumn{2}{c|}{Mean width} & \multicolumn{2}{c}{$\mathrm{WSC}^c$} \\
    Dataset & $100\%$ kSoS & $(1-\alpha)$ Hard & $100\%$ kSoS & $(1-\alpha)$ Hard \\
    \midrule
    Concrete & $\mathbf{21.55} \pm 1.13$ & $\mathbf{21.69} \pm 1.19$ & $0.950 \pm 0.025$ & $0.948 \pm 0.025$ \\
    Bike & $171.15 \pm 4.39$ & $\mathbf{166.88} \pm 3.17$ & $0.896 \pm 0.033$ & $0.897 \pm 0.032$ \\
    Diabetes & $\mathbf{188.75} \pm 15.33$ & $\mathbf{189.58} \pm 14.37$ & $0.932 \pm 0.019$ & $0.936 \pm 0.025$ \\
    Housing log & $0.834 \pm 0.031$ & $\mathbf{0.813} \pm 0.026$ & $0.931 \pm 0.022$ & $0.926 \pm 0.023$ \\
    Housing & $1.83 \pm 0.12$ & $\mathbf{1.70} \pm 0.09$ & $0.932 \pm 0.025$ & $0.938 \pm 0.026$ \\
    MPG & $9.46 \pm 1.23$ & $\mathbf{9.35} \pm 0.99$ & $0.934 \pm 0.038$ & $0.935 \pm 0.039$ \\
    Boston & $11.21 \pm 1.13$ & $\mathbf{11.08} \pm 1.16$ & $0.948 \pm 0.019$ & $0.944 \pm 0.027$ \\
    Energy & $\mathbf{1.40} \pm 0.13$ & $1.46 \pm 0.10$ & $0.925 \pm 0.022$ & $0.920 \pm 0.036$ \\
    Sulfur & $\mathbf{0.050} \pm 0.002$ & $\mathbf{0.050} \pm 0.002$ & $0.917 \pm 0.026$ & $0.917 \pm 0.031$ \\
    Power & $14.87 \pm 3.05$ & $\mathbf{13.25} \pm 0.63$ & $0.891 \pm 0.043$ & $0.890 \pm 0.041$ \\
    Kin8nm & $\mathbf{0.392} \pm 0.010$ & $\mathbf{0.391} \pm 0.011$ & $0.920 \pm 0.028$ & $0.918 \pm 0.028$ \\
    \bottomrule
\end{tabular}
\caption{Mean width and $\mathrm{WSC}^{c}$ of prediction intervals on the test set for real-world datasets (\textbf{mean}$\pm$sd on 10 repetitions). Mean width values within $1\%$ of the minimum are in bold.}\label{tab:meanwidth_realworld}
\end{table}

\subsection{Non-centered kSoS intervals: handling asymmetric and skewed noise}
\label{sec:experiments-skew}

\begin{figure}[htbp]
    \centering
    \includegraphics[width=\linewidth]{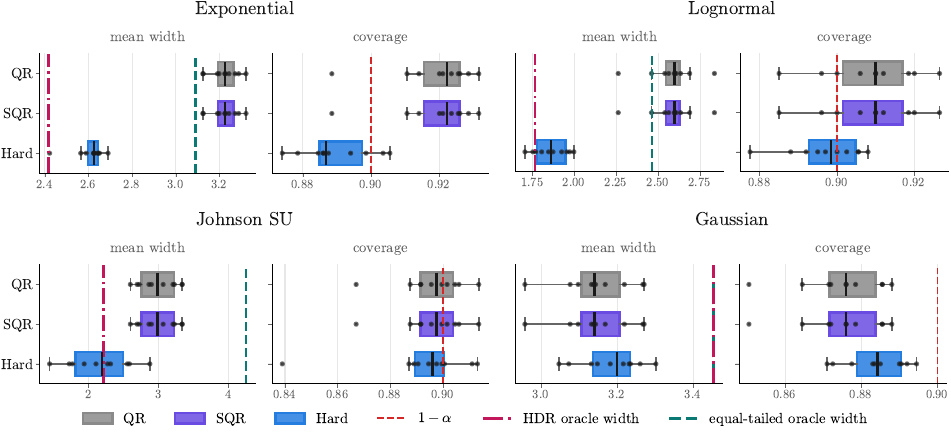}
    \caption{Mean width and marginal coverage for four synthetic noises, $n=1000$, $10$ repetitions. For mean width, highest-density (red) and equal-tailed (green) intervals are also displayed.}
    \label{fig:skewed_noise}
\end{figure}

For non-centered intervals, we introduce a benchmark of the hard-constraint problem against QR and SQR under several skewed noises. We focus on a synthetic location-scale model $Y=m(X)+s(X)\,\varepsilon$, with $X$ uniform on $[0,1]$, a smooth regression function $m$, a scale function $s(x)>0$ (heteroscedastic), and $\varepsilon$ drawn from a skewed law: exponential, log-normal and Johnson SU, plus a symmetric Gaussian for which the methods are expected to be equivalent. Since the model is location-scale, the oracle interval is explicit: $[m(x)+s(x)a^\star,\,m(x)+s(x)b^\star]$, where $[a^\star,b^\star]$ is the shortest interval of probability $1-\alpha$ for $\varepsilon$ (the highest-density interval when the density is unimodal \cite{hyndman1996computing}), computed numerically once per law. The oracle width is $w^\star(x)=s(x)(b^\star-a^\star)$ and that of the equal-tailed interval is $s(x)(q_{1-\alpha/2}-q_{\alpha/2})$. In Figure \ref{fig:skewed_noise}, we display the mean width and marginal coverage computed on a test set of size $n_{\text{test}}=2000$, obtained by QR, SQR and our hard-constraint non-centered intervals on $10$ repetitions with a training set of size $n=1000$. For each method the kernel lengthscales are optimized with the HSIC criterion on an independent validation set of size $n_{\text{val}}=1000$ ($b$ is fixed to $1$).

We observe first that QR and SQR yield the exact same intervals: this means that, in the \RKHSname{} and \kSoSname{} framework, learning several quantiles at the same time does not improve over learning a pair of quantiles only (this is in contrast to neural networks as commented in \citet{pouplin2024relaxed}). Interestingly, the hard-constraint problem produces intervals that are narrower than those of QR and SQR at equal coverage and closer to the oracle width for all three skewed noise cases. For the Gaussian noise, as expected, all methods perform similarly, even if they tend to undercover.

\subsection{Soft-regularized problem: kSoS versus neural networks (illustration)}
\label{sec:experiments-nn}

\begin{figure}[htbp]
    \centering
    \includegraphics[width=\linewidth]{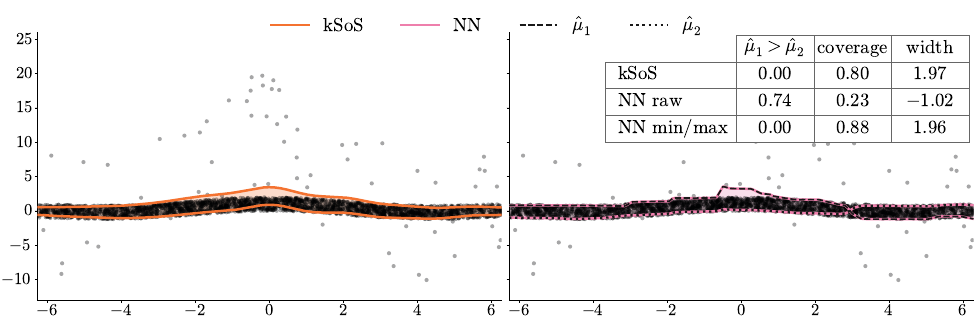}
    \caption{Non-centered soft-regularized kSoS model (left) and RQR-W network (right) on a heteroscedastic skewed noise. The neural network raw outputs $\hat\mu_1$, $\hat\mu_2$ cross around $x=3$.}
    \label{fig:crossing}
\end{figure}

For the soft problem, the neural networks of \cite{pouplin2024relaxed} output the two endpoints $(\widehat\mu_1,\widehat\mu_2)$ separately and nothing prevents $\widehat\mu_1>\widehat\mu_2$: in practice crossings are handled in \cite{pouplin2024relaxed} by taking the minimum and the maximum of the two outputs. With our \kSoSname{} parameterization, crossing is impossible by construction. We illustrate this on a one-dimensional heteroscedastic example with outliers similar to \citet[Figure 9]{anand2026tube}, comparing the two approaches. Since finding a single metric for this comparison is difficult, we complement the figure of the fitted endpoints with two simple indicators computed on a test set: the \emph{crossing rate} $\frac1{n_{\rm test}}\sum_j\mathbf 1\{\widehat\mu_1(x_j)>\widehat\mu_2(x_j)\}$ of the raw outputs, and the coverage and mean width of the intervals before and after the min/max post-processing. We show in \Cref{fig:crossing} that the non-crossing property of \kSoSname{} functions avoids an ad hoc post-processing step, which modifies the intervals precisely where the raw outputs cross.\\

\begin{figure}[htbp]
    \centering
    \includegraphics[width=\linewidth]{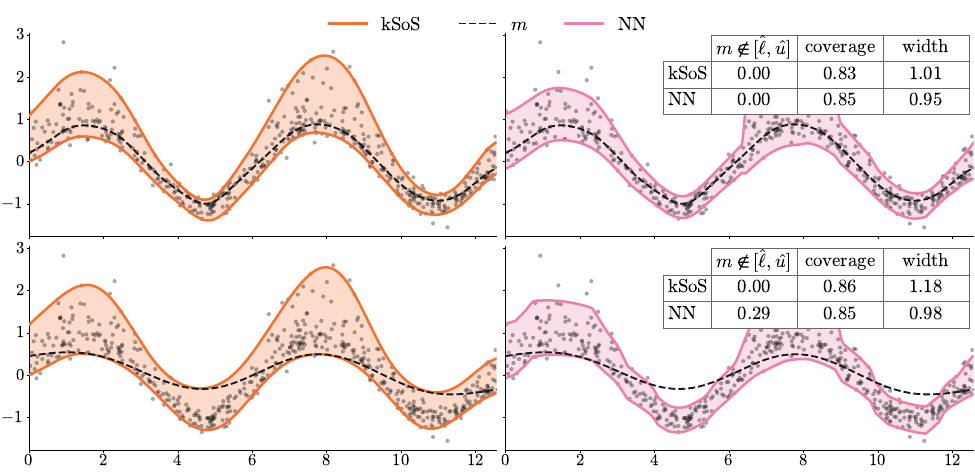}
    \caption{Centered soft-regularized kSoS model (left) and RQR-W trained on the residuals $y_i -m(x_i)$ (right), around a well-specified (top) or misspecified (bottom) model $m$ (dashed).}
    \label{fig:center}
\end{figure}

On the other hand, the neural networks of \cite{pouplin2024relaxed} estimate the two endpoints from scratch and were not original designed to account for a given predictive model $m$, whereas the centered formulation builds the bands around any given $m$, so that the point prediction always belongs to the interval. We illustrate this on a one-dimensional regression problem, from \citet[Figure 20]{allain2026asymmetric}, with predictive models of different quality: a well-specified model and a deliberately misspecified one. We compare the centered soft-regularized \kSoSname{} bands built around $m$ with the intervals of \cite{pouplin2024relaxed}, where the neural network is trained on targets $y_i-m(x_i)$. \Cref{fig:center} shows $m$ together with the bands, and we report two simple indicators on the test set: the fraction of test points for which the point prediction falls outside the interval, and the coverage and mean width. In particular, this illustrates that (i) the centered bands always contain $m$ by construction, (ii) they adapt to the error of the given model, with larger widths where $m$ is biased in addition to where the noise is large, and (iii) the same procedure applies to any predictive model, without retraining it.

\section{Conclusion}
\label{sec:conclusion}

To learn prediction intervals that achieve coverage while being informative and adaptive, in this work we introduce prediction intervals that are non-crossing by design, modeled with kernel sum-of-squares, for both intervals centered around a given point prediction and non-centered ones built from a learned lower bound and a width.
For each interval type, we further consider a soft-regularized problem, which targets coverage through the loss, and a hard-constrained one, which enforces it on the training data, and show that all four combinations are difference-of-convex programs. Although the standard convergence theory of the concave-convex procedure does not apply directly, we exploit their specific structure to prove that their iterates converge to a stationary point.
Furthermore, we study the out-of-sample coverage of the learned intervals without any additional calibration set.
The soft-regularized intervals achieve asymptotic test-conditional coverage, up to a bias controlled by the width penalty, while the hard-constrained ones achieve finite-sample training-conditional coverage at the desired level, up to a deviation that vanishes as $n$ grows.
Finally, from a practical perspective, we derive efficient dual formulations without PSD constraints, which can be easily combined with kernel low-rank approximations to handle larger samples. We finally select the kernel hyperparameters to target adaptivity, by choosing the lengthscales with a recently proposed criterion, the HSIC between the width and the residuals.

Several directions would take this work further.
First, the coverage guarantee of the soft-regularized problem assumes a global minimizer, whereas the concave-convex procedure only provides a stationary point, and closing this gap merits deeper exploration.
Second, our intervals are restricted to a scalar response, and extending them to multivariate targets would require prediction regions that remain well defined by design.
Finally, although the combination of the dual formulations and low-rank approximations handle larger samples, improving the scalability to even larger $n$ remains an important direction.

\bibliography{references}

@article{khosravi2011lower,
  author={Khosravi, Abbas and Nahavandi, Saeid and Creighton, Doug and Atiya, Amir F.},
  journal={IEEE Transactions on Neural Networks}, 
  title={Lower Upper Bound Estimation Method for Construction of Neural Network-Based Prediction Intervals}, 
  year={2011},
  volume={22},
  number={3},
  pages={337--346},
  doi={10.1109/TNN.2010.2096824}
}

@InProceedings{pearce2018high,
  title = 	 {High-Quality Prediction Intervals for Deep Learning: A Distribution-Free, Ensembled Approach},
  author =       {Pearce, Tim and Brintrup, Alexandra and Zaki, Mohamed and Neely, Andy},
  booktitle = 	 {Proceedings of the 35th International Conference on Machine Learning},
  pages = 	 {4075--4084},
  year = 	 {2018},
  editor = 	 {Dy, Jennifer and Krause, Andreas},
  volume = 	 {80},
  series = 	 {Proceedings of Machine Learning Research},
  month = 	 {10--15 Jul},
  publisher =    {PMLR},
}

@InProceedings{salem2020prediction,
  title = 	 {Prediction Intervals: Split Normal Mixture from Quality-Driven Deep Ensembles},
  author =       {S. Salem, T\'arik and Langseth, Helge and Ramampiaro, Heri},
  booktitle = 	 {Proceedings of the 36th Conference on Uncertainty in Artificial Intelligence (UAI)},
  pages = 	 {1179--1187},
  year = 	 {2020},
  editor = 	 {Peters, Jonas and Sontag, David},
  volume = 	 {124},
  series = 	 {Proceedings of Machine Learning Research},
  month = 	 {03--06 Aug},
  publisher =    {PMLR},
}

@inproceedings{tagasovska2019single,
  author = {Tagasovska, Natasa and Lopez-Paz, David},
  booktitle = {Advances in Neural Information Processing Systems},
  editor = {H. Wallach and H. Larochelle and A. Beygelzimer and F. d\textquotesingle Alch\'{e}-Buc and E. Fox and R. Garnett},
  pages = {},
  publisher = {Curran Associates, Inc.},
  title = {Single-Model Uncertainties for Deep Learning},
  volume = {32},
  year = {2019}
}

@InProceedings{pouplin2024relaxed,
  title = 	 {Relaxed Quantile Regression: Prediction Intervals for Asymmetric Noise},
  author =       {Pouplin, Thomas and Jeffares, Alan and Seedat, Nabeel and Van Der Schaar, Mihaela},
  booktitle = 	 {Proceedings of the 41st International Conference on Machine Learning},
  pages = 	 {40951--40981},
  year = 	 {2024},
  editor = 	 {Salakhutdinov, Ruslan and Kolter, Zico and Heller, Katherine and Weller, Adrian and Oliver, Nuria and Scarlett, Jonathan and Berkenkamp, Felix},
  volume = 	 {235},
  series = 	 {Proceedings of Machine Learning Research},
  month = 	 {21--27 Jul},
  publisher =    {PMLR},
}

@article{anand2026tube,
  title={Tube Loss: A Novel Loss Function for Prediction Interval Estimation},
  author={Pritam Anand and Tathagata Bandyopadhyay and Suresh Chandra},
  journal={Transactions on Machine Learning Research},
  issn={2835-8856},
  year={2026},
  note={}
}

@article{liang2022universal,
  author = {Liang, Tengyuan},
  title = {Universal Prediction Band via Semi-Definite Programming},
  journal = {Journal of the Royal Statistical Society Series B: Statistical Methodology},
  volume = {84},
  number = {4},
  pages = {1558--1580},
  year = {2022},
  month = {09},
  issn = {1369-7412},
}

@inproceedings{allain2025scalable,
 author = {Allain, Louis and Da Veiga, S\'{e}bastien and Staber, Brian},
 booktitle = {Advances in Neural Information Processing Systems},
 doi = {10.52202/085713-4417},
 editor = {D. Belgrave and C. Zhang and H. Lin and R. Pascanu and P. Koniusz and M. Ghassemi and N. Chen},
 pages = {132590--132609},
 publisher = {Curran Associates, Inc.},
 title = {Scalable and adaptive prediction bands with kernel sum-of-squares},
 volume = {38, Main Conference},
 year = {2025}
}

@InProceedings{allain2026asymmetric,
  title = 	 {Asymmetric conformal prediction with penalized kernel sum-of-squares},
  author =       {Allain, Louis and Da Veiga, S\'{e}bastien and Staber, Brian},
  booktitle = 	 {Proceedings of the 43rd International Conference on Machine Learning},
  pages = 	 {1995--2052},
  year = 	 {2026},
  editor = 	 {Zhang, Tong and Dudik, Miroslav and Jaggi, Martin and Agarwal, Alekh and Li, Sharon and Schuurmans, Dale and Zhu, Jerry and Berkenkamp, Felix and Dong, Hanze and Bietti, Alberto},
  volume = 	 {306},
  series = 	 {Proceedings of Machine Learning Research},
  month = 	 {06--11 Jul},
  publisher =    {PMLR},
}

@inproceedings{marteauferey2020nonparametric,
  author = {Marteau-Ferey, Ulysse and Bach, Francis and Rudi, Alessandro},
  booktitle = {Advances in Neural Information Processing Systems},
  editor = {H. Larochelle and M. Ranzato and R. Hadsell and M.F. Balcan and H. Lin},
  pages = {12816--12826},
  publisher = {Curran Associates, Inc.},
  title = {Non-parametric Models for Non-negative Functions},
  volume = {33},
  year = {2020}
}

@article{braun2026minimum,
  author = {Braun, Sacha and Aolaritei, Liviu and Jordan, Michael I. and Bach, Francis},
  title = {Minimum Volume Conformal Sets for Multivariate Regression},
  journal = {Journal of the American Statistical Association},
  volume = {0},
  number = {ja},
  pages = {1--27},
  year = {2026},
  publisher = {Taylor \& Francis},
  doi = {10.1080/01621459.2026.2692078},
}

@book{vovk2005algorithmic,
  title={Algorithmic learning in a random world},
  author={Vovk, Vladimir and Gammerman, Alexander and Shafer, Glenn},
  year={2005},
  publisher={Springer}
}

@book{angelopoulos2026theoretical,
  place={Cambridge},
  title={Theoretical Foundations of Conformal Prediction},
  publisher={Cambridge University Press},
  author={Angelopoulos, Anastasios N. and Barber, Rina Foygel and Bates, Stephen},
  year={2027}
}

@InProceedings{vovk2012conditional,
  title = 	 {Conditional Validity of Inductive Conformal Predictors},
  author = 	 {Vovk, Vladimir},
  booktitle = 	 {Proceedings of the Asian Conference on Machine Learning},
  pages = 	 {475--490},
  year = 	 {2012},
  editor = 	 {Hoi, Steven C. H. and Buntine, Wray},
  volume = 	 {25},
  series = 	 {Proceedings of Machine Learning Research},
  address = 	 {Singapore Management University, Singapore},
  month = 	 {04--06 Nov},
  publisher =    {PMLR},
}

@article{foygelbarber2021limits,
  author = {Foygel Barber, Rina and Candès, Emmanuel J and Ramdas, Aaditya and Tibshirani, Ryan J},
  title = {The limits of distribution-free conditional predictive inference},
  journal = {Information and Inference: A Journal of the IMA},
  volume = {10},
  number = {2},
  pages = {455-482},
  year = {2021},
  month = {06},
  issn = {2049-8772},
  doi = {10.1093/imaiai/iaaa017},
}

@article{allain2026joint,
  author  = {Allain, Louis and Da Veiga, S{\'e}bastien},
  title   = {Joint learning of {RKHS} and kernel sum-of-squares functions: a representer theorem and its convex dual},
  journal = {Computo},
  year    = {2026},
  note    = {Submitted},
}

@inproceedings{yuille2003concave,
 author = {Yuille, Alan and Rangarajan, Anand},
 booktitle = {Advances in Neural Information Processing Systems},
 editor = {T. Dietterich and S. Becker and Z. Ghahramani},
 pages = {},
 publisher = {MIT Press},
 title = {The Concave-Convex Procedure (CCCP)},
 volume = {14},
 year = {2001}
}

@inproceedings{lanckriet2009convergence,
 author = {Lanckriet, Gert and Sriperumbudur, Bharath K.},
 booktitle = {Advances in Neural Information Processing Systems},
 editor = {Y. Bengio and D. Schuurmans and J. Lafferty and C. Williams and A. Culotta},
 pages = {},
 publisher = {Curran Associates, Inc.},
 title = {On the Convergence of the Concave-Convex Procedure},
 volume = {22},
 year = {2009}
}

@article{phamdinh1997convex,
  author  = {Pham Dinh, Tao and Le Thi, Hoai An},
  title   = {Convex analysis approach to DC programming: theory, algorithms and applications},
  journal = {Acta Mathematica Vietnamica},
  year    = {1997},
  volume  = {22},
  number  = {1},
  pages   = {289--355}
}

@article{attouch2013convergence,
  author  = {Attouch, Hedy and Bolte, J{\'e}r{\^o}me and Svaiter, Benar Fux},
  title   = {Convergence of descent methods for semi-algebraic and tame problems: proximal algorithms, forward--backward splitting, and regularized {Gauss--Seidel} methods},
  journal = {Mathematical Programming},
  year    = {2013},
  volume  = {137},
  number  = {1},
  pages   = {91--129},
  issn    = {1436-4646},
}

@article{koenker1978regression,
  ISSN = {00129682, 14680262},
  author = {Roger Koenker and Gilbert Bassett},
  journal = {Econometrica},
  number = {1},
  pages = {33--50},
  publisher = {[Wiley, Econometric Society]},
  title = {Regression Quantiles},
  urldate = {2026-12-10},
  volume = {46},
  year = {1978}
}

@inproceedings{zhu2019hdi,
  title     = {HDI-Forest: Highest Density Interval Regression Forest},
  author    = {Zhu, Lin and Lu, Jiaxing and Chen, Yihong},
  booktitle = {Proceedings of the Twenty-Eighth International Joint Conference on
                Artificial Intelligence, {IJCAI-19}},
  publisher = {International Joint Conferences on Artificial Intelligence Organization},
  editor    = {Sarit Kraus},
  pages     = {4468--4474},
  year      = {2019},
  month     = {8},
  note      = {Main track},
  doi       = {10.24963/ijcai.2019/621},
}

@article{bolte2014proximal,
    author = {Bolte, J{\'e}r{\^o}me and Sabach, Shoham and Teboulle, Marc},
    title = {Proximal alternating linearized minimization for nonconvex and nonsmooth problems},
    year = {2014},
    issue_date = {August    2014},
    publisher = {Springer-Verlag},
    address = {Berlin, Heidelberg},
    volume = {146},
    number = {1-2},
    issn = {0025-5610},
    journal = {Math. Program.},
    month = aug,
    pages = {459-494},
    numpages = {36},
}

@article{meyer1976sufficient,
    author = {Meyer, R. R.},
    title = {Sufficient conditions for the convergence of monotonic mathematical programming algorithms},
    journal = {Journal of Computer and System Sciences},
    volume = {12},
    number = {1},
    pages = {108--121},
    year = {1976}
}

@book{mohri2018,
    title = {Foundations of Machine Learning},
    author = {Mehryar Mohri and Afshin Rostamizadeh and Ameet Talwalkar},
    year = {2018},
    publisher = {MIT press},
    note = {Second Edition}
}

@book{rockafellar1998,
  author    = {Rockafellar, R. Tyrrell and Wets, Roger J.-B.},
  title     = {Variational Analysis},
  series    = {Grundlehren der mathematischen Wissenschaften},
  volume    = {317},
  publisher = {Springer},
  year      = {1998},
  doi       = {10.1007/978-3-642-02431-3}
}

@book{steinwart2008,
  address = {New York, NY},
  author = {Steinwart, Ingo and Christmann, Andreas},
  language = {eng},
  publisher = {Springer},
  series = {Information science and statistics},
  title = {Support vector machines},
  year = {2008}
}

@inproceedings{feldman2021improving,
  author = {Feldman, Shai and Bates, Stephen and Romano, Yaniv},
  booktitle = {Advances in Neural Information Processing Systems},
  editor = {M. Ranzato and A. Beygelzimer and Y. Dauphin and P.S. Liang and J. Wortman Vaughan},
  pages = {2060--2071},
  publisher = {Curran Associates, Inc.},
  title = {Improving Conditional Coverage via Orthogonal Quantile Regression},
  volume = {34},
  year = {2021}
}

@article{deutschmann2024adaptive,
  title={Adaptive Conformal Regression with Split-Jackknife+ Scores},
  author={Nicolas Deutschmann and Mattia Rigotti and Maria Rodriguez Martinez},
  journal={Transactions on Machine Learning Research},
  issn={2835-8856},
  year={2024},
  note={}
}

@article{sejdinovic2013equivalence,
  title   = {Equivalence of distance-based and {RKHS}-based statistics in hypothesis testing},
  author  = {Sejdinovic, Dino and Sriperumbudur, Bharath and Gretton, Arthur and Fukumizu, Kenji},
  journal = {The Annals of Statistics},
  volume  = {41},
  number  = {5},
  pages   = {2263--2291},
  year    = {2013}
}

@inproceedings{gretton2005measuring,
  title     = {Measuring statistical dependence with {H}ilbert-{S}chmidt norms},
  author    = {Gretton, Arthur and Bousquet, Olivier and Smola, Alex and Sch{\"o}lkopf, Bernhard},
  editor = {Jain, Sanjay and Simon, Hans Ulrich and Tomita, Etsuji},
  booktitle = {Algorithmic Learning Theory},
  pages     = {63--77},
  publisher = {Springer Berlin Heidelberg},
  year      = {2005}
}

@book{boyd2004convex,
  author    = {Boyd, Stephen and Vandenberghe, Lieven},
  title     = {Convex Optimization},
  publisher = {Cambridge University Press},
  year      = {2004},
  isbn      = {978-0-521-83378-3}
}

@article{bian2023training,
  author = {Michael Bian and Rina Foygel Barber},
  title = {{Training-conditional coverage for distribution-free predictive inference}},
  volume = {17},
  journal = {Electronic Journal of Statistics},
  number = {2},
  publisher = {Institute of Mathematical Statistics and Bernoulli Society},
  pages = {2044--2066},
  year = {2023},
  doi = {10.1214/23-EJS2145},
}

@misc{lopezrivera2026proximity,
  title={Proximity operator of the weighted squared $\ell_{2,\infty}$ norm with applications}, 
  author={Sergio López-Rivera},
  year={2026},
  eprint={2609.30237},
  archivePrefix={arXiv},
  primaryClass={math.OC},
}

@article{thurin2025optimal,
  title = 	 {Optimal transport-based conformal prediction},
  author =       {Thurin, Gauthier and Nadjahi, Kimia and Boyer, Claire},
  booktitle = 	 {Proceedings of the 42nd International Conference on Machine Learning},
  pages = 	 {59509--59527},
  year = 	 {2025},
  editor = 	 {Singh, Aarti and Fazel, Maryam and Hsu, Daniel and Lacoste-Julien, Simon and Berkenkamp, Felix and Maharaj, Tegan and Wagstaff, Kiri and Zhu, Jerry},
  volume = 	 {267},
  series = 	 {Proceedings of Machine Learning Research},
  month = 	 {13--19 Jul},
  publisher =    {PMLR},
  journal={PMLR},
}

@article{hyndman1996computing,
  title={Computing and graphing highest density regions},
  author={Hyndman, Rob J},
  journal={The American Statistician},
  volume={50},
  number={2},
  pages={120--126},
  year={1996},
  publisher={Taylor \& Francis}
}

\newpage
\appendix
\emergencystretch=2em
\etocdepthtag.toc{appendixpart}

\begingroup
\etocsettocstyle{\section*{Appendix}}{}
\etocsettagdepth{mainpart}{none}
\etocsettagdepth{appendixpart}{subsection}
\tableofcontents
\endgroup

\section{Additional proof notations}
\label{app:notation}

For all our proofs, we denote $\fc{1},\fc{2}$ the two learned functions, that is, $\fc{1}=\ffin{\Al}$, $\fc{2}=\ffin{\Au}$ in the centered case and $\fc{1}=\gfin{\alphal}$, $\fc{2}=\ffin{\Au}$ in the non-centered case, and write $\bfun=(\fc{1},\fc{2})^{\top}$.
In both cases, the endpoint vector $\mub=(\mut{1},\mut{2})^{\top}$ is obtained from $\bfun$ through a fixed matrix $\Tmat\in\R^{2\times2}$, $\mub(x)=\Tmat\bfun(x)$:
\begin{equation*}
  \mub(x)=\begin{pmatrix}-1&0\\0&1\end{pmatrix}\begin{pmatrix}\fc{1}(x)\\\fc{2}(x)\end{pmatrix}\quad\text{(centered)},
  \qquad
  \mub(x)=\begin{pmatrix}1&0\\1&1\end{pmatrix}\begin{pmatrix}\fc{1}(x)\\\fc{2}(x)\end{pmatrix}\quad\text{(non-centered)}.
\end{equation*}
We also introduce the interval mean $\muc(x)=\tfrac{\mut{1}(x)+\mut{2}(x)}{2}$ and the half-width $\muw(x)=\tfrac{\mut{2}(x)-\mut{1}(x)}{2}$.
Since both function types are linear in their parameter, both learned functions are linear in $\thet$: for $j\in\{1,2\}$, $\fc{j}(x)=\ipT{\featT_j(x)}{\thet}$, $\featT_j(x)\in\Thet$.
Writing $\Trow{j}$ for the $j$-th row of $\Tmat$ and $\featv(x)=\bigl(\featT_1(x),\featT_2(x)\bigr)^{\top}$, the endpoints are therefore also linear in $\thet$: $\mut[\thet]{j}(x)=\Trow{j}\bfun(x)=\ipT{\Trow{j}\featv(x)}{\thet}$, $j\in\{1,2\}$.

\begin{table}[ht]
  \centering
  \small
  \renewcommand{\arraystretch}{1.3}
  \begin{tabular}{@{}lll@{}}
    \toprule
    & Centered & Non-centered \\
    \midrule
    Learned functions $\fc{1},\ \fc{2}$ & $\ffin{\Al},\ \ffin{\Au}$ (\kSoSname{}, \kSoSname{}) & $\gfin{\alphal},\ \ffin{\Au}$ (\RKHSname{}, \kSoSname{}) \\
    $\Tmat$ & $\bigl(\begin{smallmatrix}-1&0\\0&1\end{smallmatrix}\bigr)$ & $\bigl(\begin{smallmatrix}1&0\\1&1\end{smallmatrix}\bigr)$ \\
    \midrule
    $\thet$ & $(\Al,\Au)$ & $(\alphal,\Au)$ \\
    $\Thet$ & $\Spsd{\rk_{\Low}}\times\Spsd{\rk_{\Up}}$ & $\R^{\rk_{\Low}}\times\Spsd{\rk_{\Up}}$ \\
    $\ipT{\thet}{\thet'}$ & $\Tr(\Al\Al')+\Tr(\Au\Au')$ & $\alphal^{\top}\alphal'+\Tr(\Au\Au')$ \\
    $\norm{\thet}_{\Thet}^{2}$ & $\fro{\Al}^{2}+\fro{\Au}^{2}$ & $\norm{\alphal}_{2}^{2}+\fro{\Au}^{2}$ \\
    $\featT_1(x)$ & $\bigl(\Phil(x)\Phil^{\top}(x),\ \Zero\bigr)$ & $\bigl(\Phil(x),\ \Zero\bigr)$ \\
    $\featT_2(x)$ & $\bigl(\Zero,\ \Phiu(x)\Phiu^{\top}(x)\bigr)$ & $\bigl(\Zero,\ \Phiu(x)\Phiu^{\top}(x)\bigr)$ \\
    $\Reg(\thet)$ & $\Regf{\Al}+\Regf{\Au}$ & $\Regf{\alphal}+\Regf{\Au}$ \\
    \bottomrule
  \end{tabular}
  \caption{The two interval types.}
  \label{tab:interval-types}
\end{table}

\noindent Note that \cref{ass:reg,ass:finite-dim} are automatically satisfied for both interval types from the formulas given in \cref{eq:fin-fun} and \cref{tab:interval-types}:
\begin{itemize}
  \item \emph{\Cref{ass:reg}.} For centered intervals, $\Reg$ is strongly convex for $\lamtwo[\bullet]>0$ and $\Reg(\thet)\ge\lamtwo[\Low]\fro{\Al}^{2}+\lamtwo[\Up]\fro{\Au}^{2}\ge\normT{\thet}^{2}/\creg$ with $\creg=1/\min\bigl(\lamtwo[\Low],\lamtwo[\Up]\bigr)$. Similarly, for non-centered intervals $\Reg(\thet)\ge\lamg\norm{\alphal}_{2}^{2}+\lamtwo[\Up]\fro{\Au}^{2}\ge\normT{\thet}^{2}/\creg$ with $\creg=1/\min\bigl(\lamg,\lamtwo[\Up]\bigr)$.\\
  \noindent In addition, for \kSoSname{} functions the norms $\nuc{\Amat_{\bullet}}=\Tr(\Amat_{\bullet})$ and $\fro{\Amat_{\bullet}}^{2}=\Tr(\Amat_{\bullet}^{2})$ are first- and second-order polynomial functions of the coefficients of $\Amat_{\bullet}$ for a PSD matrix $\Amat_{\bullet}$, $\bullet\in\{\Low,\Up\}$. Hence $\Reg$ is semi-algebraic on $\Thet$. Similarly for \RKHSname{} functions, $\Regf{\alphal}=\lamg\norm{\alphal}_{2}^{2}$ is a second-order polynomial function of the coefficients of $\alphal$.
  \item \emph{\Cref{ass:finite-dim}.} For centered intervals, $\Thet=\Spsd{\rk_{\Low}}\times\Spsd{\rk_{\Up}}$ is a product of cones of PSD matrices, which are semi-algebraic sets \citep[Example~2]{bolte2014proximal}, and is thus a semi-algebraic set with $\Thet\subset\R^{\dimV}$ where $\dimV=\rk_{\Low}^{2}+\rk_{\Up}^{2}$. For non-centered intervals, $\Thet=\R^{\rk_{\Low}}\times\Spsd{\rk_{\Up}}$ is also a semi-algebraic set because $\R^{\rk_{\Low}}$ is semi-algebraic, and $\Thet\subset\R^{\dimV}$ with $\dimV=\rk_{\Low}+\rk_{\Up}^{2}$.
\end{itemize}

\noindent For an RKHS $\Hk$, we denote by
\begin{equation*}
  \Fcl_{\Aop}(\Hk)=\bigl\{\ffun{\Aop}:\ \Aop\in\SpsdOp{\Hk}\bigr\}
  \qquad\text{and}\qquad
  \Fcl_{\rkhsel}(\Hk)=\bigl\{\gfun{\rkhsel}:\ \rkhsel\in\Hk\bigr\}
\end{equation*}
the spaces of \kSoSname{} and \RKHSname{} functions, and, for $\rad>0$, by
\begin{equation*}
  \Fcl_{\Aop,\rad}(\Hk)=\bigl\{\ffun{\Aop}:\ \Aop\in\SpsdOp{\Hk},\ \fro{\Aop}\le\rad\bigr\}
  \qquad\text{and}\qquad
  \Fcl_{\rkhsel,\rad}(\Hk)=\bigl\{\gfun{\rkhsel}:\ \rkhsel\in\Hk,\ \norm{\rkhsel}_{\Hk}\le\rad\bigr\}
\end{equation*}
their balls, whose Rademacher complexities are bounded in Lemma~\ref{lem:rademacher}. We omit $\Hk$ when it is clear from the context.

\section{Representer theorem and dual formulations}
\label{app:representation}

\subsection{Representer theorem}
\label{app:representer}

\begin{proof}[Proof of \cref{thm:representer}]
Our regularizations satisfy the assumptions of \citet[Theorem~3.1 and Proposition~3.1]{allain2026joint}, so it suffices to show that the loss is lower semi-continuous and the objective coercive.
The loss of Problem~\eqref{eq:pb-soft} is continuous.
For Problem~\eqref{eq:pb-hard}, the loss equals the width term on the feasible set and $+\infty$ outside, and the feasible set is closed since the scores and $\sigt$ are continuous, so the loss is lower semi-continuous.
Finally, the width and pinball terms are non-negative since $\mut{2}-\mut{1}\ge0$, so the objective is bounded below by the coercive regularization $\Reg$, and is thus coercive.
\end{proof}

\subsection{Fenchel duality}
\label{app:duals-proof}

\begin{proof}[Proof of \cref{prop:ccp-duals}]
Both subproblems, after a Lagrangian relaxation for the hard-constrained one, are of the form
\begin{equation}
  \label{eq:generic-subproblem}
  \inf_{\thet\in\Thet}\ \Reg(\thet)+\ipT{\bs{w}}{\thet}+\ipT{\bs{c}}{\thet}+\ell\Bigl(\bigl(\mut[\thet]{1}(x_i)\bigr)_{i\in\intset{n}},\bigl(\mut[\thet]{2}(x_i)\bigr)_{i\in\intset{n}}\Bigr),
\end{equation}
where $\ipT{\bs{w}}{\thet}$ is the width term, $\ipT{\bs{c}}{\thet}$ the linearized term of the CCP, with $\bs{c}\in\Vsp$, and $\ell:\R^{n}\times\R^{n}\to(-\infty,+\infty]$ a convex loss of the endpoint values on the sample $\bigl(\mut[\thet]{j}(x_i)\bigr)_{i\in\intset{n}}$.
Since the endpoints are obtained by applying $\Tmat$ to the learned functions, this is the problem of \citet{allain2026joint} with the loss $\ell\circ\Tmat$ of the values of the learned functions, and we apply their Theorem~3.2 in three steps.
\begin{enumerate}
  \item[(i)] \emph{Dual variables.} Their dual has one vector of $\R^{n}$ per learned function. We write these vectors $\Tmat^{\top}(-\bs{\gamma}_1,\bs{\gamma}_2)$ at each sample point, with $\bs{\gamma}_1,\bs{\gamma}_2\in\R^{n}$, that is $(\bs{\gamma}_1,\bs{\gamma}_2)$ for centered intervals and $(\bs{\gamma}_2-\bs{\gamma}_1,\bs{\gamma}_2)$ for non-centered ones.
  \item[(ii)] \emph{Conjugate of the loss.} The conjugate of $\ell\circ\Tmat$ is $\ell^{\star}\circ\Tmat^{-\top}$, so it is evaluated at $(\bs{\gamma}_1,-\bs{\gamma}_2)$.
  \item[(iii)] \emph{Conjugate of the regularization.} It is evaluated at the parameter obtained by replacing, in $\thet$, the matrix of a \kSoSname{} function by $\Vfac\Diag(\cdot)\Vfac^{\top}$ and the vector of an \RKHSname{} function by $\Vfac\,\cdot$, applied to its dual vector, and shifted by $-\bs{w}-\bs{c}$ because of the two linear terms. By the definition of $\Zdual$ in \cref{sec:dual}, this argument is $\Zdual(\bs{\gamma}_1,\bs{\gamma}_2)-\bs{c}$.
\end{enumerate}
The dual of \eqref{eq:generic-subproblem} is therefore
\begin{equation}
  \label{eq:generic-dual}
  \sup_{\bs{\gamma}_1,\bs{\gamma}_2\in\R^{n}}\ -\ell^{\star}(\bs{\gamma}_1,-\bs{\gamma}_2)-\Reg^{\star}\bigl(\Zdual(\bs{\gamma}_1,\bs{\gamma}_2)-\bs{c}\bigr),
\end{equation}
and the solution of \eqref{eq:generic-subproblem} is $\nabla\Reg^{\star}$ at the argument of $\Reg^{\star}$ at a dual solution.
It remains, for each subproblem, to identify $\bs{c}$ and $\ell$, and to compute $\ell^{\star}$.

\smallskip\noindent\emph{Soft-regularized subproblem.}
By \eqref{eq:ccp-soft}, $\bs{c}=-\nabla\dcv{0}(\thetk{k})$, and the loss, finite and continuous, is
\begin{equation*}
  \ell\bigl((\mut{1}(x_i))_{i\in\intset{n}},(\mut{2}(x_i))_{i\in\intset{n}}\bigr)=\frac{\lampin}{n}\sum_{i=1}^{n}\max\Bigl(\tfrac14\bigl(2\tv_i-\mut{1}(x_i)-\mut{2}(x_i)\bigr)^{2},\ \tfrac14\bigl(\mut{2}(x_i)-\mut{1}(x_i)\bigr)^{2}\Bigr).
\end{equation*}
Since $\max(|a|,|b|)=\frac12(|a+b|+|a-b|)$ for $a,b\in\R$, each term of the sum equals $\frac14\bigl(|\tv_i-\mut{1}(x_i)|+|\tv_i-\mut{2}(x_i)|\bigr)^{2}$, and the conjugate of $\frac12\norm{\cdot}_{1}^{2}$ is $\frac12\norm{\cdot}_{\infty}^{2}$ \citep[Example~3.27]{boyd2004convex}, while the translation of the argument by $\tv_i$ adds the linear term $\tv_i(p_i+q_i)$, so that
\begin{equation*}
  \ell^{\star}(\bs{p},\bs{q})=\sum_{i=1}^{n}\tv_i(p_i+q_i)+\frac{n}{\lampin}\sum_{i=1}^{n}\max\bigl(p_i^{2},q_i^{2}\bigr).
\end{equation*}
Evaluating at $(\bs{\gamma}_1,-\bs{\gamma}_2)$ in \eqref{eq:generic-dual} gives item~1.

\smallskip\noindent\emph{Hard-constrained subproblem.}
The proof of \cref{thm:convergence-hard} exhibits a strictly feasible point of \eqref{eq:ccp-hard} under \cref{ass:kernel}, so Slater's condition holds, and the subproblem equals $\sup_{\eta\ge0}D(\eta)-\eta\,\qk{k}$, with $D(\eta)$ the infimum of its Lagrangian.
For fixed $\eta\ge0$, $D(\eta)$ is of the form \eqref{eq:generic-subproblem} with $\bs{c}=-\eta\,\subg_{1}^{(k)}$ and the finite and continuous loss
\begin{equation*}
  \ell\bigl((\mut{1}(x_i))_{i\in\intset{n}},(\mut{2}(x_i))_{i\in\intset{n}}\bigr)=\eta\,\sigS{t}\Bigl(\bigl(\max(\mut{1}(x_i)-\tv_i,\ \tv_i-\mut{2}(x_i))\bigr)_{i\in\intset{n}}\Bigr).
\end{equation*}
Since the conjugate of the sum $\sigS{t}$ of the $t$ largest elements is zero on $\{\bs{y}\in\R^{n}:\ \bs{0}\le\bs{y}\le\bs{1},\ \bs{1}^{\top}\bs{y}=t\}$ and $+\infty$ outside \citep[Exercise~3.36~(b)]{boyd2004convex}, and the translation of the endpoints by the responses adds the linear term $\sum_i\tv_i(p_i+q_i)$:
\begin{equation*}
  \ell^{\star}(\bs{p},\bs{q})=
  \begin{cases}
    \sum_{i=1}^{n}\tv_i(p_i+q_i) & \text{if }\bs{p}\ge0,\ \bs{q}\le0,\ \bs{p}-\bs{q}\le\eta\bs{1},\ \bs{1}^{\top}(\bs{p}-\bs{q})=t\eta,\\
    +\infty & \text{otherwise}.
  \end{cases}
\end{equation*}
Evaluating at $(\bs{\gamma}_1,-\bs{\gamma}_2)$ gives the constraints and the objective of item~2, after taking the supremum over $\eta\ge0$.
\end{proof}

\smallskip\noindent\emph{Proximal operator for the soft-regularized dual.}
Written as a minimization, the dual of the soft-regularized subproblem has the non-smooth term $\frac{n}{\lampin}\sum_{i=1}^{n}\max(\gamma_{1,i}^{2},\gamma_{2,i}^{2})$, which is separable over the pairs $(\gamma_{1,i},\gamma_{2,i})$. With a step size $h>0$, its proximal operator is thus obtained by applying, to each pair, the proximal operator of $\lambda_{h} f$ with $\lambda_{h}=hn/\lampin$ and $f(\gamma_1,\gamma_2)=\max(\gamma_1^{2},\gamma_2^{2})$ for $(\gamma_1,\gamma_2)\in\R^{2}$, given below.

\begin{lemma}[Proximal operator of $\max(\gamma_1^{2},\gamma_2^{2})$]
  \label{lem:prox-soft}
  Let $\lambda_{h}>0$, $(\gamma_1,\gamma_2)\in\R^{2}$, $\gamma_{\min}=\min(|\gamma_1|,|\gamma_2|)$ and $\gamma_{\max}=\max(|\gamma_1|,|\gamma_2|)$. Then
  \begin{equation*}
    \begin{aligned}
      \operatorname{prox}_{\lambda_{h} f}(\gamma_1,\gamma_2)&=\argmin_{(y_1,y_2)\in\R^{2}}\ \max(y_1^{2},y_2^{2})+\frac{1}{2\lambda_{h}}\bigl((y_1-\gamma_1)^{2}+(y_2-\gamma_2)^{2}\bigr)\\
      &=\bigl(\operatorname{sign}(\gamma_1)\min(|\gamma_1|,\bar\gamma),\ \operatorname{sign}(\gamma_2)\min(|\gamma_2|,\bar\gamma)\bigr),
    \end{aligned}
  \end{equation*}
  where $\bar\gamma=\frac{\gamma_{\min}+\gamma_{\max}}{2+2\lambda_{h}}$ if $\gamma_{\max}<(1+2\lambda_{h})\gamma_{\min}$, and $\bar\gamma=\frac{\gamma_{\max}}{1+2\lambda_{h}}$ otherwise.
\end{lemma}

\begin{proof}
The function $f$ is the weighted squared $\ell_{2,\infty}$ norm of \citet{lopezrivera2026proximity} with two blocks of dimension one and unit weights. By \citet[Proposition~2.1]{lopezrivera2026proximity}, $\operatorname{prox}_{\lambda_{h} f}(\gamma_1,\gamma_2)=\bigl(\frac{\gamma_1}{1+2\lambda_{h}\bar p_1},\frac{\gamma_2}{1+2\lambda_{h}\bar p_2}\bigr)$, where $(\bar p_1,\bar p_2)$ solves an auxiliary problem whose solution is explicit by \citet[Proposition~2.2]{lopezrivera2026proximity}.
If $\gamma_{\max}<(1+2\lambda_{h})\gamma_{\min}$, it gives $1+2\lambda_{h}\bar p_j=\frac{(2+2\lambda_{h})|\gamma_j|}{|\gamma_1|+|\gamma_2|}$ for $j\in\{1,2\}$, so that both coordinates of the proximal operator have absolute value $\bar\gamma=\frac{|\gamma_1|+|\gamma_2|}{2+2\lambda_{h}}$. Since $\gamma_{\max}<(1+2\lambda_{h})\gamma_{\min}$ is equivalent to $\gamma_{\min}>\bar\gamma$, we have $\min(|\gamma_1|,\bar\gamma)=\min(|\gamma_2|,\bar\gamma)=\bar\gamma$.
Otherwise, $\bar p_j=1$ for the coordinate of largest absolute value and $\bar p_j=0$ for the other one, so the former is divided by $1+2\lambda_{h}$ and has absolute value $\bar\gamma=\frac{\gamma_{\max}}{1+2\lambda_{h}}\le\gamma_{\max}$, while the latter is unchanged. Since $\gamma_{\max}\ge(1+2\lambda_{h})\gamma_{\min}$ is equivalent to $\gamma_{\min}\le\bar\gamma$, both coordinates are again given by the formula of the lemma.
\end{proof}

\smallskip\noindent\emph{Projection for the hard-constrained dual.}
The dual of the hard-constrained subproblem is solved with an accelerated projected gradient method, which requires the projection onto its feasible set
\begin{equation*}
  \mathcal{C}=\bigl\{(\bs{\gamma}_1,\bs{\gamma}_2,\eta)\in\R^{n}\times\R^{n}\times\R:\ \eta\ge0,\ (\bs{\gamma}_1,\bs{\gamma}_2)\in\mathcal{C}(\eta)\bigr\},
\end{equation*}
where, for $\eta\ge0$, $\mathcal{C}(\eta)=\bigl\{(\bs{\gamma}_1,\bs{\gamma}_2)\in\R^{n}\times\R^{n}:\ \bs{\gamma}_1,\bs{\gamma}_2\ge\bs{0},\ \bs{\gamma}_1+\bs{\gamma}_2\le\eta\bs{1},\ \bs{1}^{\top}(\bs{\gamma}_1+\bs{\gamma}_2)=t\eta\bigr\}$.

\begin{lemma}[Projection onto the feasible set of the hard-constrained dual]
  \label{lem:proj-hard}
  Let $\tilde{\bs{\gamma}}=(\tilde{\bs{\gamma}}_1,\tilde{\bs{\gamma}}_2)\in\R^{n}\times\R^{n}$ and $\tilde\eta\in\R$. The projection of $(\tilde{\bs{\gamma}},\tilde\eta)$ onto $\mathcal{C}$ is $\bigl(\Pi_{\mathcal{C}(\eta^{\star})}(\tilde{\bs{\gamma}}),\eta^{\star}\bigr)$, where $\eta^{\star}$ solves the one-dimensional convex problem
  \begin{equation*}
    \min_{\eta\ge0}\ \tfrac12\bigl\|\Pi_{\mathcal{C}(\eta)}(\tilde{\bs{\gamma}})-\tilde{\bs{\gamma}}\bigr\|^{2}+\tfrac12(\eta-\tilde\eta)^{2}.
  \end{equation*}
  Moreover, $\Pi_{\mathcal{C}(0)}(\tilde{\bs{\gamma}})=\bs{0}$ and, for $\eta>0$, the coordinates of $\Pi_{\mathcal{C}(\eta)}(\tilde{\bs{\gamma}})$ are $\max\bigl(0,\tilde\gamma_{j,i}-\max(\rho,\bar\rho_i)\bigr)$, where $\bar\rho_i$ solves $\sum_{j=1}^{2}\max(0,\tilde\gamma_{j,i}-\bar\rho_i)=\eta$, that is $\bar\rho_i=\tfrac12(\tilde\gamma_{1,i}+\tilde\gamma_{2,i}-\eta)$ if $|\tilde\gamma_{1,i}-\tilde\gamma_{2,i}|\le\eta$ or $\bar\rho_i=\max(\tilde\gamma_{1,i},\tilde\gamma_{2,i})-\eta$ otherwise, and $\rho\in\R$ solves $\sum_{i=1}^{n}\sum_{j=1}^{2}\max\bigl(0,\tilde\gamma_{j,i}-\max(\rho,\bar\rho_i)\bigr)=t\eta$.
\end{lemma}

\begin{proof}
Minimizing first over $\bs{\gamma}=(\bs{\gamma}_1,\bs{\gamma}_2)$ and then over $\eta$,
\begin{equation*}
  \begin{aligned}
    \min_{(\bs{\gamma},\eta)\in\mathcal{C}}\ \tfrac12\|\bs{\gamma}-\tilde{\bs{\gamma}}\|^{2}+\tfrac12(\eta-\tilde\eta)^{2}
    &=\min_{\eta\ge0}\Bigl(\min_{\bs{\gamma}\in\mathcal{C}(\eta)}\ \tfrac12\|\bs{\gamma}-\tilde{\bs{\gamma}}\|^{2}+\tfrac12(\eta-\tilde\eta)^{2}\Bigr)\\
    &=\min_{\eta\ge0}\Bigl(\tfrac12\bigl\|\Pi_{\mathcal{C}(\eta)}(\tilde{\bs{\gamma}})-\tilde{\bs{\gamma}}\bigr\|^{2}+\tfrac12(\eta-\tilde\eta)^{2}\Bigr),
  \end{aligned}
\end{equation*}
and the function of $\eta$ is convex as a partial minimization of a jointly convex function over the convex set $\mathcal{C}$.
It remains to compute $\Pi_{\mathcal{C}(\eta)}(\tilde{\bs{\gamma}})$ for $\eta>0$. With multipliers $\rho\in\R$ for the equality, $\beta_{j,i}\ge0$ for $\gamma_{j,i}\ge0$ and $\omega_i\ge0$ for $\gamma_{1,i}+\gamma_{2,i}\le\eta$, the Lagrangian is
\begin{equation*}
  \tfrac12\sum_{i,j}(\gamma_{j,i}-\tilde\gamma_{j,i})^{2}+\rho\Bigl(\sum_{i,j}\gamma_{j,i}-t\eta\Bigr)-\sum_{i,j}\beta_{j,i}\gamma_{j,i}+\sum_{i}\omega_i(\gamma_{1,i}+\gamma_{2,i}-\eta),
\end{equation*}
and the stationarity condition gives $\gamma_{j,i}=\tilde\gamma_{j,i}-\rho-\omega_i+\beta_{j,i}$. By complementary slackness on $\beta_{j,i}$, $\gamma_{j,i}=\max(0,\tilde\gamma_{j,i}-\rho-\omega_i)$. By complementary slackness on $\omega_i$, either $\omega_i=0$ and $\gamma_{1,i}+\gamma_{2,i}\le\eta$, which holds if and only if $\rho\ge\bar\rho_i$, or $\omega_i>0$ and the cap is saturated, which gives $\rho+\omega_i=\bar\rho_i>\rho$. In both cases, the shift is $\rho+\omega_i=\max(\rho,\bar\rho_i)$, and $\rho$ is obtained from the equality constraint.
\end{proof}

\section{Convergence of the CCP iterates}
\label{app:convergence}

\subsection{Soft-regularized problem}
\label{app:convergence-soft}

Problem~\eqref{eq:pb-soft} reads $\inf_{\thet\in\Thet}\ \Fobj(\thet)=\dcu{0}(\thet)-\dcv{0}(\thet)$, with $\dcu{0}$ and $\dcv{0}$ given in \cref{sec:problems}.
The two functions are convex, but $\dcu{0}$ is only subdifferentiable (due to the max function) while $\dcv{0}$ is differentiable. The optimization problem is thus a DC program, and $\thet^\star$ is said to be a stationary point of this optimization problem if it satisfies the KKT conditions
\begin{equation}
  \label{eq:kkt-soft}
  \bs{0} \in \partial\dcu{0}(\thet^\star) -\nabla \dcv{0}(\thet^\star) + \bs{N}^\star
\end{equation}
with $\bs{N}^\star\in \partial\indT (\thet^\star)=\Ncone{\Thet}(\thet^\star)$, where $\indT$ is the indicator function of $\Thet$ and the normal cone $\Ncone{\Thet}$ accounts for the constraint $\thet\in\Thet$. The convergence of CCP to stationary points \eqref{eq:kkt-soft} has been investigated by \citet{lanckriet2009convergence} but only in the case $\dcu{0}$ differentiable. We will thus need to adapt their proof. Let $\thetk{k}\in\Thet$. Since $\mut[\thet]{j}(x)=\ipT{\Trow{j}\featv(x)}{\thet}$, the gradients of $\thet\mapsto\dcg_{\thet}(x,\tv)$ and $\thet\mapsto\dch_{\thet}(x,\tv)$ are $\nabla\dcg_{\thet}(x,\tv)=-\tfrac12\bigl(2\tv-\mut[\thet]{1}(x)-\mut[\thet]{2}(x)\bigr)(\Trow{1}+\Trow{2})\featv(x)$, $\nabla\dch_{\thet}(x,\tv)=\tfrac12\bigl(\mut[\thet]{2}(x)-\mut[\thet]{1}(x)\bigr)(\Trow{2}-\Trow{1})\featv(x)$, so that the gradient of $\dcv{0}$ at $\thetk{k}$ is $\nabla\dcv{0}(\thetk{k})=\frac{\lampin}{n}\sum_{i=1}^{n}\Bigl(\tau\,\nabla\dch_{\thetk{k}}(x_i,\tv_i)+(1-\tau)\,\nabla\dcg_{\thetk{k}}(x_i,\tv_i)\Bigr)$. We write $\Qk=\Qmaj_{0}(\cdot\,;\thetk{k})$ for the majorization function of the objective at $\thetk{k}$, so that the CCP iterates \eqref{eq:ccp-soft} read $\thetk{k+1}=\Accp(\thetk{k})\in\operatorname*{arg\,min}_{\thet\in\Thet}\Qk(\thet)$. To prove convergence, we will follow the steps of \citet[Theorem~4]{lanckriet2009convergence}, where the main ingredient is the following lemma.

\begin{lemma}[Lemma 5 in \citet{lanckriet2009convergence}]
  \label{lem:lanck5}
  Suppose $\thet^\star$ is a generalized fixed point of $\Accp$ and assume that constraints in \eqref{eq:ccp-soft} are qualified at $\thet^\star$. Then $\thet^\star$ is a stationary point of Problem~\eqref{eq:pb-soft}, i.e.\ it satisfies the KKT conditions \eqref{eq:kkt-soft}.
\end{lemma}

\noindent This lemma was proved in \citet{lanckriet2009convergence} assuming $\dcu{0}$ differentiable, but it generalizes directly by writing the KKT conditions with a subgradient in place of a gradient (see the proof of \cref{thm:convergence-soft} below). The remaining part is to prove the sequence of iterates actually converges to a fixed point of $\Accp$. We do this in the proposition below, where items~(i) and (ii) closely follow the proof of Theorem~4 of \citet{lanckriet2009convergence}. It relies extensively on Theorem~3.1 in \citet{meyer1976sufficient}, which we will also invoke. However, this only gives that either the sequence converges, or its set of limit points is a non-degenerate continuum. Interestingly, thanks to the specific structure of our problem, we are able to prove the stronger convergence result in item~(iii) by using \citet[Theorem~2.9]{attouch2013convergence}.

\begin{proposition}[Convergence of the CCP iterates to a fixed point]
  \label{prop:ccp-soft}
  Under \cref{ass:reg,ass:finite-dim}, let $\thetk{0}\in\Thet$ and let $\{\thetk{k}\}_{k\ge0}$ be the sequence of CCP iterates defined by $\thetk{k+1}=\Accp(\thetk{k})$. Then,
  \begin{enumerate}
    \item[(i)] $\Fobj(\thetk{k})\to\Fobj(\thetstar)$ as $k\to+\infty$, for every limit point $\thetstar$ of the sequence, which is a fixed point of $\Accp$.
    \item[(ii)] $\normT{\thetk{k+1}-\thetk{k}}\to0$ as $k\to+\infty$.
    \item[(iii)] The sequence $\{\thetk{k}\}_{k\ge0}$ converges.
  \end{enumerate}
\end{proposition}

\begin{proof}
  Following \citet{lanckriet2009convergence}, we first show that $\Accp$ is uniformly compact on a compact set $S$ containing all the iterates (Step~1), that it is closed on $S$ (Step~2), and that it is strictly monotone (Step~3). This allows us to apply \citet[Theorem~3.1]{meyer1976sufficient}, which gives (i), (ii).
  Finally, we apply \citet[Theorem~2.9]{attouch2013convergence} to obtain (iii) (Step~4).

  \paragraph{Step 1: $\Accp$ is uniformly compact on a compact set $S$ containing all the iterates.}
  Because $\Qmaj_{0}$ is the majorization function, for all $k\ge0$, $\Qmaj_{0}(\thetk{k+1};\thetk{k})\le\Qmaj_{0}(\thetk{k};\thetk{k})$ such that
  \begin{equation}
    \label{eq:descent-soft}
    \Fobj(\thetk{k+1})\le\Qmaj_{0}(\thetk{k+1};\thetk{k})\le\Qmaj_{0}(\thetk{k};\thetk{k})=\Fobj(\thetk{k}).
  \end{equation}
  In particular, $\Fobj(\thetk{k})\le\Fobj(\thetk{0})$ for all $k\ge0$, and $\Fobj(\thetk{0})<+\infty$ for a well chosen initialization point (for instance $0$\footnote{0 may be a stationary point itself, but we do not initialize the CCP algorithm with this point, see the numerical experiments section.}). Therefore every iterate belongs to $S=\bigl\{\thet\in\Thet:\ \Fobj(\thet)\le\Fobj(\thetk{0})\bigr\}$ and by \eqref{eq:descent-soft}, $\Accp(\thet)\in S$ for all $\thet\in S$. Now the function $\Fobj=\dcu{0}-\dcv{0}$ is continuous on $\Thet$ and since $\Thet$ is closed, the sublevel set $S$ is closed.
  Moreover, $\pinball\ge 0$, such that for all $\thet\in S$, by \cref{ass:reg}, $\Fobj(\thetk{0})\ \ge\ \Fobj(\thet)\ \ge\ \Reg(\thet) - \bw\,\bar{u}\,\normT{\thet} \ \ge\ \frac{1}{\creg}\normT{\thet}^{2} - \bw\,\bar{u}\,\normT{\thet}$ where $\bar{u}=\max_{i} \normT{(\Trow{2}-\Trow{1})\featv(x_i)}$. This shows that $S$ is closed and bounded in the finite-dimensional space $\Vsp$ (\cref{ass:finite-dim}) and is hence compact. Since $\Accp(S)\subset S$, $\Accp$ is uniformly compact on $S$ (take $S$ itself).

  \paragraph{Step 2: $\Accp$ is closed on $S$.}
  We apply \citet[Lemma~6]{lanckriet2009convergence} to the majorization function $\Qmaj_{0}$.
  We therefore have to show that $\Qmaj_{0}$ is continuous on $\Thet\times\Thet$, and that $\Accp(\thet)$ is non-empty for all $\thet\in\Thet$.
  Observe first that $\dcu{0}$ is continuous on $\Thet$ and $\dcv{0}$ is a quadratic function of $\thet$, so that $\dcv{0}$ and $\nabla\dcv{0}$ are continuous. Hence $(\thet,\thet')\longmapsto\Qmaj_{0}(\thet;\thet')=\dcu{0}(\thet)-\dcv{0}(\thet')-\ipT{\nabla\dcv{0}(\thet')}{\thet-\thet'}$
  is continuous on $\Thet\times\Thet$.
  In addition $\dcu{0}$ being strongly convex, $\Accp$ always admits a solution, thus $\Accp(\thet)$ is non-empty.
  Consequently, by \citet[Lemma~6]{lanckriet2009convergence}, $\Accp$ is closed at every point of $\Thet$ and in particular on $S$.

  \paragraph{Step 3: $\Accp$ is strictly monotone.}
  Since $\dcu{0}$ is strongly convex, if $\thetk{k+1}\neq\thetk{k}$ the inequality in \eqref{eq:descent-soft} is strict and $\Fobj(\thetk{k+1})\le\Qmaj_{0}(\thetk{k+1};\thetk{k})<\Qmaj_{0}(\thetk{k};\thetk{k})=\Fobj(\thetk{k})$.
  Together with \eqref{eq:descent-soft}, this shows that $\Fobj(\thetk{k+1})\le\Fobj(\thetk{k})$, with equality only if $\thetk{k+1}=\thetk{k}$: $\Accp$ is strictly monotone.

  \noindent With Steps~1 to~3, \citet[Theorem~3.1]{meyer1976sufficient} applies which gives (i) and (ii).

  \paragraph{Step 4: proof of (iii).}
  We use \citet[Theorem~2.9]{attouch2013convergence}, applied to $\Fobj+\indT$ and to the sequence of CCP iterates. We first show that $\Fobj+\indT$ has the Kurdyka--{\L}ojasiewicz property, and then that the iterates satisfy the conditions (H1)--(H3) of \citet[Theorem~2.9]{attouch2013convergence}: (H1) is a sufficient decrease condition of $\Fobj$ along the iterates, (H2) is a relative error condition requiring the norm of a subgradient of $\Fobj$ to be bounded by the difference of consecutive iterates and (H3) is a continuity condition for a convergent subsequence of the iterates (actually, items~(i) and (ii)). We first show that $\Fobj+\indT$ has the Kurdyka--{\L}ojasiewicz property:
  \begin{itemize}
    \item $\indT$ is semi-algebraic by \citet[Example~2]{bolte2014proximal} ($\Thet$ semi-algebraic by \cref{ass:finite-dim}).
    \item For $j\in\{1,2\}$ and $i\in\intset{n}$, $\thet\mapsto\mut[\thet]{j}(x_i)=\ipT{\Trow{j}\featv(x_i)}{\thet}$ is linear. Hence the width term of $\Fobj$ and the products $\bigl(\tv_i-\mut[\thet]{1}(x_i)\bigr)\bigl(\tv_i-\mut[\thet]{2}(x_i)\bigr)$ are polynomials in $\thet$. This implies that $\pinball\bigl(\bigl(\tv_i-\mut[\thet]{1}(x_i)\bigr)\bigl(\tv_i-\mut[\thet]{2}(x_i)\bigr)\bigr)$ is a semi-algebraic function as the composition of semi-algebraic functions ($\pinball$ being semi-algebraic itself).
    \item $\Reg$ is semi-algebraic by \cref{ass:reg}.
    \item $\Fobj+\indT$ finally writes as a finite linear combination of semi-algebraic functions.
  \end{itemize}

  \smallskip
  \noindent Now, to prove that the iterates satisfy (H1)--(H3), let $\Ncone{\Thet}(\thet)=\{\thet'\in\Vsp:\ \ipT{\thet'}{\thet''-\thet}\le0,\ \forall\,\thet''\in\Thet\}$ denote the normal cone to $\Thet$ at $\thet\in\Thet$. Since $\thetk{k+1}\in\Thet$ solves \eqref{eq:ccp-soft}, it satisfies the KKT conditions
  \begin{equation}
    \label{eq:kkt-ccp-soft}
    \bs{0}\in\partial\Qk(\thetk{k+1})+\bs{N}^{(k+1)}
  \end{equation}
  with $\bs{N}^{(k+1)}\in\Ncone{\Thet}(\thetk{k+1})$, or equivalently
  \begin{equation}
    \label{eq:kkt-ccp-soft-2}
    \bs{0}\in\partial(\dcu{0}+\indT)(\thetk{k+1})-\nabla\dcv{0}(\thetk{k}).
  \end{equation}
For (H1), by \cref{ass:reg}, $\Qk=\Qmaj_{0}(\cdot\,;\thetk{k})$ is $\mreg$-strongly convex. This implies that
    \begin{align*}
      \Fobj(\thetk{k})-\Fobj(\thetk{k+1})
      &\ge\Fobj(\thetk{k})-\Qk(\thetk{k+1})
      &&\text{$\Qmaj_{0}$ is the majorization function}\\
      &=\Qk(\thetk{k})-\Qk(\thetk{k+1})
      &&\text{$\Qmaj_{0}$ is the majorization function}\\
      &\ge\ipT{\subgq^{(k+1)}}{\thetk{k}-\thetk{k+1}}\\
      &\qquad+\frac{\mreg}{2}\normT{\thetk{k+1}-\thetk{k}}^{2}
      &&\text{$\Qk$ strongly convex}\\
      &\ge\frac{\mreg}{2}\normT{\thetk{k+1}-\thetk{k}}^{2},
    \end{align*}
    where $\subgq^{(k+1)}\in\partial\Qk(\thetk{k+1})$, and the last inequality comes from the optimality condition for $\thetk{k+1}$ in \eqref{eq:kkt-ccp-soft}. Indeed, $\bs{0}\in\partial\Qk(\thetk{k+1})+\bs{N}^{(k+1)}$ so that $-\subgq^{(k+1)}\in\Ncone{\Thet}(\thetk{k+1})$, and the inequality follows by choosing $\thet''=\thetk{k}\in\Thet$ in the definition of the normal cone.\\
For (H2), by the equivalent optimality condition \eqref{eq:kkt-ccp-soft-2}, $\thetk{k+1}$ satisfies $\bs{0}\in\partial(\dcu{0}+\indT)(\thetk{k+1})-\nabla\dcv{0}(\thetk{k})$, which implies $\bs{0}\in\partial(\Fobj+\indT)(\thetk{k+1})+\nabla\dcv{0}(\thetk{k+1})-\nabla\dcv{0}(\thetk{k})$ since $\dcu{0}=\Fobj+\dcv{0}$. Consequently, $\wk^{(k+1)}:=\nabla\dcv{0}(\thetk{k})-\nabla\dcv{0}(\thetk{k+1})\in\partial (\Fobj+\indT)(\thetk{k+1})$.
    Furthermore, recall that $\nabla\dcv{0}=\frac{\lampin}{n}\sum_{i=1}^{n}\bigl(\tau\,\nabla\dch_{\thet}(x_i,\tv_i)+(1-\tau)\,\nabla\dcg_{\thet}(x_i,\tv_i)\bigr)$, where, since $\mut[\thet]{j}(x_i)=\ipT{\Trow{j}\featv(x_i)}{\thet}$,
    \begin{align*}
      \nabla\dch_{\thet}(x_i,\tv_i)&=\tfrac12\ipT{(\Trow{2}-\Trow{1})\featv(x_i)}{\thet}(\Trow{2}-\Trow{1})\featv(x_i),\\
      \nabla\dcg_{\thet}(x_i,\tv_i)&=\tfrac12\bigl(\ipT{(\Trow{1}+\Trow{2})\featv(x_i)}{\thet}-2\tv_i\bigr)(\Trow{1}+\Trow{2})\featv(x_i).
    \end{align*}
    For $\thet,\thet'\in\Thet$, the terms in $\tv_i$ cancel in the differences, which gives
    \begin{align*}
      \nabla\dch_{\thet}(x_i,\tv_i)-\nabla\dch_{\thet'}(x_i,\tv_i)&=\tfrac12\ipT{(\Trow{2}-\Trow{1})\featv(x_i)}{\thet-\thet'}(\Trow{2}-\Trow{1})\featv(x_i),\\
      \nabla\dcg_{\thet}(x_i,\tv_i)-\nabla\dcg_{\thet'}(x_i,\tv_i)&=\tfrac12\ipT{(\Trow{1}+\Trow{2})\featv(x_i)}{\thet-\thet'}(\Trow{1}+\Trow{2})\featv(x_i).
    \end{align*}
    By the Cauchy--Schwarz inequality, the norms of these differences are at most $\tfrac12\normT{(\Trow{2}-\Trow{1})\featv(x_i)}^{2}\normT{\thet-\thet'}$ and $\tfrac12\normT{(\Trow{1}+\Trow{2})\featv(x_i)}^{2}\normT{\thet-\thet'}$, respectively. By the triangle inequality, $\nabla\dcv{0}$ is therefore $\LipG$-Lipschitz on $\Thet$ with
    \begin{equation*}
      \LipG=\frac{\lampin}{2n}\sum_{i=1}^{n}\Bigl(\tau\,\normT{(\Trow{2}-\Trow{1})\featv(x_i)}^{2}+(1-\tau)\,\normT{(\Trow{1}+\Trow{2})\featv(x_i)}^{2}\Bigr).
    \end{equation*}
    The constant $\LipG$ does not depend on $k$, and, for all $k\ge0$, $\normT{\wk^{(k+1)}}=\normT{\nabla\dcv{0}(\thetk{k})-\nabla\dcv{0}(\thetk{k+1})}\le\LipG\,\normT{\thetk{k+1}-\thetk{k}}$. Hence (H2) holds with any constant $b>0$ such that $b\ge\LipG$ (where $b$ denotes the constant in \citet{attouch2013convergence}).
    Finally, (H3) is given directly by (i) and (ii).All in one, the function $\Fobj+\indT$ is proper and lower semicontinuous, since $\Fobj$ is continuous and $\Thet$ is closed. It has the Kurdyka--{\L}ojasiewicz property, and the iterates satisfy (H1)--(H3). Hence \citet[Theorem~2.9]{attouch2013convergence} applies and the sequence $\{\thetk{k}\}_{k\ge0}$ converges, which is (iii) and completes the proof.
\end{proof}

\begin{proof}[Proof of \cref{thm:convergence-soft}]
  By \cref{prop:ccp-soft}(iii), the sequence $\{\thetk{k}\}_{k\ge0}$ converges to some $\thethat\in\Thet$, which is then its unique limit point, and by \cref{prop:ccp-soft}(i), $\thethat$ is a fixed point of $\Accp$. Consequently, \cref{lem:lanck5} applies: by definition $\thethat$ minimizes over $\Thet$ the convex function $\thet\mapsto\dcu{0}(\thet)-\ipT{\nabla\dcv{0}(\thethat)}{\thet}$.
  Since $\dcu{0}$ is finite and convex on $\Vsp$ and $\Thet$ is convex, the first-order optimality condition of this convex problem reads $\bs{0}\in\partial\dcu{0}(\thethat)-\nabla\dcv{0}(\thethat)+\widehat{\bs{N}}$ with $\widehat{\bs{N}}\in\Ncone{\Thet}(\thethat)$. This is exactly the stationarity condition of Problem~\eqref{eq:pb-soft} given in \eqref{eq:kkt-soft}.
\end{proof}

\noindent Importantly, \cref{thm:convergence-soft} applies to centered and non-centered intervals, since they both satisfy \cref{ass:reg,ass:finite-dim}.

\subsection{Hard-constrained problem}
\label{app:convergence-hard}

In what follows, we only consider $t \ge 2$: indeed when $t=1$, Problem \eqref{eq:pb-hard} is convex and corresponds to the $100\%$ coverage constraint studied by \citet{allain2026asymmetric}. Problem \eqref{eq:pb-hard} writes
\begin{equation*}
    \inf_{\thet\in\Thet}\quad\dcu{0}(\thet)
    \qquad\mathrm{s.t.}\qquad
    \dcu{1}(\thet)-\dcv{1}(\thet)\le0
\end{equation*}
with $\dcu{0}$, $\dcu{1}$ and $\dcv{1}$ given in \cref{sec:problems}, and we stress the fact that the three functions are convex, where $\dcu{0}$ is differentiable but $\dcu{1}$ and $\dcv{1}$ are only subdifferentiable. The optimization problem is thus a DC (difference of convex functions) program. Since it is a constrained optimization problem, $\thet^\star$ is said to be a stationary point of this constrained optimization problem if it satisfies the corresponding
Karush-Kuhn-Tucker (KKT) conditions: there exist a Lagrange multiplier $\eta^\star\ge 0$ and subgradients $\subg_{\dcu{1}}\in\partial\dcu{1}(\thet^\star),\,\subg_{\dcv{1}}\in\partial\dcv{1}(\thet^\star),\,\bs{N}^\star\in \partial\indT (\thet^\star)=\Ncone{\Thet}(\thet^\star)$ such that
\begin{equation}
    \label{eq:kkt-hard}
    \bs{0} = \nabla\dcu{0}(\thet^\star) + \eta^\star(\subg_{\dcu{1}}-\subg_{\dcv{1}}) + \bs{N}^\star
\end{equation}
where the normal cone $\Ncone{\Thet}$ accounts for the constraint $\thet\in\Thet$, $\thet^\star$ is feasible and complementary slackness holds. Once again, CCP convergence of to stationary points \eqref{eq:kkt-hard} was studied by \citet{lanckriet2009convergence} but only in the case $\dcv{1}$ differentiable: to derive the same convergence results for Problem \eqref{eq:pb-hard} below, we will thus need to adapt their proof by relying on the specific structure of our problem. Let $\thetk{k}\in\Thet$ denote the current iterate and $\subg_{1}^{(k)}\in\partial\dcv{1}(\thetk{k})$ a subgradient of $\dcv{1}$ (an explicit computation is given in the proof of Proposition~\ref{prop:ccp-hard}). The majorization function $\Qmaj_{1}(\cdot\,;\thetk{k})$ of the constraint, defined in \cref{sec:problems}, is convex and satisfies for all $\thet\in\Thet$, $\dcu{1}(\thet)-\dcv{1}(\thet)\le\Qmaj_{1}(\thet;\thetk{k})$ with equality at $\thet=\thetk{k}$. Hence the set $\Thetk{k}=\bigl\{\thet\in\Thet:\ \Qmaj_{1}(\thet;\thetk{k})\le0\bigr\}$ is convex, and every $\thet\in\Thetk{k}$ is feasible for Problem \eqref{eq:pb-hard}. The CCP iterates \eqref{eq:ccp-hard} thus read
\begin{equation*}
    \thetk{k+1}=\Bccp(\thetk{k})=\operatorname*{arg\,min}_{\thet\in\Thetk{k}}\ \dcu{0}(\thet).
\end{equation*}
To prove convergence of the CCP algorithm, we will rely on Lemma 9 of \citet{lanckriet2009convergence}:

\begin{lemma}[Lemma 9 in \citet{lanckriet2009convergence}]
\label{lem:lanck9}
    Suppose $\thet^\star$ is a generalized fixed point of $\Bccp$ and assume that constraints in \eqref{eq:ccp-hard} are qualified at $\thet^\star$. Then $\thet^\star$ is a stationary point of Problem \eqref{eq:pb-hard}, i.e. it satisfies the KKT conditions \eqref{eq:kkt-hard}.
\end{lemma}

\noindent Note that the proof of the original lemma assumes $\dcv{1}$ differentiable, but generalizes in a straightforward way if it is only subdifferentiable by considering the KKT conditions with a subgradient instead of a gradient. From this lemma, we thus see that we only need to prove that the CCP sequence of iterates $\{\thetk{k}\}_{k\ge0}$ converges to a fixed point of $\Bccp$. Before doing so, we will need a technical lemma.

\begin{lemma}
  \label{lem:ccp-hard-feasible}
  Assume \cref{ass:reg}, for every $k\ge0$, if $\thetk{k}$ exists and is feasible for the DC Problem \eqref{eq:pb-hard}, then $\thetk{k+1}=\Bccp(\thetk{k})$ exists, is feasible for Problem \eqref{eq:pb-hard}, and $\dcu{0}(\thetk{k+1})\le\dcu{0}(\thetk{k})$. Furthermore, we have $\thetk{k+1}\neq\thetk{k}\ \Longrightarrow\ \dcu{0}(\thetk{k+1})<\dcu{0}(\thetk{k})$.
\end{lemma}

\begin{proof}
  Let $\thetk{k}$ exist and be feasible for the DC Problem \eqref{eq:pb-hard}.
  At $\thet=\thetk{k}$, the constraint of \eqref{eq:ccp-hard} reads $\dcu{1}(\thetk{k})-\dcv{1}(\thetk{k})\le0$, which holds because $\thetk{k}$ is feasible. Hence $\thetk{k}\in\Thetk{k}$, and $\Thetk{k}$ is non-empty.
  Since $\Thetk{k}$ is closed and $\dcu{0}$ is strongly convex by \cref{ass:reg}, $\thetk{k+1}$ exists.
  It is feasible for Problem \eqref{eq:pb-hard}, because $\dcu{1}(\thetk{k+1})-\dcv{1}(\thetk{k+1})
      \le\Qmaj_{1}(\thetk{k+1};\thetk{k})
      \le0$, where the first inequality comes from the majorization function property, and the second holds because $\thetk{k+1}$ is feasible for iteration $k$.
  Finally, because $\thetk{k}\in\Thetk{k}$ and $\thetk{k+1}\in\operatorname*{arg\,min}_{\thet\in\Thetk{k}}\dcu{0}(\thet)$, we get $\dcu{0}(\thetk{k+1})\le\dcu{0}(\thetk{k})$. The last strict inequality directly follows from the strong convexity of $\dcu{0}$ over the convex set $\Thetk{k}$.
\end{proof}

\noindent As long as we initialize the CCP algorithm with a feasible point for Problem \eqref{eq:pb-hard}, we can then apply Lemma~\ref{lem:ccp-hard-feasible} recursively to derive the following convergence proposition.

\begin{proposition}[Convergence of the CCP iterates to a fixed point]
  \label{prop:ccp-hard}
  Let $t\geq 2$, assume \cref{ass:reg}, and let $\thetk{0}\in\Thet$ be feasible for Problem \eqref{eq:pb-hard}.
  Then the sequence of CCP iterates $\{\thetk{k}\}_{k\ge0}$ defined by $\thetk{k+1}=\Bccp(\thetk{k})$ is well defined and attains a fixed point of $\Bccp$ after at most $\binom{n}{t-1}2^{t-1}$ iterations for a specific subgradient $\subg_{1}^{(k)}$.
\end{proposition}

\begin{proof}
  By Lemma~\ref{lem:ccp-hard-feasible} and an induction on $k$ starting from the feasible point $\thetk{0}$, all the iterates $\thetk{k}$ exist and are feasible, so that Lemma~\ref{lem:ccp-hard-feasible} applies at every iteration. Now, to prove the finite termination of the algorithm, we show that for our specific program, $\Bccp$ actually does not depend on the value of $\thetk{k}$ but on two sets of indices that live in a set with finite cardinality. We first compute a subgradient of $\dcv{1}$ at $\thetk{k}$, and show that it depends on $\thetk{k}$ only through the pair of index sets, which are determined up to the choice of a tie-breaking rule: every choice yields a valid subgradient, and our implementation fixes one (stable sort).
  Let $\Ik{k}$ be any set of $t-1$ indices such that $\score_{\thetk{k}}(x_i,\tv_i)\ge\score_{\thetk{k}}(x_j,\tv_j)$ for all $i\in\Ik{k}$, $j\notin\Ik{k}$, and split it according to the term that attains the maximum in the score: $\Ikb{k}{\Low}=\{i\in\Ik{k}:\ \mut[\thetk{k}]{1}(x_i)-\tv_i\ge\tv_i-\mut[\thetk{k}]{2}(x_i)\}$ and $\Ikb{k}{\Up}=\Ik{k}\setminus\Ikb{k}{\Low}$, so that $\dcv{1}(\thetk{k})=\sum_{i\in\Ik{k}}\score_{\thetk{k}}(x_i,\tv_i)=\sum_{i\in\Ikb{k}{\Low}}\bigl(\mut[\thetk{k}]{1}(x_i)-\tv_i\bigr)+\sum_{i\in\Ikb{k}{\Up}}\bigl(\tv_i-\mut[\thetk{k}]{2}(x_i)\bigr)$. Because $\mut[\thet]{j}(x)=\ipT{\Trow{j}\featv(x)}{\thet}$, the gradient of $\thet\mapsto\mut[\thet]{j}(x)$ is $\Trow{j}\featv(x)$ for $j\in\{1,2\}$ and $x\in\X$.
  Now, let us define $\subg_{1}^{(k)}
    =\sum_{i\in\Ikb{k}{\Low}}\Trow{1}\featv(x_i)-\sum_{i\in\Ikb{k}{\Up}}\Trow{2}\featv(x_i)$, and show that it is a subgradient of $\dcv{1}(\thet)$.
  Plugging $\subg_{1}^{(k)}$ into the linearization, and using $\ipT{\Trow{j}\featv(x_i)}{\thet-\thetk{k}}=\mut[\thet]{j}(x_i)-\mut[\thetk{k}]{j}(x_i)$, we get
  \begin{align*}
    &\dcv{1}(\thetk{k})+\ipT{\subg_{1}^{(k)}}{\thet-\thetk{k}}\\
    &\quad=\sum_{i\in\Ikb{k}{\Low}}\Bigl(\mut[\thetk{k}]{1}(x_i)-\tv_i+\ipT{\Trow{1}\featv(x_i)}{\thet-\thetk{k}}\Bigr)\\
    &\qquad+\sum_{i\in\Ikb{k}{\Up}}\Bigl(\tv_i-\mut[\thetk{k}]{2}(x_i)-\ipT{\Trow{2}\featv(x_i)}{\thet-\thetk{k}}\Bigr)\\
    &\quad=\sum_{i\in\Ikb{k}{\Low}}\Bigl(\mut[\thetk{k}]{1}(x_i)-\tv_i+\mut[\thet]{1}(x_i)-\mut[\thetk{k}]{1}(x_i)\Bigr)\\
    &\qquad+\sum_{i\in\Ikb{k}{\Up}}\Bigl(\tv_i-\mut[\thetk{k}]{2}(x_i)-\mut[\thet]{2}(x_i)+\mut[\thetk{k}]{2}(x_i)\Bigr)\\
    &\quad=\sum_{i\in\Ikb{k}{\Low}}\bigl(\mut[\thet]{1}(x_i)-\tv_i\bigr)+\sum_{i\in\Ikb{k}{\Up}}\bigl(\tv_i-\mut[\thet]{2}(x_i)\bigr)\\
    &\quad \leq \sum_{i\in\Ik{k}}\max\bigl( \left(\mut[\thet]{1}(x_i)-\tv_i\right), \left(\tv_i-\mut[\thet]{2}(x_i)\right)\bigr)
    = \sum_{i\in\Ik{k}}\score_{\thet}(x_i,\tv_i)\\
    &\quad \leq \sigS{t-1}\bigl(\bigl(\score_{\thet}(x_i,\tv_i)\bigr)_{i\in\intset{n}}\bigr)
    = \dcv{1}(\thet).
  \end{align*}
  The last line shows that $\subg_{1}^{(k)}$ is indeed a valid subgradient while the second to last equality shows that the terms in $\thetk{k}$ cancel out and the CCP iteration is only a function of the indices: $\Bccp(\thetk{k}) = \Bccp(\Ikb{k}{\Low}, \Ikb{k}{\Up})$. Now, we show that the algorithm generates distinct index sets before the first fixed point. Indeed, suppose by contradiction, that for some $j<k$ we have $(\Ikb{j}{\Low},\Ikb{j}{\Up})=(\Ikb{k}{\Low},\Ikb{k}{\Up})$ before the first fixed point, i.e.\ $\thetk{\ell+1}\neq\thetk{\ell}$ for all $\ell\le k$.
  Then $\thetk{j+1}=\thetk{k+1}$, as solutions of the same optimization problem \eqref{eq:ccp-hard}, whose minimizer is unique since $\dcu{0}$ is strictly convex, in particular $\dcu{0}(\thetk{j+1})=\dcu{0}(\thetk{k+1})$.
  But $\bigl\{\dcu{0}(\thetk{\ell})\bigr\}_{\ell\ge0}$ is non-increasing by Lemma~\ref{lem:ccp-hard-feasible}, so it is constant on $\{j+1,\ldots,k+1\}$.
  By Lemma~\ref{lem:ccp-hard-feasible} when \cref{ass:reg} holds, this implies $\thetk{j+1}=\thetk{j+2}=\cdots=\thetk{k+1}$.
  Since $j+1\le k$, we get $\thetk{j+2}=\thetk{j+1}$, that is, $\Bccp$ reaches a fixed point at index $j+1\le k$: a contradiction.
  Hence, before the first fixed point of $\Bccp$, the pairs $(\Ikb{0}{\Low},\Ikb{0}{\Up}),(\Ikb{1}{\Low},\Ikb{1}{\Up}),\ldots$ are pairwise distinct. But a pair $(\Ikb{k}{\Low},\Ikb{k}{\Up})$ is made of two disjoint subsets of $\intset{n}$ whose union has $t-1$ elements: one first chooses the $t-1$ indices of the largest scores among the $n$ observations, and then assigns each of them either to $\Ikb{k}{\Low}$ or to $\Ikb{k}{\Up}$.
  There are therefore at most $\binom{n}{t-1}2^{t-1}$ such pairs.
\end{proof}

\noindent We can finally combine Proposition~\ref{prop:ccp-hard} and Lemma~\ref{lem:lanck9} to show convergence to a stationary point of the original problem, where constraint qualification is ensured by Assumptions \ref{ass:finite-dim} together with \cref{ass:const-band} below.

\begin{assumption}[Constant interval]
\label{ass:const-band}
There exists $\thetbar\in\Thet$ whose endpoints are constant on the sample, equal to $-1$ and $1$: $\mut[\thetbar]{1}(x_i)=-1$, $\mut[\thetbar]{2}(x_i)=1$, for all $i\in\intset{n}$.
\end{assumption}

\begin{theorem}[Convergence of the CCP iterates to a stationary point of the DC problem]
  \label{thm:kkt-hard}
  Let $t\geq 2$, assume \cref{ass:reg,ass:finite-dim,ass:const-band}, and let $\thetk{0}\in\Thet$ be feasible for Problem \eqref{eq:pb-hard}. Then the sequence of CCP iterates $\{\thetk{k}\}_{k\ge0}$ defined by $\thetk{k+1}=\Bccp(\thetk{k})$ attains a stationary point of the DC Problem \eqref{eq:pb-hard} after at most $\binom{n}{t-1}2^{t-1}$ iterations.
\end{theorem}

\begin{proof}
  If the constraints are qualified, Lemma~\ref{lem:lanck9} applies to
  the sequence of CCP iterates $\{\thetk{k}\}_{k\ge0}$ which converges to a fixed point of $\Bccp$ by Proposition~\ref{prop:ccp-hard}. Now for constraint qualification, Slater's condition is sufficient such that we only need to exhibit a strictly feasible point of \eqref{eq:ccp-hard} for every iteration $k$. To this end, let $\varepsilon>\sigS{t}\bigl(\bigl(|\tv_i|\bigr)_{ i\in\intset{n}}\bigr)+\sigS{t-1}\bigl(\bigl(|\tv_i|\bigr)_{ i\in\intset{n}}\bigr)$.
  By \cref{ass:finite-dim}, $\Thet$ is a cone, so $\varepsilon\thetbar\in\Thet$ where $\thetbar$ comes from \cref{ass:const-band}, and by linearity $\mut[\varepsilon\thetbar]{1}(x_i)=-\varepsilon$ and $\mut[\varepsilon\thetbar]{2}(x_i)=\varepsilon$, such that the scores simplify into $\score_{\varepsilon\thetbar}(x_i,\tv_i)=\max(-\varepsilon-\tv_i,\ \tv_i-\varepsilon)=|\tv_i|-\varepsilon$ and $\dcu{1}(\varepsilon\thetbar)=\sigS{t}\bigl(\bigl(|\tv_i|\bigr)_{ i\in\intset{n}}\bigr)-t\varepsilon$.
  Using the expression of the linearization, the constraint function of \eqref{eq:ccp-hard} at $\varepsilon\thetbar$ is $\dcu{1}(\varepsilon\thetbar)-\sum_{i\in\Ikb{k}{\Low}}(-\varepsilon-\tv_i)-\sum_{i\in\Ikb{k}{\Up}}(\tv_i-\varepsilon) =\sigS{t}\bigl(\bigl(|\tv_i|\bigr)_{ i\in\intset{n}}\bigr)-t\varepsilon+(t-1)\varepsilon+\sum_{i\in\Ikb{k}{\Low}}\tv_i-\sum_{i\in\Ikb{k}{\Up}}\tv_i\le\ -\varepsilon+\sigS{t}\bigl(\bigl(|\tv_i|\bigr)_{ i\in\intset{n}}\bigr)+\sigS{t-1}\bigl(\bigl(|\tv_i|\bigr)_{ i\in\intset{n}}\bigr)\ <\ 0$, where we used $|\Ikb{k}{\Low}|+|\Ikb{k}{\Up}|=t-1$, and that a sum of $t-1$ distinct terms $\pm\tv_i$ is at most the sum of the $t-1$ largest $|\tv_i|$.
  Hence $\varepsilon\thetbar$ is strictly feasible for \eqref{eq:ccp-hard} at every iteration $k$. Now, since $\Theta$ is a nonempty finite-dimensional convex set (\cref{ass:finite-dim}), it has a nonempty relative interior. Choose any $\theta_{\text{ri}}\in\text{ri}(\Theta)$, then for any $\rho\in (0,1]$, $(1-\rho)\varepsilon\thetbar + \rho \theta_{\text{ri}}\in\text{ri}(\Theta)$ and by continuity of the convexified constraint there is $\rho>0$ sufficiently small such that $(1-\rho)\varepsilon\thetbar + \rho \theta_{\text{ri}}$ remains strictly feasible and thus satisfies Slater's condition.
\end{proof}

\begin{proof}[Proof of \cref{thm:convergence-hard}]
    To apply Theorem~\ref{thm:kkt-hard}, we need to show that Assumptions \ref{ass:reg}, \ref{ass:finite-dim} and \ref{ass:const-band} hold. As mentioned in \cref{app:notation}, the first two are automatically satisfied for both interval types such that only \cref{ass:const-band} remains. But under \cref{ass:kernel}, Proposition~\ref{prop:constant-functions} applies such that
    \begin{equation*}
        \thetbar=
        \begin{cases}
            \bigl(\alphabar_{\Low}\alphabar_{\Low}^{\top},\ \alphabar_{\Up}\alphabar_{\Up}^{\top}\bigr) & \text{for centered intervals}\ (\kappa=1),\\
            \bigl(-\alphabar_{\Low},\ 2\,\alphabar_{\Up}\alphabar_{\Up}^{\top}\bigr) & \text{for non-centered intervals} \ (\kappa=-1,\,\kappa=2)
        \end{cases}
    \end{equation*}
    we have $\mut[\thetbar]{1}(x_i)=-1$ and $\mut[\thetbar]{2}(x_i)=1$
    for all $i\in\intset{n}$ and Assumption \ref{ass:const-band} is verified.
\end{proof}

\section{Out-of-sample coverage}
\label{app:coverage}

\subsection{Soft-regularized problem}
\label{app:coverage-soft}

In the sequel, we use the following notation:
\begin{itemize}
    \item Endpoints value at an arbitrary $x$ are denoted $\nuv=(\nu_1,\nu_2)\in\Mset$, and $\norm{\nuv}_{1}=|\nu_1|+|\nu_2|$, $\norm{\nuv}_{2}=(\nu_1^{2}+\nu_2^{2})^{1/2}$.
    \item The loss is $\loss(\tv,\nuv)=\bw\,(\nu_2-\nu_1)+\lampin\,\pinball\bigl((\tv-\nu_1)(\tv-\nu_2)\bigr)$.
    \item The conditional risk at $x\in\X$ is $crisk(x,\nuv)=\EE_{\TV}\bigl[\loss(\TV,\nuv)\,\big|\,X=x\bigr]$.
    \item The risk of an interval $\mub=(\mut{1},\mut{2})$, with $\mub(x)\in\Mset$ for all $x\in\X$, is $\Risk(\mub)=\EE_{X,\TV}\bigl[\loss\bigl(\TV,\mub(X)\bigr)\bigr]$ and its empirical version is $\Riskn(\mub)=\frac{1}{n}\sum_{i=1}^{n}\loss\bigl(\tv_i,\mub(x_i)\bigr)=\frac{\bw}{n}\sum_{i=1}^{n}\bigl(\mut{2}(x_i)-\mut{1}(x_i)\bigr)
        +\frac{\lampin}{n}\sum_{i=1}^{n}\pinball\Bigl(\bigl(\tv_i-\mut{1}(x_i)\bigr)\bigl(\tv_i-\mut{2}(x_i)\bigr)\Bigr)$.
    \item The regularized empirical risk $\Riskn(\mub_{\thet})+\Reg(\thet)$, $\thet\in\Thet$, is the objective of Problem \eqref{eq:pb-soft}.
    \item The Bayes risk over measurable intervals is $\Rstar=\inf_{\substack{\mub\in\Meas^{2}\\ \mub\in\Mset}}\Risk(\mub)$, and is attained at an interval $\mus=(\muso{1},\muso{2})$, which we call the \emph{oracle}.
    \item Our estimator is the interval $\mub_{\thethat}$, which we assume to be a global minimizer of the regularized empirical risk (Assumption~\ref{ass:global-min}): $\thethat\in\operatorname*{arg\,min}_{\thet\in\Thet}\ \Riskn(\mub_{\thet})+\Reg(\thet)$.
    \item Let $\Fmod=\Fcl_{\rkhsel}\times\Fcl_{\Aopu}$ for non-centered intervals or $\Fmod=\Fcl_{\Aopl}\times\Fcl_{\Aopu}$ for centered ones. The best risk over this class of functions is $\Rmod=\inf_{\bfun\in\Fmod}\Risk(\Tmat\bfun)$.
    \item The oracle and estimated intervals are $\Cstar(x)=\ctr(x)+\bigl[\muso{1}(x),\,\muso{2}(x)\bigr]$, $\Chat(x)=\ctr(x)+\bigl[\mut[\thethat]{1}(x),\,\mut[\thethat]{2}(x)\bigr]$.
    \item Since $Y\in C(X)$ if and only if $\mu_{1}(X)\le\TV\le\mu_{2}(X)$, the test-conditional coverages of the oracle and of the estimated intervals are $\covs(x)=\PP\bigl(Y\in\Cstar(X)\,\big|\,X=x\bigr)=\PP\bigl(\muso{1}(x)\le\TV\le\muso{2}(x)\,\big|\,X=x\bigr)$, $\covh(x)=\PP\bigl(Y\in\Chat(X)\,\big|\,X=x,\Dn\bigr)=\PP\bigl(\mut[\thethat]{1}(x)\le\TV\le\mut[\thethat]{2}(x)\,\big|\,X=x,\Dn\bigr)$.
    \item Finally, for two intervals $\mub=(\mut{1},\mut{2})$ and $\mub'=(\mu_1',\mu_2')$, we write $\norm{\mub-\mub'}_{\Lone}=\EE_{X}\Bigl[\bigl|\mut{1}(X)-\mu_1'(X)\bigr|+\bigl|\mut{2}(X)-\mu_2'(X)\bigr|\Bigr]$.
\end{itemize}
We work under \cref{ass:fixed-center,ass:kernel,ass:bounded-density,ass:global-min,ass:unique-min,ass:oracle}, stated in \cref{sec:guarantees}.
Under \cref{ass:kernel,ass:bounded-density,ass:unique-min}, the constant $\pmin$ of \cref{ass:oracle} is positive because the maps involved are continuous (\citealp[Theorem~1.17(c),\,Example 5.22]{rockafellar1998} with $\X$ compact by \cref{ass:kernel}).

Let us also introduce the constants $M_0=\lampin\,\tau\,\Vmax^{2}$, $\Mtau=\max(\tau,1-\tau)$, $a_{\Up}=\min\bigl(M_0/\lamone[\Up],\allowbreak\sqrt{M_0/\lamtwo[\Up]}\bigr)$ and $a_{\max}=\max(a_{\Low},a_{\Up})$, where $a_{\Low}$ and the other constants depending on the interval type are given in Table~\ref{tab:soft-constants}.

\begin{table}[ht]
  \centering
  \renewcommand{\arraystretch}{1.3}
  \begin{tabular}{@{}lll@{}}
    \toprule
    Constant & Centered & Non-centered \\
    \midrule
    $(b_0,b_1)$ & $(1,\ 0)$ & $\bigl(\tfrac13,\ \tfrac23\bigl(\Vmax+\bw/(4\lampin\tau)\bigr)\bigr)$ \\
    \midrule
    $\Lambda$ & $\max\bigl(\lamone[\Low],\lamtwo[\Low],\lamone[\Up],\lamtwo[\Up]\bigr)$ & $\max\bigl(\lamg,\lamone[\Up],\lamtwo[\Up]\bigr)$ \\
    $a_{\Low}$ & $\min\bigl(M_0/\lamone[\Low],\ \sqrt{M_0/\lamtwo[\Low]}\bigr)$ & $\sqrt{M_0/\lamg}$ \\
    \midrule
    $\thet$ & $(\Aopl,\Aopu)$ & $(\rkhsel_{\Low},\Aopu)$ \\
    $N(\thet)$ & $\sum_{\bullet\in\{\Low,\Up\}}\bigl(\nuc{\Aop_\bullet}+\fro{\Aop_\bullet}^{2}\bigr)$ & $\norm{\rkhsel_{\Low}}_{\Hk_{\Low}}^{2}+\nuc{\Aopu}+\fro{\Aopu}^{2}$ \\
    \bottomrule
  \end{tabular}
  \caption{Constants depending on the interval type for Theorem \ref{thm:coverage-soft-full}.}
  \label{tab:soft-constants}
\end{table}

\begin{theorem}[Test-conditional coverage of the estimated intervals]
    \label{thm:coverage-soft-full}
    Assume \cref{ass:fixed-center,ass:kernel,ass:bounded-density,ass:global-min,ass:oracle,ass:unique-min} hold. Then the following statements hold.
    \begin{enumerate}
        \item \textbf{Coverage of the oracle.} For all $x\in\X$,
        \begin{equation*}
            \covs(x)=\PP\bigl(Y\in\Cstar(X)\mid X=x\bigr)\ \ge\ \tau-\frac{2\bw}{\lampin\,\wstar(x)},
        \end{equation*}
        with equality as soon as the oracle interval lies in the interior of $\Mset$ at $x$. Under \cref{ass:oracle} we thus have equality for all $x\in\X$.
        \item \textbf{Self-calibration.} There exists a constant $c_0>0$ such that, for all intervals $\mub=(\mut{1},\mut{2})\in\Meas^{2}$ with $\mub\in\Mset$,
        \begin{equation*}
            \norm{\mub-\mus}_{\Lone}\ \le\ \sqrt{\frac{2}{c_0}\bigl(\Risk(\mub)-\Rstar\bigr)}+\frac{3}{\bw\,b_0}\bigl(\Risk(\mub)-\Rstar\bigr).
        \end{equation*}
        \item \textbf{Excess risk.} We have $\Rstar=\Rmod$. Moreover, let $\varepsilon>0$: there exists a parameter $\thet^{\varepsilon}$, whose interval satisfies $\Risk(\mub_{\thet^{\varepsilon}})\le\Rstar+\varepsilon$ and $N(\thet^{\varepsilon})<\infty$.
        Furthermore, if $a_{\max}\ge \max\bigl(N(\thet^{\varepsilon}),\sqrt{N(\thet^{\varepsilon})}\bigr)$, then for all $\delta\in(0,1)$, with probability at least $1-\delta$
        \begin{equation*}
            \begin{aligned}
                0 \le \Risk(\mub_{\thethat})-\Rstar\ \le\ {}&4\Bigl[2\bw+\lampin\Mtau\Bigl(3\Vmax+\frac{13}{2}a_{\max}\Bigr)\Bigr]\frac{a_{\max}}{\sqrt{n}}\\
                &+6\Bigl[2\bw a_{\max}+\lampin\Mtau(\Vmax+2a_{\max})^2\Bigr]\sqrt{\frac{\log(4/\delta)}{2n}}\\
                &+\Lambda N(\thet^{\varepsilon}) +\varepsilon.
            \end{aligned}
        \end{equation*}
        \item \textbf{Consistency of the intervals and of their coverage.} Assume that all regularization parameters are equal to $\Lambda$. If $\Lambda=n^{-\gamma}$ with $0<\gamma<\tfrac12$, then, as $n\to+\infty$,
        \begin{equation*}
            \Risk(\mub_{\thethat})-\Rstar\ \xrightarrow{\ \PP\ }\ 0,
            \qquad
            \norm{\mub_{\thethat}-\mus}_{\Lone}\ \xrightarrow{\ \PP\ }\ 0,
        \end{equation*}
        and
        \begin{equation}
            \label{eq:thm-coverage}
            \EE_{X}\Bigl[\bigl|\covh(X)-\covs(X)\bigr|\ \Bigm|\ \Dn\Bigr]\ \le\ \Ldens\,\norm{\mub_{\thethat}-\mus}_{\Lone}\ \xrightarrow{\ \PP\ }\ 0.
        \end{equation}
    \end{enumerate}
    In other words, asymptotically, the test-conditional coverage $\covh(X)$ of the estimated intervals converges in probability (in $\Lone$) to the test-conditional coverage $\covs(X)$ of the oracle intervals, which is equal to the nominal level $\tau=1-\alpha$ up to the bias $2\bw/(\lampin\,\wstar(X))$.
\end{theorem}

\begin{proof}
    The proof is organized in four parts. Part I characterizes the properties of the oracle interval $\mus=(\muso{1},\muso{2})$: existence, continuity, coverage. This is where the coverage appears, and it gives item~1 of the theorem. In Part II, we control of the distance between any interval $\mub\in\Mset$ and the oracle interval $\mus$ as a function of their risks. This gives item~2, and it will be applied to our estimated interval $\mub_{\thethat}$, which makes differences of risks appear. Part III then controls the risks (approximation by functions of $\Fmod$, and estimation) and gives item~3 and the convergence of the excess risk of item~4. In Part IV, the three previous parts are assembled to obtain the result on the coverage.

    \paragraph{Part I: characterization and properties of the oracle.}
    By \citep[Lemma~3.4]{steinwart2008},
    \begin{equation}
        \label{eq:bayes-pointwise}
        \Rstar=\int_{\X}\crisk^{\star}(x)\,\mathrm{d}P_X(x),
        \qquad\text{where}\qquad
        \crisk^{\star}(x)=\inf_{\nuv\in\Mset}\crisk(x,\nuv)
        =\inf_{\nuv\in\Mset}\EE_{\TV}\bigl[\loss(\TV,\nuv)\mid X=x\bigr].
    \end{equation}
    In other words, the Bayes risk $\Rstar$ is attained by measurable intervals with values in $\Mset$ whose pointwise values minimize the conditional risk $\crisk$.
    This is the oracle interval $\mus=(\muso{1},\muso{2})$. 
    In the sequel we write $\nuv^{\star}(x)=\mus(x)=(\muso{1}(x),\muso{2}(x))$, or simply $\nuv^{\star}$ when $x$ is fixed. In addition, the map $x\mapsto\nuv^{\star}(x)$ is bounded and continuous on $\X$. Indeed, by Lemma~\ref{lem:oracle-properties}(i), for all $x\in\X$,
    \begin{equation}
        \label{eq:oracle-bounded}
        \crisk\bigl(x,\nuv^{\star}(x)\bigr)\ \le\ \crisk\bigl(x,(0,0)\bigr)\ \le\ M_0,
    \end{equation}
    and, by Lemma~\ref{lem:oracle-properties}(ii), for all $x\in\X$ and $\nuv\in\Mset$,
    \begin{equation}
        \label{eq:crisk-lower}
        \crisk(x,\nuv)\ \ge\ \bw\bigl(b_0\norm{\nuv}_{1}-b_1\bigr),
    \end{equation}
    with $b_0$ and $b_1$ defined before Theorem~\ref{thm:coverage-soft-full}. Combining \eqref{eq:oracle-bounded} and \eqref{eq:crisk-lower} at $\nuv=\nuv^{\star}(x)$, Lemma~\ref{lem:oracle-properties}(iii) shows that, for all $x\in\X$, $\nuv^{\star}(x)$ lies in the compact set $\bar K=\Bigl\{\nuv\in\Mset:\ \norm{\nuv}_{1}\le\frac{1}{b_0}\Bigl(b_1+\frac{M_0}{\bw}\Bigr)\Bigr\}$. Continuity then directly comes from parametric minimization (\citealp{rockafellar1998}, Theorem 1.17(c) and Example 5.22) because $\crisk(x,\nuv)$ is jointly continuous (by the dominated convergence theorem, because the integrand is continuous and bounded and the integral is taken over the compact set $[-\Vmax,\Vmax]$ by \cref{ass:bounded-density}), the minimizers $\nuv^{\star}(x)=\arg\min_{\nuv\in\bar K}\crisk(x,\nuv)$ are unique for each $x$ by \cref{ass:unique-min} and are contained in $\bar K$ as shown above. \\
    For the coverage of the oracle, we first fix $x\in\X$. Recall that $\crisk(x,\nuv)=\bw\,(\nu_2-\nu_1)+\lampin\,\EE_{\TV}\Bigl[\pinball\bigl((\TV-\nu_1)(\TV-\nu_2)\bigr)\Bigm| X=x\Bigr]$. To find the minimum, we want to differentiate with respect to $\nuv=(\nu_1,\nu_2)$ \emph{under the expectation}. This is justified as follows:
    \begin{itemize}
        \item By \cref{ass:bounded-density}, $\TV$ given $X=x$ has a density with respect to the Lebesgue measure. It therefore has no atoms, so $\PP(\TV=\nu_1\ \text{or}\ \TV=\nu_2\mid X=x)=0$: the map $\nuv\mapsto\pinball\bigl((\TV-\nu_1)(\TV-\nu_2)\bigr)$ is almost surely differentiable, and the derivative exists.
        \item By \cref{ass:bounded-density}, $|\TV|\le\Vmax$ almost surely, so $\TV$ is square integrable. Moreover, $\bigl|\pinball(z)-\pinball(0)\bigr|\le\Mtau\,|z|$,
        since $\pinball$ is Lipschitz with constant $\Mtau=\max(\tau,1-\tau)$ \citep[Exercise~9.1]{steinwart2008}. Hence, $\Bigl|\pinball\bigl((\TV-\nu_1)(\TV-\nu_2)\bigr)\Bigr|\le\Mtau\,\bigl|(\TV-\nu_1)(\TV-\nu_2)\bigr|$, which is integrable because $\TV$ is square integrable. For the same reason, the partial derivatives computed below are bounded by $\Mtau(|\TV|+|\nu_2|)$ and $\Mtau(|\TV|+|\nu_1|)$, which are integrable, locally uniformly in $\nuv$.
    \end{itemize}
    Therefore we can differentiate under the expectation (Leibniz integral rule).
    We have, for $\nu_1\le\nu_2$, \citep[proof of Theorem~3.1]{pouplin2024relaxed}: $\pinball\bigl((\tv-\nu_1)(\tv-\nu_2)\bigr)=(\tv-\nu_1)(\tv-\nu_2)\bigl(\tau-\ind{\nu_1\le\tv\le\nu_2}\bigr)$, hence $\frac{\partial\pinball}{\partial\nu_1}=-(\tv-\nu_2)\bigl(\tau-\ind{\nu_1\le\tv\le\nu_2}\bigr)$, $\frac{\partial\pinball}{\partial\nu_2}=-(\tv-\nu_1)\bigl(\tau-\ind{\nu_1\le\tv\le\nu_2}\bigr)$,
    which gives
    \begin{align}
        \frac{\partial\crisk}{\partial\nu_1}(x,\nuv)&=-\bw-\lampin\,\EE_{\TV}\Bigl[\bigl(\tau-\ind{\nu_1\le\TV\le\nu_2}\bigr)(\TV-\nu_2)\Bigm| X=x\Bigr],
        \label{eq:dc-dnu1}\\
        \frac{\partial\crisk}{\partial\nu_2}(x,\nuv)&=\bw-\lampin\,\EE_{\TV}\Bigl[\bigl(\tau-\ind{\nu_1\le\TV\le\nu_2}\bigr)(\TV-\nu_1)\Bigm| X=x\Bigr].
        \label{eq:dc-dnu2}
    \end{align}
    The KKT conditions on $\Mset$ imply $\frac{\partial\crisk}{\partial\nu_1}\bigl(x,\nuv^{\star}(x)\bigr)\le0$, $\frac{\partial\crisk}{\partial\nu_2}\bigl(x,\nuv^{\star}(x)\bigr)\ge0$, with equality in both as soon as $\nuv^{\star}(x)$ lies in the interior of $\Mset$. Subtracting and writing $\mathds{1}^{\star}=\ind{\muso{1}(x)\le\TV\le\muso{2}(x)}$ for short,
    \begin{align*}
        0&\le\frac{\partial\crisk}{\partial\nu_2}\bigl(x,\nuv^{\star}(x)\bigr)-\frac{\partial\crisk}{\partial\nu_1}\bigl(x,\nuv^{\star}(x)\bigr)\\
        &=2\bw-\lampin\,\EE\Bigl[\bigl(\tau-\mathds{1}^{\star}\bigr)\bigl(\TV-\muso{1}(x)\bigr)\Bigm| X=x\Bigr]
        +\lampin\,\EE\Bigl[\bigl(\tau-\mathds{1}^{\star}\bigr)\bigl(\TV-\muso{2}(x)\bigr)\Bigm| X=x\Bigr]\\
        &=2\bw-\lampin\bigl(\muso{2}(x)-\muso{1}(x)\bigr)\,\EE\bigl[\tau-\mathds{1}^{\star}\bigm| X=x\bigr]\\
        &=2\bw-\lampin\,\wstar(x)\Bigl[\tau-\PP\bigl(\muso{1}(x)\le\TV\le\muso{2}(x)\mid X=x\bigr)\Bigr],
    \end{align*}
    where $\wstar(x)=\muso{2}(x)-\muso{1}(x)$ is the width of the oracle interval, which is positive by \cref{ass:oracle}. Hence
    \begin{equation}
        \label{eq:oracle-coverage}
        \covs(x)=\PP\bigl(Y\in\Cstar(X)\mid X=x\bigr)=\PP\bigl(\muso{1}(x)\le\TV\le\muso{2}(x)\mid X=x\bigr)\ \ge\ \tau-\frac{2\bw}{\lampin\,\wstar(x)}.
    \end{equation}
    Moreover, this is an \emph{equality} as soon as $\nuv^{\star}(x)$ lies in the interior of $\Mset$, by the KKT conditions above. This proves item~1 of Theorem~\ref{thm:coverage-soft-full}.
    In spirit, this result is similar to the one of \citet{pouplin2024relaxed}, except that our bound inherits the width $\wstar(x)$ of the oracle interval. Indeed, \citet{pouplin2024relaxed} considers only the idealized setting where we have access to conditional samples $\TV\mid X=x$ and the width $\wstar(x)$ factors out.

    \paragraph{Part II: control of the distance to the oracle by the excess risk.} The goal of this part is to control the distance between any interval $\mub\in\Mset$ and the oracle interval $\mus$ as a function of their risks.
    The idea is to obtain a so-called \emph{self-calibration} result, as in \citep[Theorem~3.61]{steinwart2008}. We fix $x\in\X$ and we write $\crisk(\nuv)=\crisk(x,\nuv)$ and $\nuv^{\star}=\nuv^{\star}(x)=\bigl(\muso{1}(x),\muso{2}(x)\bigr)$. We want to bound $\norm{\nuv-\nuv^{\star}}_{1}$, for all $\nuv=(\nu_1,\nu_2)\in\Mset$, as a function of $\crisk(\nuv)-\crisk(\nuv^{\star})$. We proceed in two stages: we first fix a compact set $K\subset\Mset$ and obtain an inequality directly when $\nuv$ is \emph{outside} the compact set, i.e.\ $\nuv\in\Mset\setminus K$, and second, when $\nuv$ is inside the compact set, we obtain the inequality with a second-order Taylor expansion, provided that the Hessian of $\crisk$ is positive definite. We thus define the compact set $K=\Bigl\{\nuv\in\Mset:\ \norm{\nuv}_{1}\le\frac{2}{b_0}\Bigl(b_1+\frac{M_0}{\bw}\Bigr)\Bigr\}$, where the constant $2$ is somewhat arbitrary. Since $\nuv^{\star}(x)\in\bar K$ for all $x$ by Lemma~\ref{lem:oracle-properties}(iii), and $\bar K\subset K$, we have $\nuv^{\star}(x)\in K$ for all $x$.

    \medskip
    \noindent\textbf{Step II.1: outside $K$.}
    Let $\nuv\in\Mset\setminus K$, so that $\norm{\nuv}_{1}>\frac{2}{b_0}\bigl(b_1+\frac{M_0}{\bw}\bigr)$.
    Recall from Part I that $\crisk(\nuv^{\star})\le M_0$ by \eqref{eq:oracle-bounded}, that $\crisk(\nuv)\ge\bw\bigl(b_0\norm{\nuv}_{1}-b_1\bigr)$ by \eqref{eq:crisk-lower}, and that $\norm{\nuv^{\star}}_{1}\le\frac{1}{b_0}\bigl(b_1+\frac{M_0}{\bw}\bigr)$ by Lemma~\ref{lem:oracle-properties}(iii).
    First, since $\nuv\notin K$,
    \begin{equation*}
        \norm{\nuv-\nuv^{\star}}_{1}
        \le\norm{\nuv}_{1}+\norm{\nuv^{\star}}_{1}
        \le\norm{\nuv}_{1}+\frac{1}{b_0}\Bigl(b_1+\frac{M_0}{\bw}\Bigr)
        \le\frac{3}{2}\norm{\nuv}_{1}.
    \end{equation*}
    Hence
    \begin{align}
        \label{eq:outside-K}
        \crisk(\nuv)-\crisk(\nuv^{\star})
        &\ge\bw\bigl(b_0\norm{\nuv}_{1}-b_1\bigr)-M_0
        \ge\bw\bigl(b_0\norm{\nuv}_{1}-b_1\bigr)-\bw\bigl(\frac{b_0}{2}\norm{\nuv}_{1} - b_1\bigr)\nonumber\\
        &\ge\frac{\bw\,b_0}{2}\norm{\nuv}_{1}
        \ge\frac{\bw\,b_0}{3}\,\norm{\nuv-\nuv^{\star}}_{1}.
    \end{align}

    \medskip
    \noindent\textbf{Step II.2: inside $K$.}
    We will show in Step~II.5 that the Hessian of $\crisk$ at $\nuv^{\star}$ is positive definite:
    \begin{equation}
        \label{eq:hessian-pd}
        \nabla^{2}\crisk(\nuv^{\star})\succeq\mu_0\,I\qquad\text{with }\mu_0>0.
    \end{equation}
    Let us admit it for the moment.

    \medskip\noindent\textbf{(a) Close to $\nuv^{\star}$.}
    By Lemma~\ref{lem:oracle-properties}(iv), $|\muso{i}(x)|<\Vmax$ for all $x\in\X$ and $i\in\{1,2\}$. Since $\X$ is compact (\cref{ass:kernel}) and $x\mapsto\nuv^{\star}(x)$ is continuous (Part~I), $\delta_0:=\Vmax-\max_{x\in\X}\max(|\muso{1}(x)|,|\muso{2}(x)|)>0$. On the compact set $U=\{(x,\nuv)\in\X\times K:\ \norm{\nuv-\nuv^{\star}(x)}_{2}\le\delta_0/2\}$, both $\nu_1$ and $\nu_2$ lie in $[-\Vmax+\delta_0/2,\Vmax-\delta_0/2]\subset(-\Vmax,\Vmax)$, so $(x,\nuv)\mapsto\nabla^{2}\crisk(x,\nuv)$ is jointly continuous on $U$, hence uniformly continuous on $U$. This yields a single $\varepsilon\in(0,\delta_0/2]$, independent of $x$, such that $\nabla^{2}\crisk(x,\nuv)\succeq\frac{\mu_0}{2}I$ for all $x\in\X$ and all $\nuv\in K$ with $\norm{\nuv-\nuv^{\star}(x)}_{2}\le\varepsilon$.\\
    For $\nuv\in K$ with $\norm{\nuv-\nuv^{\star}}_{2}\le\varepsilon$, a second-order Taylor expansion then gives, with $\nuv_t=\nuv^{\star}+t\,(\nuv-\nuv^{\star})\in\Mset$,
    \begin{equation*}
        \crisk(\nuv)-\crisk(\nuv^{\star})=\bigl\langle\nabla\crisk(\nuv^{\star}),\nuv-\nuv^{\star}\bigr\rangle
        +\int_{0}^{1}(1-t)\,(\nuv-\nuv^{\star})^{\top}\nabla^{2}\crisk(\nuv_t)\,(\nuv-\nuv^{\star})\,\mathrm{d}t.
    \end{equation*}
    By the KKT conditions from before, $\langle\nabla\crisk(\nuv^{\star}),\nuv-\nuv^{\star}\rangle\ge0$ for all $\nuv\in\Mset$, hence
    \begin{equation*}
        \crisk(\nuv)-\crisk(\nuv^{\star})\ge\int_{0}^{1}(1-t)\,(\nuv-\nuv^{\star})^{\top}\nabla^{2}\crisk(\nuv_t)\,(\nuv-\nuv^{\star})\,\mathrm{d}t.
    \end{equation*}
    Now $\norm{\nuv-\nuv^{\star}}_{2}\le\varepsilon$ implies $\norm{\nuv_t-\nuv^{\star}}_{2}\le\varepsilon$, which implies $\nabla^{2}\crisk(\nuv_t)\succeq\frac{\mu_0}{2}I$, hence
    \begin{equation}
        \label{eq:inside-K-close}
        \crisk(\nuv)-\crisk(\nuv^{\star})\ge\frac{\mu_0}{2}\,\norm{\nuv-\nuv^{\star}}_{2}^{2}\int_{0}^{1}(1-t)\,\mathrm{d}t=\frac{\mu_0}{4}\,\norm{\nuv-\nuv^{\star}}_{2}^{2}.
    \end{equation}

    \medskip\noindent\textbf{(b) Far from $\nuv^{\star}$.}
    Consider now $\nuv\in K$ with $\norm{\nuv-\nuv^{\star}}_{2}\ge\varepsilon$. The set $K_{\varepsilon}=\bigl\{(x,\nuv)\in\X\times K:\ \norm{\nuv-\nuv^{\star}(x)}_{2}\ge\varepsilon\bigr\}$ is compact because it is closed ($\nuv^{\star}$ is continuous by Part I) in the compact set $\X\times K$. If it is empty, the final result applies by using only the previous case (a). Otherwise, on $K_{\varepsilon}$, $\nuv\neq\nuv^{\star}(x)$, so that, by \cref{ass:unique-min}, $\Delta\crisk(x,\nuv):=\crisk(x,\nuv)-\crisk\bigl(x,\nuv^{\star}(x)\bigr)>0$. Moreover, $\Delta\crisk$ is continuous on $K_{\varepsilon}$, and thus attains its minimum $\eta_{\varepsilon}=\min_{K_{\varepsilon}}\Delta\crisk>0$, which is independent of $x$. Hence
    \begin{equation}
        \label{eq:inside-K-far}
        \crisk(\nuv)-\crisk(\nuv^{\star})\ge\eta_{\varepsilon}=\eta_{\varepsilon}\times1\ge\frac{\eta_{\varepsilon}}{D^2}\,\norm{\nuv-\nuv^{\star}}_{2}^{2}.
    \end{equation}
    The last inequality comes from the fact that, for $\nuv\in K$, since $\nuv^{\star}\in\bar K$,
    \begin{equation*}
        \norm{\nuv-\nuv^{\star}}_{2}\le\norm{\nuv-\nuv^{\star}}_{1}\le\norm{\nuv}_{1}+\norm{\nuv^{\star}}_{1}
        \le\frac{2}{b_0}\Bigl(b_1+\frac{M_0}{\bw}\Bigr)+\frac{1}{b_0}\Bigl(b_1+\frac{M_0}{\bw}\Bigr)
        =\frac{3}{b_0}\Bigl(b_1+\frac{M_0}{\bw}\Bigr)=:D.
    \end{equation*}

    \medskip\noindent\textbf{(c) Combining the two cases.}
    From \eqref{eq:inside-K-close} and \eqref{eq:inside-K-far}, for all $\nuv\in K$,
    \begin{equation}
        \label{eq:inside-K}
        \crisk(\nuv)-\crisk(\nuv^{\star})\ge c_0\,\norm{\nuv-\nuv^{\star}}_{2}^{2}\ge\frac{c_0}{2}\,\norm{\nuv-\nuv^{\star}}_{1}^{2},
        \qquad\text{where}\qquad
        c_0=\min\Bigl(\frac{\mu_0}{4},\frac{\eta_{\varepsilon}}{D^{2}}\Bigr)>0.
    \end{equation}
    The constant $c_0$ is independent of $x$, since $\mu_0$, $\eta_{\varepsilon}$ and $D$ are.

    \medskip
    \noindent\textbf{Step II.3: combining outside and inside $K$.}
    Combining \eqref{eq:outside-K} (outside $K$) and \eqref{eq:inside-K} (inside $K$), for all $\nuv\in\Mset$,
    \begin{equation}
        \label{eq:pointwise-calibration}
        \norm{\nuv-\nuv^{\star}}_{1}\le\sqrt{\frac{2}{c_0}\bigl(\crisk(\nuv)-\crisk(\nuv^{\star})\bigr)}+\frac{3}{\bw\,b_0}\bigl(\crisk(\nuv)-\crisk(\nuv^{\star})\bigr).
    \end{equation}
    We then take the expectation with respect to $X$ and use Jensen's inequality. Let $\mub=(\mut{1},\mut{2})\in\Meas^{2}$ be an interval with $\mub\in\Mset$. Applying \eqref{eq:pointwise-calibration} with $\nuv=\mub(X)$, and writing as in Step~II.2 $\Delta\crisk\bigl(X,\mub(X)\bigr)=\crisk\bigl(X,\mub(X)\bigr)-\crisk\bigl(X,\mus(X)\bigr)\ge0$, gives
    \begin{align}
        \norm{\mub-\mus}_{\Lone}
        &=\EE_{X}\Bigl[\bigl|\mut{1}(X)-\muso{1}(X)\bigr|+\bigl|\mut{2}(X)-\muso{2}(X)\bigr|\Bigr]\nonumber\\
        &\le\EE_{X}\biggl[\sqrt{\frac{2}{c_0}\,\Delta\crisk\bigl(X,\mub(X)\bigr)}\,\biggr]+\frac{3}{\bw\,b_0}\,\EE_{X}\Bigl[\Delta\crisk\bigl(X,\mub(X)\bigr)\Bigr]\nonumber\\
        &\le\sqrt{\frac{2}{c_0}\,\EE_{X}\Bigl[\Delta\crisk\bigl(X,\mub(X)\bigr)\Bigr]}+\frac{3}{\bw\,b_0}\,\EE_{X}\Bigl[\Delta\crisk\bigl(X,\mub(X)\bigr)\Bigr]\qquad\text{(Jensen)}\nonumber\\
        &=\sqrt{\frac{2}{c_0}\bigl(\Risk(\mub)-\Rstar\bigr)}+\frac{3}{\bw\,b_0}\bigl(\Risk(\mub)-\Rstar\bigr),
        \label{eq:self-calibration}
    \end{align}
    where the last equality uses $\EE_{X}\bigl[\crisk\bigl(X,\mub(X)\bigr)\bigr]=\Risk(\mub)$ and \eqref{eq:bayes-pointwise}. This is item~2 of Theorem~\ref{thm:coverage-soft-full}: as expected, if we control the risks, we control the intervals.

    \medskip
    \noindent\textbf{Step II.5: the Hessian $\nabla^{2}\crisk(\nuv^{\star})$ is positive definite.}
    It remains to show \eqref{eq:hessian-pd}. Using the density $\pdens(x,\cdot)$ of \cref{ass:bounded-density}, the first-order derivatives \eqref{eq:dc-dnu1}--\eqref{eq:dc-dnu2} read
    \begin{align*}
        \frac{\partial\crisk}{\partial\nu_1}&=-\bw-\lampin\,\tau\,\EE\bigl[\TV-\nu_2\mid X=x\bigr]+\lampin\int_{\nu_1}^{\nu_2}(\tv-\nu_2)\,\pdens(x,\tv)\,\mathrm{d}\tv,\\
        \frac{\partial\crisk}{\partial\nu_2}&=\bw-\lampin\,\tau\,\EE\bigl[\TV-\nu_1\mid X=x\bigr]+\lampin\int_{\nu_1}^{\nu_2}(\tv-\nu_1)\,\pdens(x,\tv)\,\mathrm{d}\tv.
    \end{align*}
    Therefore, by the Leibniz integral rule,
    \begin{align*}
        \frac{\partial^{2}\crisk}{\partial\nu_1^{2}}
        &=\frac{\partial}{\partial\nu_1}\Bigl[\lampin\int_{\nu_1}^{\nu_2}(\tv-\nu_2)\,\pdens(x,\tv)\,\mathrm{d}\tv\Bigr]
        =-\lampin\,(\nu_1-\nu_2)\,\pdens(x,\nu_1)
        =\lampin\,(\nu_2-\nu_1)\,\pdens(x,\nu_1),\\[1ex]
        \frac{\partial^{2}\crisk}{\partial\nu_2^{2}}
        &=\frac{\partial}{\partial\nu_2}\Bigl[\lampin\int_{\nu_1}^{\nu_2}(\tv-\nu_1)\,\pdens(x,\tv)\,\mathrm{d}\tv\Bigr]
        =\lampin\,(\nu_2-\nu_1)\,\pdens(x,\nu_2),\\[1ex]
        \frac{\partial^{2}\crisk}{\partial\nu_1\,\partial\nu_2}
        &=\lampin\,\tau-\lampin\int_{\nu_1}^{\nu_2}\pdens(x,\tv)\,\mathrm{d}\tv
        =\lampin\,\Bigl(\tau-\PP\bigl(\nu_1\le\TV\le\nu_2\mid X=x\bigr)\Bigr).
    \end{align*}
    In particular, $\nabla^{2}\crisk$ is continuous since $\pdens$ is continuous by \cref{ass:bounded-density}. At the optimum, recalling that $\covs(x)=\PP\bigl(\muso{1}(x)\le\TV\le\muso{2}(x)\mid X=x\bigr)$ and $\wstar(x)=\muso{2}(x)-\muso{1}(x)$,
    \begin{equation*}
        \nabla^{2}\crisk\bigl(\nuv^{\star}(x)\bigr)=
        \begin{pmatrix}
            \lampin\,\wstar(x)\,\pdens\bigl(x,\muso{1}(x)\bigr) & \lampin\bigl[\tau-\covs(x)\bigr]\\[1ex]
            \lampin\bigl[\tau-\covs(x)\bigr] & \lampin\,\wstar(x)\,\pdens\bigl(x,\muso{2}(x)\bigr)
        \end{pmatrix}.
    \end{equation*}
    By \cref{ass:oracle}, $\nuv^{\star}(x)$ lies in the interior of $\Mset$, so that \eqref{eq:oracle-coverage} is an equality (see Part~I), that is $\lampin\bigl[\tau-\covs(x)\bigr]=\frac{2\bw}{\wstar(x)}$, and the off-diagonal terms simplify:
    \begin{equation*}
        \nabla^{2}\crisk(\nuv^{\star})=
        \begin{pmatrix}
            \lampin\,\wstar(x)\,\pdens\bigl(x,\muso{1}(x)\bigr) & \dfrac{2\bw}{\wstar(x)}\\[2ex]
            \dfrac{2\bw}{\wstar(x)} & \lampin\,\wstar(x)\,\pdens\bigl(x,\muso{2}(x)\bigr)
        \end{pmatrix}.
    \end{equation*}
    By \cref{ass:oracle}, the density is bounded from below by $\pmin>0$ at the optimum, so that
    \begin{align*}
        \det\nabla^{2}\crisk(\nuv^{\star})
        &=\lampin^{2}\,\wstar(x)^{2}\,\pdens\bigl(x,\muso{1}(x)\bigr)\,\pdens\bigl(x,\muso{2}(x)\bigr)-\frac{4\bw^{2}}{\wstar(x)^{2}}\\
        &\ge\lampin^{2}\,\wstar(x)^{2}\,\pmin^{2}-\frac{4\bw^{2}}{\wstar(x)^{2}}\\
        &=\Bigl(\lampin\,\wstar(x)\,\pmin+\frac{2\bw}{\wstar(x)}\Bigr)\Bigl(\lampin\,\wstar(x)\,\pmin-\frac{2\bw}{\wstar(x)}\Bigr),
    \end{align*}
    which is positive if and only if $\lampin\,\wstar(x)\,\pmin-\frac{2\bw}{\wstar(x)}>0
        \quad\Longleftrightarrow\quad
        \lampin\,\wstar(x)^{2}\,\pmin>2\bw$, and, since $\wstar(x)\ge\wmin$, a sufficient condition is $\wmin^{2}\,\pmin>\frac{2\bw}{\lampin}$, which is the condition of \cref{ass:oracle}. Since the diagonal terms of $\nabla^{2}\crisk(\nuv^{\star})$ are positive, $\nabla^{2}\crisk(\nuv^{\star})$ is then positive definite. More precisely, the smallest eigenvalue of a symmetric $2\times2$ matrix is at least its smallest diagonal term minus the absolute value of its off-diagonal term, so that
    \begin{equation*}
        \nabla^{2}\crisk(\nuv^{\star})\succeq\Bigl(\lampin\,\wstar(x)\,\pmin-\frac{2\bw}{\wstar(x)}\Bigr)I\succeq\mu_0\,I,
        \qquad
        \mu_0=\lampin\,\wmin\,\pmin-\frac{2\bw}{\wmin}>0.
    \end{equation*}
    This is \eqref{eq:hessian-pd}, with a constant $\mu_0$ that does not depend on $x$.

    \paragraph{Part III: control of the risks.}
    To conclude, we want to use the inequality \eqref{eq:self-calibration} with $\mub=\mub_{\thethat}$, our estimated interval. This interval is measurable with values in $\Mset$, and the risk term that appears is $Risk(\mub_{\thethat})-\Rstar$, where $\Rstar=\inf_{\substack{\mub\in\Meas^{2}\\ \mub\in\Mset}}\Risk(\mub)$. The subtlety is that the optimization spaces for $\mub_{\thethat}$ (intervals built from functions of $\Fmod$) and for $\mus$ (measurable intervals with values in $\Mset$) are not the same, and this has to be reconciled in order to bound this difference. The argument has two ingredients: an approximation step (intervals built from functions of $\Fmod$ get arbitrarily close to $\Rstar$, possibly with large norms), and an estimation step (a uniform deviation bound over a ball of radius $a_{\max}$, with a regularization term that penalizes the norms). Note that we never assume that the best risk $\Rmod$ over $\Fmod$ is attained. \\
    For the approximation step, we will prove that $\Rstar=\Rmod$. We first show that our loss is locally Lipschitz. Recall that $\loss(\tv,\nuv)=\bw\,(\nu_2-\nu_1)+\lampin\,\pinball\bigl((\tv-\nu_1)(\tv-\nu_2)\bigr)$. Hence, for $\nuv=(\nu_1,\nu_2)$ and $\nuv'=(\nu_1',\nu_2')$ in $\Mset$,
    \begin{align*}
        \bigl|\loss(\tv,\nuv)-\loss(\tv,\nuv')\bigr|
        &=\Bigl|\bw\,(\nu_2-\nu_2')-\bw\,(\nu_1-\nu_1')\\
        &\qquad+\lampin\,\pinball\bigl((\tv-\nu_1)(\tv-\nu_2)\bigr)-\lampin\,\pinball\bigl((\tv-\nu_1')(\tv-\nu_2')\bigr)\Bigr|\\
        &\le\bw\,\norm{\nuv-\nuv'}_{1}+\lampin\,\Bigl|\pinball\bigl((\tv-\nu_1)(\tv-\nu_2)\bigr)-\pinball\bigl((\tv-\nu_1')(\tv-\nu_2')\bigr)\Bigr|\\
        &\le\bw\,\norm{\nuv-\nuv'}_{1}+\lampin\,\Mtau\,\bigl|(\tv-\nu_1)(\tv-\nu_2)-(\tv-\nu_1')(\tv-\nu_2')\bigr|,
    \end{align*}
    since $\pinball$ is $\Mtau$-Lipschitz, as already seen. Moreover, expanding both products,
    \begin{equation*}
        (\tv-\nu_1)(\tv-\nu_2)-(\tv-\nu_1')(\tv-\nu_2')=(\tv-\nu_2)(\nu_1'-\nu_1)+(\tv-\nu_1')(\nu_2'-\nu_2).
    \end{equation*}
    Therefore
    \begin{align*}
        \bigl|\loss(\tv,\nuv)-\loss(\tv,\nuv')\bigr|
        &\le\bw\,\norm{\nuv-\nuv'}_{1}+\lampin\,\Mtau\,\bigl|(\tv-\nu_2)(\nu_1'-\nu_1)+(\tv-\nu_1')(\nu_2'-\nu_2)\bigr|\\
        &\le\bw\,\norm{\nuv-\nuv'}_{1}+\lampin\,\Mtau\,\bigl(|\tv-\nu_2|\,|\nu_1-\nu_1'|+|\tv-\nu_1'|\,|\nu_2-\nu_2'|\bigr).
    \end{align*}
    For $\norm{\nuv}_{\infty},\norm{\nuv'}_{\infty}\le m$, and since $|\tv|\le\Vmax$,
    \begin{align*}
        \bigl|\loss(\tv,\nuv)-\loss(\tv,\nuv')\bigr|
        &\le\bw\,\norm{\nuv-\nuv'}_{1}+\lampin\,\Mtau\,\bigl((\Vmax+m)\,|\nu_1-\nu_1'|+(\Vmax+m)\,|\nu_2-\nu_2'|\bigr)\\
        &=\bigl(\bw+\lampin\,\Mtau\,(\Vmax+m)\bigr)\,\norm{\nuv-\nuv'}_{1}.
    \end{align*}
    By \citep[Definition~2.18]{steinwart2008}, $\loss$ is thus locally Lipschitz continuous, with constant $M_{m}=\bw+\lampin\Mtau(\Vmax+m)$.\\
    Now, recall from Part I that the oracle interval $\mus$ is continuous, with $|\muso{j}(x)|<\Vmax$ for all $x\in\X$ and $j\in\{1,2\}$ by Lemma~\ref{lem:oracle-properties}(iv), and $\Risk(\mus)=\Rstar$. The associated functions $\bfun^{\star}=(\fc{1}^{\star},\fc{2}^{\star})=\Tmat^{-1}\mus$ are thus continuous, and since the entries of $\Tmat^{-1}$ are bounded by $1$ in absolute value, $\norm{\fc{j}^{\star}}_{\infty}\le2\norm{\mus}_{\infty}\le2\Vmax$ for $j\in\{1,2\}$. 
    Let $\kappa\in(0,1]$. For $j\in\{1,2\}$, denote by $\Hk_j$ the RKHS in which $\fc{j}$ is searched for, whose kernel is universal on the compact $\X$ by \cref{ass:kernel}. If $\fc{j}$ is searched for in the RKHS $\Hk_j$, then there is $\rkhsel_j\in\Hk_j$ with $\norm{\gfun{\rkhsel_j}-\fc{j}^{\star}}_{\infty}\le\kappa$. Conversely, if $\fc{j}$ is a kSoS function with RKHS $\Hk_j$, then $\fc{j}^{\star}\ge0$, so that $\sqrt{\fc{j}^{\star}}$ is continuous and there is $g_j\in\Hk_j$ with $\norm{g_j-\sqrt{\fc{j}^{\star}}}_\infty\le\eta$. This implies $\norm{g_j^2-\fc{j}^{\star}}_\infty\le\eta\bigl(2\norm{\sqrt{\fc{j}^{\star}}}_\infty+\eta\bigr)\le\eta\bigl(2\sqrt{2\Vmax}+\eta\bigr)\le\kappa$ as long as $\eta$ is small enough, and $g_j^2=\ffun{g_j\otimes g_j}$ is a kSoS function with operator $g_j\otimes g_j\in\StcOp{\Hk_j}$. This implies, in all cases, that $\bigl|\mu_{i}(x)-\muso{i}(x)\bigr|=\bigl|\Trow{i}\bigl(\bfun(x)-\bfun^{\star}(x)\bigr)\bigr|\le2\kappa$, hence $\norm{\mub(x)-\mus(x)}_{1}\le4\kappa$.
    We then apply the local Lipschitz continuity proved above with $\nuv=\mub(x)$ and $\nuv'=\mus(x)$. To this end, recall from Lemma~\ref{lem:oracle-properties}(iii) that $\norm{\mus(x)}_{\infty}\le\norm{\mus(x)}_{1}\le\frac{1}{b_0}\bigl(b_1+\frac{M_0}{\bw}\bigr)$, and, by the triangle inequality and since $\kappa\le1$, $\norm{\mub(x)}_{\infty}\le\norm{\mub(x)}_{1}\le\norm{\mus(x)}_{1}+\norm{\mub(x)-\mus(x)}_{1}\le\frac{1}{b_0}\Bigl(b_1+\frac{M_0}{\bw}\Bigr)+4$. We can thus take $m=4+\frac{1}{b_0}\bigl(b_1+\frac{M_0}{\bw}\bigr)$ in the local Lipschitz continuity.
    Hence, for all $x\in\X$ and $|\tv|\le\Vmax$, $\bigl|\loss\bigl(\tv,\mub(x)\bigr)-\loss\bigl(\tv,\mus(x)\bigr)\bigr|
        \le M_{m}\norm{\mub(x)-\mus(x)}_{1}
        \le4M_{m}\kappa$, with $M_{m}=\bw+\lampin\,\Mtau\,(\Vmax+m)$.
    Thus
    \begin{equation*}
        \Risk(\mub)\le\Rstar+4M_{m}\kappa,
    \end{equation*}
    and choosing $\kappa=\min\bigl(1,\varepsilon/(4M_{m})\bigr)$ gives $\Risk(\mub)\le\Rstar+\varepsilon$ for any $\varepsilon>0$.
    In other words, for any $\varepsilon>0$, the parameter $\thet^{\varepsilon}$ made of the $\rkhsel_j$ and $g_j\otimes g_j$ above has an interval $\mub_{\thet^{\varepsilon}}=\mub$ which attains the optimal risk up to an $\varepsilon$ tolerance, such that $\nuc{g_j\otimes g_j}=\fro{g_j\otimes g_j}=\norm{g_j}^2_{\Hk_j}<\infty$ and $\norm{\rkhsel_j}_{\Hk_j}<\infty$, which implies $N(\thet^{\varepsilon})<\infty$.\\
    We can now turn to the decomposition of the excess risk. Fix $\varepsilon>0$ and the parameter $\thet^{\varepsilon}$ defined just above, with $\Risk(\mub_{\thet^{\varepsilon}})\le\Rstar+\varepsilon$, and write $\bfun^{\varepsilon}=(\fc{1}^{\varepsilon},\fc{2}^{\varepsilon})$ its functions, so that $\mub_{\thet^{\varepsilon}}=\Tmat\bfun^{\varepsilon}$. Similarly, write $\hat{\bfun}=(\hat{f}_{1},\hat{f}_{2})$ the functions of the estimator, so that $\mub_{\thethat}=\Tmat\hat{\bfun}$. We also introduce $\Fcl_{\Low}$ and $\Fcl_{\Up}$ the common-radius classes, built from the classes $\Fcl_{\Aop,\rad}$ and $\Fcl_{\rkhsel,\rad}$ introduced in Section~\ref{app:notation} with the radius $a_{\max}$ defined after the assumptions,
    \begin{equation*}
        \Fcl_{\Low}=\begin{cases}
            \Fcl_{\Aop,a_{\max}}\ \text{on }\Hk_{\Low} & \text{for centered intervals},\\
            \Fcl_{\rkhsel,a_{\max}}\ \text{on }\Hk_{\Low} & \text{for non-centered intervals},
        \end{cases}
        \qquad
        \Fcl_{\Up}=\Fcl_{\Aop,a_{\max}}\ \text{on }\Hk_{\Up}\quad\text{for both}.
    \end{equation*}
    Observe that, since $\thethat$ is a global minimizer (\cref{ass:global-min}), $\Riskn(\mub_{\thethat})+\Reg(\thethat)\le\Riskn(0)+\Reg(0)=\frac{\lampin\,\tau}{n}\sum_{i=1}^{n}\tv_i^{2}\le M_0=\lampin\,\tau\,\Vmax^{2}$. All the terms of $\Riskn(\mub_{\thethat})+\Reg(\thethat)$ are non-negative, so the regularization of each learned function is bounded by $M_0$, and we can apply Proposition~\ref{prop:class-bounded-reg} with $B=M_0$ to get the norm bounds $a_{\Low}$ and $a_{\Up}$, as defined before Theorem~\ref{thm:coverage-soft-full}. Since $a_{\Low},a_{\Up}\le a_{\max}$, we thus have $\hat{\bfun}\in\Fcl_{\Low}\times\Fcl_{\Up}$. In addition according to Table~\ref{tab:soft-constants}, the condition $a_{\max}\ge \max\bigl(N(\thet^{\varepsilon}),\sqrt{N(\thet^{\varepsilon})}\bigr)$, implies $\bfun^{\varepsilon}\in\Fcl_{\Low}\times\Fcl_{\Up}$. Indeed, for centered intervals, $\thet^{\varepsilon}=(\Aop^{\varepsilon}_{\Low},\Aop^{\varepsilon}_{\Up})$ and, since $\fro{\cdot}\le\nuc{\cdot}$, $\fro{\Aop^{\varepsilon}_{\bullet}}\le\nuc{\Aop^{\varepsilon}_{\bullet}}\le N(\thet^{\varepsilon})\le a_{\max}$ for $\bullet\in\{\Low,\Up\}$. For non-centered intervals, $\thet^{\varepsilon}=(\rkhsel^{\varepsilon}_{\Low},\Aop^{\varepsilon}_{\Up})$, and similarly $\fro{\Aop^{\varepsilon}_{\Up}}\le\nuc{\Aop^{\varepsilon}_{\Up}}\le N(\thet^{\varepsilon})\le a_{\max}$, while $\norm{\rkhsel^{\varepsilon}_{\Low}}_{\Hk_{\Low}}\le\sqrt{N(\thet^{\varepsilon})}\le a_{\max}$. Now, we apply Lemma~\ref{lem:finite-infinite}~(ii,iv) to each component of $\thet^{\varepsilon}$  to get $\tilde\thet^\varepsilon\in\Thet$ with $\mub_{\tilde\thet^\varepsilon}(x_i)=\mub_{\thet^\varepsilon}(x_i)$ for all $i$ such that $\Riskn(\mub_{\tilde{\thet}^{\varepsilon}})=\Riskn(\mub_{\thet^{\varepsilon}})$, and $\Reg(\tilde\thet^\varepsilon)\le\Reg(\thet^\varepsilon)\le\Lambda N(\thet^\varepsilon)$. Since $\thethat$ minimizes $\thet\mapsto\Riskn(\mub_{\thet})+\Reg(\thet)$ (\cref{ass:global-min}) and $\tilde{\thet}^{\varepsilon}$ is feasible, we have
    \begin{equation*}
        \Riskn(\mub_{\thethat})+\Reg(\thethat)\le\Riskn(\mub_{\tilde{\thet}^{\varepsilon}})+\Reg(\tilde{\thet}^{\varepsilon})\le \Riskn(\mub_{\thet^{\varepsilon}}) + \Lambda N(\thet^{\varepsilon}),
    \end{equation*}
    which implies, since $\Reg\ge0$, $\Riskn(\mub_{\thethat})-\Riskn(\mub_{\thet^{\varepsilon}})\le\Lambda N(\thet^{\varepsilon})$. Defining $\Delta_n=\sup_{\bfun\in\Fcl_{\Low}\times\Fcl_{\Up}}\bigl|\Riskn(\Tmat\bfun)-\Risk(\Tmat\bfun)\bigr|$, we then deduce, since $\hat{\bfun},\,\bfun^{\varepsilon}\in\Fcl_{\Low}\times\Fcl_{\Up}$:
    \begin{align}
        \Risk(\mub_{\thethat})-\Rstar
        &=\Bigl[\Risk(\mub_{\thethat})-\Riskn(\mub_{\thethat})\Bigr]
        &&\bigl(\le\Delta_n\bigr)\nonumber\\
        &\quad+\Bigl[\Riskn(\mub_{\thethat})-\Riskn(\mub_{\thet^{\varepsilon}})\Bigr]
        &&\bigl(\le\Lambda N(\thet^{\varepsilon})\bigr)\nonumber\\
        &\quad+\Bigl[\Riskn(\mub_{\thet^{\varepsilon}})-\Risk(\mub_{\thet^{\varepsilon}})\Bigr]
        &&\bigl(\le\Delta_n\bigr)\nonumber\\
        &\quad+\Bigl[\Risk(\mub_{\thet^{\varepsilon}})-\Rstar\Bigr]&&\bigl(\le\varepsilon\bigr)\nonumber\\
        &\le2\Delta_n+\Lambda N(\thet^{\varepsilon})+\varepsilon.
        \label{eq:risk-decomposition}
    \end{align}

    \noindent Finally, we can control $\Delta_n$. For $\bfun=(\fc{1},\fc{2})\in\Fcl_{\Low}\times\Fcl_{\Up}$ such that $\mub=\Tmat\bfun$, since $\kernel(x,x)=1$ for all $x\in\X$ by \cref{ass:kernel}, we have $|\ffun{\Aop}(x)|\le\fro{\Aop}\le a_{\max}$ and $|\gfun{\rkhsel}(x)|\le\norm{\rkhsel}_{\Hk}\le a_{\max}$, so that $\norm{\fc{j}}_{\infty}\le a_{\max}$ for $j\in\{1,2\}$.
    For centered intervals, $|\mu_1(x)|=|\fc{1}(x)|\le a_{\max}$ and $|\mu_2(x)|=|\fc{2}(x)|\le a_{\max}$, and for non-centered intervals, $|\mu_1(x)|=|\fc{1}(x)|\le a_{\max}$ and $|\mu_2(x)|=|\fc{1}(x)+\fc{2}(x)|\le2a_{\max}$.
    In both cases, $|\mu_j(x)|\le2a_{\max}$ for $j\in\{1,2\}$, and the width satisfies $0\le\mu_2(x)-\mu_1(x)\le2a_{\max}$.
    Moreover, since $\pinball$ is $\Mtau$-Lipschitz with $\pinball(0)=0$, for $|\tv|\le\Vmax$,
    \begin{equation*}
        \pinball\bigl((\tv-\mu_1(x))(\tv-\mu_2(x))\bigr)\le\Mtau\,\bigl(|\tv|+|\mu_1(x)|\bigr)\bigl(|\tv|+|\mu_2(x)|\bigr)\le\Mtau(\Vmax+2a_{\max})^{2}.
    \end{equation*}
    We thus have $0\le\loss\bigl(\tv,\mub(x)\bigr)\le2\bw a_{\max}+\lampin\Mtau(\Vmax+2a_{\max})^{2}$ for $\bfun\in\Fcl_{\Low}\times\Fcl_{\Up}$. Under \cref{ass:fixed-center}, by a two-sided version of \citet[Theorem~3.3]{mohri2018} with loss bounded by $2\bw a_{\max}+\lampin\Mtau(\Vmax+2a_{\max})^{2}$ instead of $1$, with probability at least $1-\delta$,
    \begin{equation}
        \label{eq:mohri}
        2\Delta_n\le4\,\Rad(\Lcl)+6\bigl[2\bw a_{\max}+\lampin\Mtau(\Vmax+2a_{\max})^{2}\bigr]\sqrt{\frac{\log(4/\delta)}{2n}},
    \end{equation}
    where $\Rad(\Lcl)$ is the empirical Rademacher complexity of the loss class
    \begin{equation*}
        \begin{aligned}
        \Lcl=\Bigl\{&(x,\tv)\mapsto\loss\bigl(\tv,\Tmat\bfun(x)\bigr)=\bw\bigl(\mu_2(x)-\mu_1(x)\bigr)+\lampin\,\pinball\bigl((\tv-\mu_1(x))(\tv-\mu_2(x))\bigr),\\
        &\text{with }\mub=\Tmat\bfun,\ \bfun\in\Fcl_{\Low}\times\Fcl_{\Up}\Bigr\}.
        \end{aligned}
    \end{equation*}
    Equivalently, with the interval mean $\muc$ and half-width $\muw$ of the interval $\mub=\Tmat\bfun$ introduced in Section~\ref{app:notation}, we have $\mu_2-\mu_1=2\muw$ and $(\tv-\mu_1)(\tv-\mu_2)=(\tv-\muc)^{2}-\muw^{2}$, so that
    \begin{equation*}
        \Lcl=\Bigl\{(x,\tv)\mapsto2\bw\,\muw(x)+\lampin\,\pinball\bigl((\tv-\muc(x))^{2}-\muw(x)^{2}\bigr),\ \text{with }\mub=\Tmat\bfun,\ \bfun\in\Fcl_{\Low}\times\Fcl_{\Up}\Bigr\}.
    \end{equation*}
    We now have to compute $\Rad(\Lcl)$, and we use the function classes of the interval mean and the half-width of Lemma~\ref{lem:rademacher}, $\Fcl_{\muc,a_{\max},a_{\max}}$ and $\Fcl_{\muw,a_{\max},a_{\max}}$.
    By sub-additivity of the supremum,
    \begin{equation}
        \label{eq:rad-split}
        \begin{aligned}
        \Rad(\Lcl)\le{}&2\bw\,\Rad(\Fcl_{\muw,a_{\max},a_{\max}})\\
        &+\lampin\,\Rad\Bigl(\Bigl\{\pinball\bigl((\tv-\muc)^{2}-\muw^{2}\bigr):\ (\muc,\muw)\in\Fcl_{\muc,a_{\max},a_{\max}}\times\Fcl_{\muw,a_{\max},a_{\max}}\Bigr\}\Bigr).
        \end{aligned}
    \end{equation}
    Since $\pinball$ is $\Mtau$-Lipschitz, we have
    \begin{align*}
        \Rad\Bigl(\Bigl\{\pinball\bigl((\tv-\muc)^{2}-\muw^{2}\bigr)\Bigr\}\Bigr)
        &\le\Mtau\,\Rad\Bigl(\Bigl\{(\tv-\muc)^{2}-\muw^{2}:\\
        &\qquad(\muc,\muw)\in\Fcl_{\muc,a_{\max},a_{\max}}\times\Fcl_{\muw,a_{\max},a_{\max}}\Bigr\}\Bigr)\\
        &\le\Mtau\Bigl[\Rad\Bigl(\Bigl\{(\tv-\muc)^{2}:\ \muc\in\Fcl_{\muc,a_{\max},a_{\max}}\Bigr\}\Bigr)\\
        &\qquad+\Rad\Bigl(\Bigl\{\muw^{2}:\ \muw\in\Fcl_{\muw,a_{\max},a_{\max}}\Bigr\}\Bigr)\Bigr].
    \end{align*}
    We now treat each term separately.
    Recall from Step~III.2 that $\norm{\fc{j}}_{\infty}\le a_{\max}$ for $j\in\{1,2\}$. For centered intervals, $\muc=\frac{1}{2}(\fc{2}-\fc{1})$ and $\muw=\frac{1}{2}(\fc{1}+\fc{2})$, and for non-centered intervals, $\muc=\fc{1}+\frac{1}{2}\fc{2}$ and $\muw=\frac{1}{2}\fc{2}$, so that in both cases $\norm{\muc}_{\infty}\le\frac{3}{2}a_{\max}$ and $\norm{\muw}_{\infty}\le a_{\max}$.
    \begin{itemize}
        \item For $i\in\intset{n}$, the function $u\mapsto(\tv_i-u)^{2}$ has derivative $-2(\tv_i-u)$, so it is Lipschitz with constant $2\bigl(\Vmax+\frac{3}{2}a_{\max}\bigr)=2\Vmax+3a_{\max}$ on $\{|u|\le\frac{3}{2}a_{\max}\}$. Hence,
        \begin{equation*}
            \Rad\Bigl(\Bigl\{(\tv-\muc)^{2}:\ \muc\in\Fcl_{\muc,a_{\max},a_{\max}}\Bigr\}\Bigr)\le(2\Vmax+3a_{\max})\,\Rad(\Fcl_{\muc,a_{\max},a_{\max}}).
        \end{equation*}
        \item The function $u\mapsto u^{2}$ has derivative $2u$, so it is Lipschitz with constant $2a_{\max}$ on $\{|u|\le a_{\max}\}$. Hence,
        \begin{equation*}
            \Rad\Bigl(\Bigl\{\muw^{2}:\ \muw\in\Fcl_{\muw,a_{\max},a_{\max}}\Bigr\}\Bigr)\le2a_{\max}\,\Rad(\Fcl_{\muw,a_{\max},a_{\max}}).
        \end{equation*}
    \end{itemize}
    Putting everything together, \eqref{eq:rad-split} gives
    \begin{equation*}
        \Rad(\Lcl)\le2\bw\,\Rad(\Fcl_{\muw,a_{\max},a_{\max}})+\lampin\Mtau\Bigl[(2\Vmax+3a_{\max})\,\Rad(\Fcl_{\muc,a_{\max},a_{\max}})+2a_{\max}\,\Rad(\Fcl_{\muw,a_{\max},a_{\max}})\Bigr].
    \end{equation*}
    Finally, since $\kernel(x,x)=1$ for all $x\in\X$ by \cref{ass:kernel}, Lemma~\ref{lem:rademacher}(c)--(d) with $\rad_1=\rad_2=a_{\max}$ gives, in both cases, $\Rad(\Fcl_{\muc,a_{\max},a_{\max}})\le\frac{3a_{\max}}{2\sqrt{n}}$ and $\Rad(\Fcl_{\muw,a_{\max},a_{\max}})\le\frac{a_{\max}}{\sqrt{n}}$, hence
    \begin{equation}
        \label{eq:rad-final}
        \Rad(\Lcl)\le\Bigl[2\bw+\lampin\Mtau\Bigl(3\Vmax+\frac{13}{2}a_{\max}\Bigr)\Bigr]\frac{a_{\max}}{\sqrt{n}}.
    \end{equation}
    To get the final inequality on the excess risk, we plug \eqref{eq:rad-final} and \eqref{eq:mohri} into \eqref{eq:risk-decomposition}: for every $\varepsilon>0$, every $\delta\in(0,1)$ and every $n$ such that $a_{\max}\ge \max\bigl(N(\thet^{\varepsilon}),\sqrt{N(\thet^{\varepsilon})}\bigr)$, with probability at least $1-\delta$,
    \begin{equation}
        \label{eq:excess-risk}
        \begin{aligned}
            0\le\Risk(\mub_{\thethat})-\Rstar\ \le\ {}&4\Bigl[2\bw+\lampin\Mtau\Bigl(3\Vmax+\frac{13}{2}a_{\max}\Bigr)\Bigr]\frac{a_{\max}}{\sqrt{n}}\\
            &+6\Bigl[2\bw a_{\max}+\lampin\Mtau(\Vmax+2a_{\max})^{2}\Bigr]\sqrt{\frac{\log(4/\delta)}{2n}}\\
            &+\Lambda N(\thet^{\varepsilon})+\varepsilon,
        \end{aligned}
    \end{equation}
    which is item~3 of Theorem~\ref{thm:coverage-soft-full}. \\
    The question is now to show that the difference between the risks tends to $0$ in probability when $n\to+\infty$, by letting the regularization parameters tend to $0$. But this is not sufficient, because we must also guarantee that the terms in $a_{\max}$ tend to $0$.
    Assume that all the regularization parameters are equal to $\Lambda$, that is $\lamone[\Low]=\lamtwo[\Low]=\lamone[\Up]=\lamtwo[\Up]=\Lambda$ for centered intervals and $\lamg=\lamone[\Up]=\lamtwo[\Up]=\Lambda$ for non-centered intervals, $a_{\Low}=O\bigl(\Lambda^{-1/2}\bigr)$, $a_{\Up}=O\bigl(\Lambda^{-1/2}\bigr)$, so that $a_{\max}=O\bigl(\Lambda^{-1/2}\bigr)$,
    and then
    \begin{equation*}
        \Rad(\Lcl)=O\Bigl(\frac{a_{\max}^{2}}{\sqrt{n}}\Bigr)=O\biggl(\frac{\Lambda^{-1}}{n^{1/2}}\biggr),
    \end{equation*}
    which tends to $0$ if $\Lambda^{-1}/n^{1/2}\to0$. It suffices to take $\Lambda=n^{-\gamma}$ with $0<\gamma<\frac12$ (so that the regularization term $\Lambda N(\thet^{\varepsilon})$ of \eqref{eq:excess-risk} also tends to $0$). Denoting by $T_n(\delta)$ the sum of the first two terms of the right-hand side of \eqref{eq:excess-risk}, this implies
    \begin{equation*}
        T_n(\delta)=O\Bigl(\frac{a_{\max}^{2}}{\sqrt n}\Bigr)\Bigl(1+\sqrt{\log(4/\delta)}\Bigr)=O\Bigl(n^{\gamma-1/2}\bigl(1+\sqrt{\log(4/\delta)}\bigr)\Bigr)\xrightarrow[n\to\infty]{}0\qquad\text{for each fixed }\delta.
    \end{equation*}
    Now fix $\eta>0$ and $\delta\in(0,1)$. We first choose $\varepsilon=\eta/3$ and the parameter $\thet^{\varepsilon}$ with $\Risk(\mub_{\thet^{\varepsilon}})\le\Rstar+\varepsilon$ defined in Step~III.1, with $N(\thet^{\varepsilon})<\infty$, which is a fixed number. Since $a_{\max}\to\infty$ and $\Lambda=n^{-\gamma}\to0$, there is $n_0$ such that for all $n\ge n_0$: $a_{\max}\ge \max\bigl(N(\thet^{\varepsilon}),\sqrt{N(\thet^{\varepsilon})}\bigr)$, $T_n(\delta)\le\eta/3$ and $n^{-\gamma}N(\thet^{\varepsilon})\le\eta/3$. By \eqref{eq:excess-risk}, $\PP\bigl(\Risk(\mub_{\thethat})-\Rstar>\eta\bigr)\le\delta$ for all $n\ge n_0$. As $\delta$ and $\eta$ are arbitrary,
    \begin{equation}
        \label{eq:excess-risk-cv}
        \Risk(\mub_{\thethat})-\Rstar=\Risk(\mub_{\thethat})-\Rmod\ \xrightarrow{\ \PP\ }\ 0.
    \end{equation}

    \paragraph{Part IV: conclusion.} For the convergence of the estimated intervals, Part~II, applied to $\mub_{\thethat}$, gives by \eqref{eq:self-calibration}
        \begin{equation*}
            \norm{\mub_{\thethat}-\mus}_{\Lone}\le\sqrt{\frac{2}{c_0}\bigl(\Risk(\mub_{\thethat})-\Rstar\bigr)}+\frac{3}{\bw\,b_0}\bigl(\Risk(\mub_{\thethat})-\Rstar\bigr).
        \end{equation*}
        Part~III then gives that $\Risk(\mub_{\thethat})-\Rstar=\Risk(\mub_{\thethat})-\Rmod$ tends to $0$ in probability, see \eqref{eq:excess-risk-cv}, and therefore
        \begin{equation}
            \label{eq:f-cv}
            \norm{\mub_{\thethat}-\mus}_{\Lone}\ \xrightarrow{\ \PP\ }\ 0.
        \end{equation}

    It remains to assemble the final result on the coverages. With the density assumption of \cref{ass:bounded-density}, the test-conditional coverage of our estimated intervals is $\covh(x)=\int_{\mut[\thethat]{1}(x)}^{\mut[\thethat]{2}(x)}\pdens(x,\tv)\,\mathrm{d}\tv$, and the test-conditional coverage of the oracle intervals is $\covs(x)=\int_{\muso{1}(x)}^{\muso{2}(x)}\pdens(x,\tv)\,\mathrm{d}\tv$. Now,
    \begin{equation*}
        \covh(x)=\int_{\mut[\thethat]{1}(x)}^{\muso{1}(x)}\pdens(x,\tv)\,\mathrm{d}\tv
        +\covs(x)
        +\int_{\muso{2}(x)}^{\mut[\thethat]{2}(x)}\pdens(x,\tv)\,\mathrm{d}\tv,
    \end{equation*}
    hence
    \begin{equation*}
        \begin{aligned}
        \bigl|\covh(x)-\covs(x)\bigr|&\le\biggl|\int_{\mut[\thethat]{1}(x)}^{\muso{1}(x)}\pdens(x,\tv)\,\mathrm{d}\tv\biggr|+\biggl|\int_{\muso{2}(x)}^{\mut[\thethat]{2}(x)}\pdens(x,\tv)\,\mathrm{d}\tv\biggr|\\
        &\le\Ldens\Bigl(\bigl|\mut[\thethat]{1}(x)-\muso{1}(x)\bigr|+\bigl|\mut[\thethat]{2}(x)-\muso{2}(x)\bigr|\Bigr),
        \end{aligned}
    \end{equation*}
    since $\pdens\le\Ldens$ by \cref{ass:bounded-density}. Taking the expectation with respect to $X$, conditionally on $\Dn$, we obtain $\EE_{X}\Bigl[\bigl|\covh(X)-\covs(X)\bigr|\ \Bigm|\ \Dn\Bigr]\le\Ldens\,\norm{\mub_{\thethat}-\mus}_{\Lone}\ \xrightarrow{\ \PP\ }\ 0$ by \eqref{eq:f-cv}. So, asymptotically, our coverage $\covh(X)$ tends to $\covs(X)$ in probability. This proves item~4 and concludes the proof of Theorem~\ref{thm:coverage-soft-full}. For the proof of \cref{thm:coverage-soft}, item~1 is item~1 of \cref{thm:coverage-soft-full}, where the equality holds for all $x\in\X$ under \cref{ass:oracle}. Item~2 of \cref{thm:coverage-soft} follows from item~4 of \cref{thm:coverage-soft-full}, applied with $\Lambda=n^{-\gamma}$, by \eqref{eq:thm-coverage}

\end{proof}

\subsection{Hard-constrained problem}
\label{app:coverage-hard}

The constraint of Problem \eqref{eq:pb-hard} only enforces the coverage level $1-\alpha$ on the training sample.
We now show that the coverage of the learned interval on a new observation $(x,y)\sim P$ is controlled as well.
We denote by $\thethat$ the parameter returned by the CCP algorithm with $\Dn$ when it stops\footnote{In practice, we stop the CCP algorithm when $\Vert \thetk{k+1}-\thetk{k}\Vert_{\Thet}\le \epsilon_{\text{tol}}$ for a given tolerance $\epsilon_{\text{tol}}$.}, and by $\Chat$ the corresponding interval. Our result comes in two parts: we first show that an inflated interval has coverage close to the target $1-\alpha$ with an assumption on the function class of the learned intervals.

\begin{assumption}[Bounded learned functions on an event]
\label{ass:balls}
There exist a deterministic class $\Gcl$ of pairs $(g_1,g_2)$ of functions $\X \rightarrow \R$, independent of the sample $\Dn$ and of $n$, such that for all $\delta\in(0,1)$ there is an event $\Egood$, with $\PP(\Egood)\ge1-\delta/2$ over the draw of $\Dn$ for $n\ge n_{\delta}$, on which $(\mut[\thethat]{1},\mut[\thethat]{2})\in\Gcl$. In addition, for every sample $S$, $\Rad(\Fcl_{\muc}) + \Rad(\Fcl_{\muw})\le C/\sqrt{n}$ where $\Fcl_{\muc}=\{\frac{1}{2}(g_1+g_2):(g_1,g_2)\in\Gcl\}$, $\Fcl_{\muw}=\{\frac{1}{2}(g_2-g_1):(g_1,g_2)\in\Gcl\}$ and $C$ is a deterministic constant independent of $S$ and of $n$.
\end{assumption}

\noindent Then, we prove this is also true for the original intervals if the additional \cref{ass:density} holds.

\begin{theorem}[Coverage on unseen data for CCP learned functions]
\label{thm:coverage-hard-general}
Let $\alpha\in(0,1)$, $t=\lfloor\alpha n\rfloor+1$ and $\delta\in(0,1)$.
Assume \cref{ass:fixed-center,ass:reg,ass:balls}, and let the CCP algorithm be initialized at a feasible point $\thetk{0}$. Then for any $n \ge n_{\delta}$ the following results hold:
\begin{enumerate}
    \item[(i)] For any $\gamma>0$, with probability at least $1-\delta$ over the draw of $\Dn$,
    \begin{equation}
        \label{eq:thm-gamma}
        \PP\bigl(\score_{\thethat}(X,\TV)\le\gamma\,\big|\,\Dn\bigr)
        \ \ge\ 1-\alpha-\frac{2\,C}{\gamma\sqrt{n}}-3\sqrt{\frac{\log(4/\delta)}{2n}}.
    \end{equation}
    Equivalently, the left-hand side is the coverage $\PP\bigl(Y\in\Chat_{\gamma}(X)\,\big|\,\Dn\bigr)$ of the $\gamma$-inflated interval \\$\Chat_{\gamma}(x)=\ctr(x)+\bigl[\mut[\thethat]{1}(x)-\gamma,\ \mut[\thethat]{2}(x)+\gamma\bigr]$.
    \item[(ii)] If, in addition, \cref{ass:density} holds, then with probability at least $1-\delta$ over the draw of $\Dn$,
    \begin{equation}
        \label{eq:thm-final}
        \PP\bigl(Y\in\Chat(X)\,\big|\,\Dn\bigr)
        \ \ge\ 1-\alpha-4\sqrt{\Ldens\,C}\;n^{-1/4}-3\sqrt{\frac{\log(4/\delta)}{2n}}.
    \end{equation}
\end{enumerate}
\end{theorem}

\begin{proof}
First observe that Assumption \ref{ass:reg} only appears to ensure that the iterate at which the CCP algorithm stops is feasible. Now, since $(X,Y)$ is independent of $\Dn$, the quantity of interest is
\begin{equation*}
    \PP\bigl(Y\in\Chat(X)\,\big|\,\Dn\bigr)=\EE\bigl[\ind{\score_{\thethat}(X,\TV)\le0}\,\big|\,\Dn\bigr],
\end{equation*}
whereas the constraint of Problem \eqref{eq:pb-hard} controls the corresponding empirical mean over the sample: since $\thethat$ is feasible by Lemma~\ref{lem:ccp-hard-feasible} with \cref{ass:reg} if $\thetk{0}$ feasible, at most $t-1=\lfloor\alpha n\rfloor$ training scores are positive, so that
\begin{equation}
    \label{eq:train-cov}
    \frac{1}{n}\sum_{i=1}^{n}\ind{\score_{\thethat}(z_i)\le0}\ \ge\ 1-\frac{\lfloor\alpha n\rfloor}{n}\ \ge\ 1-\alpha.
\end{equation}
Our main tool to relate the two is the Rademacher generalization bound of \citet[Theorem~3.3]{mohri2018}, which bounds the expectation of a function $g(z)$ by its empirical mean over $\Ssamp:=\Dn$, uniformly over a class $\mathcal{G}$ of $[0,1]$-valued functions, up to the complexity term $2\Rad(\mathcal{G})$. For our particular problem, there are two points that deserve careful attention. First, the Rademacher generalization bound requires a deterministic class of functions, while we want to consider the learned score $\score_{\thethat}$ which depends on $\Dn$. Second, for the choice of the function class, the natural one would be $g(z)=\ind{\score(z)\le0}$. However, we need to control $\Rad(\mathcal{G})$ by the Rademacher complexity of the class of score functions, itself controlled by those of the classes of learned functions, and this is not convenient for indicator functions, which are discontinuous.\\
For the former, we will use \cref{ass:balls} such that on an event $\Egood$ with probability greater than $1-\delta/2$, the learned score $\score_{\thethat}$ actually lies inside a fixed deterministic class of functions. Then, we handle the latter with the margin loss of \citet[Definition~5.5]{mohri2018}, which gives a generalization bound on an event $\Fev$ with a probability that we specify to be greater than $1-\delta/2$. Finally, by a union bound on these two events we get the desired result. We therefore proceed in three steps: we replace the indicator by a Lipschitz surrogate and relate the surrogate to the coverage with the Rademacher complexity of a deterministic class of score functions on an event $\Fev$ (Step~1), then show that the learned score function lies in a deterministic class of functions on an event $\Egood$ and derive a bound on its Rademacher complexity (Step~2), which gives part~(i), and finally remove the parameter $\gamma$ under \cref{ass:density} for part~(ii) (Step~3).

\paragraph{Step 1: Generalization bound for deterministic function class.}

For two functions $\mu_1,\mu_2$ on $\X$, we write $\score_{\mu_1,\mu_2}(x,\tv)=\max\bigl(\mu_1(x)-\tv,\ \tv-\mu_2(x)\bigr)$, so that $\score_{\thet}=\score_{\mut[\thet]{1},\mut[\thet]{2}}$. With the notations of Assumption \ref{ass:balls}, we then define the class of score functions
\begin{equation*}
    \Scl=\Bigl\{\score_{\mu_1,\mu_2}:\ (\mu_1,\mu_2)\in\Gcl\Bigr\},
\end{equation*}
which is deterministic and does not depend on $\Dn$. Now, 
following the margin loss of \citet[Definition~5.5]{mohri2018}, for $\gamma>0$ we consider the surrogate of the indicator function
\begin{equation*}
    \Psig(\upsilon)=
    \begin{cases}
        1 & \text{if } \upsilon\le0,\\
        1-\upsilon/\gamma & \text{if } 0<\upsilon<\gamma,\\
        0 & \text{if } \upsilon\ge\gamma,
    \end{cases}
\end{equation*}
which is $1/\gamma$-Lipschitz and satisfies
\begin{equation}
    \label{eq:sandwich}
    \ind{\upsilon\le0}\ \le\ \Psig(\upsilon)\ \le\ \ind{\upsilon\le\gamma}\qquad\text{for all }\upsilon\in\R.
\end{equation}
Let $\Lcl_{\gamma}=\bigl\{z\mapsto1-\Psig(\score(z)):\ \score\in\Scl\bigr\}$, a class of $[0,1]$-valued functions.
Since $z_1,\ldots,z_n$ are i.i.d.\ with the same distribution as $(X,\TV)$ (Assumption~\ref{ass:fixed-center}), \citet[Theorem~3.3]{mohri2018} applied to $\Lcl_{\gamma}$ at confidence level $\delta/2$ shows that, on an event $\Fev$ of probability at least $1-\delta/2$, for all $\score\in\Scl$,
\begin{equation*}
    \EE\bigl[1-\Psig(\score(X,\TV))\bigr]\ \le\ \frac{1}{n}\sum_{i=1}^{n}\bigl(1-\Psig(\score(z_i))\bigr)+2\Rad(\Lcl_{\gamma})+3\sqrt{\frac{\log(4/\delta)}{2n}},
\end{equation*}
that is,
\begin{equation*}
    \EE\bigl[\Psig(\score(X,\TV))\bigr]\ \ge\ \frac{1}{n}\sum_{i=1}^{n}\Psig(\score(z_i))-2\Rad(\Lcl_{\gamma})-3\sqrt{\frac{\log(4/\delta)}{2n}}.
\end{equation*}
As $u\mapsto1-\Psig(u)$ is $1/\gamma$-Lipschitz, Talagrand's contraction lemma \citep[Lemma~5.7]{mohri2018} ensures that for any $\ell$-Lipschitz function $\Psi:\R\to\R$ and any class $\mathcal{G}$ of real-valued functions,
\begin{equation*}
    \Rad(\Psi\circ\mathcal{G})\le\ell\,\Rad(\mathcal{G}).
\end{equation*}
This gives $\Rad(\Lcl_{\gamma})\le\frac{1}{\gamma}\Rad(\Scl)$. Hence, on $\Fev$, for all $\score\in\Scl$,
\begin{equation}
    \label{eq:uniform}
    \EE\bigl[\Psig(\score(X,\TV))\bigr]\ \ge\ \frac{1}{n}\sum_{i=1}^{n}\Psig(\score(z_i))-\frac{2}{\gamma}\Rad(\Scl)-3\sqrt{\frac{\log(4/\delta)}{2n}}.
\end{equation}

\paragraph{Step 2: Part~(i).}
On $\Fev$, the bound \eqref{eq:uniform} holds uniformly over $\Scl$, and it can be combined with the event $\Egood$ from \cref{ass:balls} for $n\ge n_{\delta}$: on $\Egood\cap\Fev$, we have $\score_{\thethat}\in\Scl$ and since any function in $\Scl$ writes $\score_{\mu_1,\mu_2}(x,\tv)=\max\bigl(\mu_1(x)-\tv,\ \tv-\mu_2(x)\bigr)=\vert\tv-\muc\vert-\muw$, by sub-additivity of the supremum and because $\vert\cdot\vert$ is $1$-Lipschitz, we have on $\Egood$:
\begin{equation}
\label{eq:rad-score}
    \Rad(\Scl) \le \Rad(\Fcl_{\muc}) + \Rad(\Fcl_{\muw}) \le \frac{C}{\sqrt{n}}.
\end{equation}
\eqref{eq:uniform} can then be applied to $\score_{\thethat}$. Since $(X,Y)$ is independent of $\Dn$, the expectation on the left-hand side then becomes an expectation conditional on $\Dn$.
The two events $\Egood$ and $\Fev$ both depend on the sample and need not be independent, but the union bound does not require independence: $\PP(\Egood\cap\Fev)=1-\PP(\Egood^{c}\cup\Fev^{c})\ \ge\ 1-\PP(\Egood^{c})-\PP(\Fev^{c})$. By Step~1, $\PP(\Fev^{c})\le\delta/2$ and by Step~2, $\PP(\Egood^{c})\le\delta/2$ for $n \ge n_{\delta}$. Hence $\PP(\Egood\cap\Fev)\ge1-\delta$. On $\Egood\cap\Fev$, we thus obtain
\begin{align}
    \PP\bigl(\score_{\thethat}(X,\TV)\le\gamma\,\big|\,\Dn\bigr)
    &=\EE\bigl[\ind{\score_{\thethat}(X,\TV)\le\gamma}\,\big|\,\Dn\bigr]\nonumber\\
    &\ge\EE\bigl[\Psig(\score_{\thethat}(X,\TV))\,\big|\,\Dn\bigr]
    &&\text{by \eqref{eq:sandwich}}\nonumber\\
    &\ge\frac{1}{n}\sum_{i=1}^{n}\Psig(\score_{\thethat}(z_i))-\frac{2}{\gamma}\Rad(\Scl)-3\sqrt{\frac{\log(4/\delta)}{2n}}
    &&\text{by \eqref{eq:uniform}}\nonumber\\
    &\ge\frac{1}{n}\sum_{i=1}^{n}\ind{\score_{\thethat}(z_i)\le0}-\frac{2}{\gamma}\Rad(\Scl)-3\sqrt{\frac{\log(4/\delta)}{2n}}
    &&\text{by \eqref{eq:sandwich}}\nonumber\\
    &\ge1-\alpha-\frac{2}{\gamma}\Rad(\Scl)-3\sqrt{\frac{\log(4/\delta)}{2n}}
    &&\text{by \eqref{eq:train-cov}}\nonumber\\
    &\ge1-\alpha-\frac{2\,C}{\gamma\sqrt{n}}-3\sqrt{\frac{\log(4/\delta)}{2n}}
    &&\text{by \eqref{eq:rad-score}}
    \label{eq:degraded}
\end{align}

\paragraph{Step 3: Removing $\gamma$.}
Suppose now that Assumption~\ref{ass:density} holds and fix $\gamma>0$. 
For every $x\in\X$
\begin{equation*}
    \bigl\{\tv\in\R:\ 0<\score_{\thethat}(x,\tv)\le\gamma\bigr\}
    \ \subseteq \ \bigl\{\tv\in \bigl[\mut[\thethat]{1}(x)-\gamma,\ \mut[\thethat]{1}(x)\bigr)\cup\bigl(\mut[\thethat]{2}(x),\ \mut[\thethat]{2}(x)+\gamma\bigr]\bigr\},
\end{equation*}
Denote by $\Ivset_{\gamma}(x):= \bigl[\mut[\thethat]{1}(x)-\gamma,\ \mut[\thethat]{1}(x)\bigr)\cup\bigl(\mut[\thethat]{2}(x),\ \mut[\thethat]{2}(x)+\gamma\bigr]$, which is the union of two intervals of length $\gamma$.
Since $(X,\TV)$ is independent of $\Dn$, Assumption~\ref{ass:density} gives
\begin{equation*}
    \PP\bigl(0<\score_{\thethat}(X,\TV)\le\gamma\,\big|\,\Dn\bigr)
    \ \le\ \int_{\X}\Bigl(\int_{\Ivset_{\gamma}(x)}\pdens_{\TV\mid X=x}(\tv)\,\mathrm{d}\tv\Bigr)P_X(\mathrm{d}x)
    \ \le\ 2\Ldens\gamma.
\end{equation*}
Moreover,
\begin{align*}
    \PP\bigl(0<\score_{\thethat}(X,\TV)\le\gamma\,\big|\,\Dn\bigr)
    &=1-\PP\bigl(\{\score_{\thethat}(X,\TV)\le0\}\cup\{\score_{\thethat}(X,\TV)>\gamma\}\,\big|\,\Dn\bigr)\\
    &\ge1-\PP\bigl(\score_{\thethat}(X,\TV)\le0\,\big|\,\Dn\bigr)-\PP\bigl(\score_{\thethat}(X,\TV)>\gamma\,\big|\,\Dn\bigr)\\
    &=\PP\bigl(\score_{\thethat}(X,\TV)\le\gamma\,\big|\,\Dn\bigr)-\PP\bigl(\score_{\thethat}(X,\TV)\le0\,\big|\,\Dn\bigr),
\end{align*}
so that
\begin{align*}
    \PP\bigl(\score_{\thethat}(X,\TV)\le0\,\big|\,\Dn\bigr)
    &\ge\ \PP\bigl(\score_{\thethat}(X,\TV)\le\gamma\,\big|\,\Dn\bigr)
    - \PP\bigl(0<\score_{\thethat}(X,\TV)\le\gamma\,\big|\,\Dn\bigr)\\
    &\ge\ \PP\bigl(\score_{\thethat}(X,\TV)\le\gamma\,\big|\,\Dn\bigr)-2\Ldens\gamma.
\end{align*}
Combining this with \eqref{eq:degraded}, we get that for any fixed $\gamma>0$, with probability at least $1-\delta$,
\begin{equation}
    \label{eq:before-opt}
    \PP\bigl(Y\in\Chat(X)\,\big|\,\Dn\bigr)
    \ \ge\ 1-\alpha-\frac{2\,C}{\gamma\sqrt{n}}-2\Ldens\gamma-3\sqrt{\frac{\log(4/\delta)}{2n}}.
\end{equation}
This holds for any $\gamma>0$, and we choose the value $\gamma^{\star}$ which balances the two terms depending on $\gamma$: $\frac{C}{\gamma^{\star}\sqrt{n}}=\Ldens\gamma^{\star} \Longleftrightarrow \gamma^{\star}=\sqrt{\frac{C}{\Ldens}}\;n^{-1/4}$.
Since $C$ is a deterministic constant and is independent of $n$, $\gamma^{\star}$ is deterministic, so that \eqref{eq:before-opt} can indeed be applied with $\gamma=\gamma^{\star}$. For this choice, $\frac{2\,C}{\gamma^{\star}\sqrt{n}}+2\Ldens\gamma^{\star}=4\Ldens\gamma^{\star}=4\sqrt{\Ldens\,C}\;n^{-1/4}$, and \eqref{eq:before-opt} becomes \eqref{eq:thm-final}.
\end{proof}

\begin{remark}[Exact coverage without \cref{ass:density}]
    \label{rem:true-coverage}
    Part~(i) only controls a degraded notion of coverage, in which the score is allowed to exceed $0$ by at most $\gamma$. Without the density assumption, there are two ways to turn it into a guarantee on the coverage itself: either report the inflated interval $\Chat_{\gamma}$, or replace the constraint of Problem \eqref{eq:pb-hard} by $\sigt\{\score_{\thet}(x_i,\tv_i):\ i\in\intset{n}\}\le-\gamma$.
    In the latter case, the proof applies with the surrogate $u\mapsto\Psi_{\gamma}(u+\gamma)$ in place of $\Psi_{\gamma}$, and the lower bound \eqref{eq:thm-gamma} then holds for $\PP\bigl(Y\in\Chat(X)\,\big|\,\Dn\bigr)$.
\end{remark}

\medskip

We now show that Theorem~\ref{thm:coverage-hard-general} applies to centered and non-centered intervals with a constant $C$ independent of $n$.

\begin{corollary}[Coverage on unseen data for centered and non-centered learned functions]
\label{cor:coverage-hard-intervals}
    Let $\alpha\in(0,1)$, $t=\lfloor\alpha n\rfloor+1$ and $\delta\in(0,1)$.
Assume \cref{ass:fixed-center,ass:kernel}, and let the CCP algorithm be initialized at $\thetk{0}=\hat{\hw}\,\thetbar$, where $\hat{\hw}=\sigt\{|\tv_i|:\ i\in\intset{n}\}$ and $\thetbar$ as in \cref{ass:const-band}. Then for any $n \ge \tfrac{2}{\alpha^2}\log(2/\delta)$ the following results hold for $\thethat$ the parameter returned by the CCP algorithm formulated with either centered or non-centered intervals:
\begin{enumerate}
    \item[(i)] There exist constants $\rad_{\Low},\,\rad_{\Up}$ independent of $n$ such that for any $\gamma>0$ and with probability at least $1-\delta$ over the draw of $\Dn$,  
    \begin{equation*}
        \PP\bigl(\score_{\thethat}(X,\TV)\le\gamma\,\big|\,\Dn\bigr)
        \ \ge\ 1-\alpha-\frac{2\,(\rad_{\Low}+\rad_{\Up})}{\gamma\sqrt{n}}-3\sqrt{\frac{\log(4/\delta)}{2n}}.
    \end{equation*}
    Equivalently, the left-hand side is the coverage $\PP\bigl(Y\in\Chat_{\gamma}(X)\,\big|\,\Dn\bigr)$ of the $\gamma$-inflated interval \\$\Chat_{\gamma}(x)=\ctr(x)+\bigl[\mut[\thethat]{1}(x)-\gamma,\ \mut[\thethat]{2}(x)+\gamma\bigr]$.
    \item[(ii)] If, in addition, \cref{ass:density} holds, then with probability at least $1-\delta$ over the draw of $\Dn$,
    \begin{equation*}
        \PP\bigl(Y\in\Chat(X)\,\big|\,\Dn\bigr)
        \ \ge\ 1-\alpha-4\sqrt{\Ldens\,(\rad_{\Low}+\rad_{\Up})}\;n^{-1/4}-3\sqrt{\frac{\log(4/\delta)}{2n}}.
    \end{equation*}
\end{enumerate}
\end{corollary}

\begin{proof}
    To apply Theorem~\ref{thm:coverage-hard-general}, we first verify that centered and non-centered intervals satisfy all the required assumptions:
    \begin{itemize}
        \item Assumptions \ref{ass:reg} and \ref{ass:finite-dim} are automatically satisfied by the centered and non-centered intervals.
        \item As in the proof of \cref{thm:convergence-hard}, following Proposition~\ref{prop:constant-functions}(i) and (ii) with \cref{ass:kernel}, we define 
        \begin{equation*}
            \thetbar=
            \begin{cases}
                \bigl(\alphabar_{\Low}\alphabar_{\Low}^{\top},\ \alphabar_{\Up}\alphabar_{\Up}^{\top}\bigr) & \text{for centered intervals},\\
                \bigl(-\alphabar_{\Low},\ 2\,\alphabar_{\Up}\alphabar_{\Up}^{\top}\bigr) & \text{for non-centered intervals}.
            \end{cases}
        \end{equation*}
        This implies that for all $i\in\intset{n}$, $\mut[\hw\thetbar]{1}(x_i)=-\hw$ and $\mut[\hw\thetbar]{2}(x_i)=\hw$, which in turn gives $\score_{\hw\thetbar}(x_i,\tv_i)=\max(-\hw-\tv_i,\ \tv_i-\hw)=|\tv_i|-\hw$, so $\sigt\{\score_{\hw\thetbar}(x_i,\tv_i)\}=\hat{\hw}-\hw\le0$. As a consequence, if $\hw\ge\hat{\hw}$ and with \cref{ass:finite-dim}, then $\hw\thetbar$ is feasible for Problem \eqref{eq:pb-hard}, and in particular $\thetk{0}=\hat{\hw}\,\thetbar$ is feasible.
        \item Assumption \ref{ass:balls} requires several ingredients. First, the width term of $\dcu{0}(\hw\thetbar)$ equals $2\bw\hw$, and $\Reg(\hw\thetbar)$ is the sum of the regularizations of the two learned functions, which are bounded by Proposition~\ref{prop:constant-functions} with $\kappa=\hw$ (centered) or $\kappa=2\hw$ (non-centered). This yields $\dcu{0}(\hw\thetbar)\le\uzbar(\hw)$, where
    \begin{equation*}
        \uzbar(\hw)=
        \begin{cases}
            2\bw\hw+\displaystyle\sum_{\bullet\in\{\Low,\Up\}}\bigl(\lamone[\bullet]\cnorm{\bullet}^{2}\,\hw+\lamtwo[\bullet]\cnorm{\bullet}^{4}\,\hw^{2}\bigr) & \text{for centered intervals},\\[3mm]
            2\bw\hw+\lamg\cnorm{\Low}^{2}\,\hw^{2}+2\lamone[\Up]\cnorm{\Up}^{2}\,\hw+4\lamtwo[\Up]\cnorm{\Up}^{4}\,\hw^{2} & \text{for non-centered intervals},
        \end{cases}
    \end{equation*}
    and $\uzbar$ is increasing in $\hw$ and does not depend on $n$ nor on the sample. Second, by Lemma~\ref{lem:good-event} under \cref{ass:fixed-center} such that the $\tv_i$ are i.i.d., the event $\Egood=\bigl\{\hat{\hw}\le\qa\bigr\}$ satisfies $\PP(\Egood)\ge1-\delta/2$ for any $n \ge \tfrac{2}{\alpha^2}\log(2/\delta)$. The last part is then to exhibit the constant $C$ for each interval type. On $\Egood$:
    \begin{itemize}
        \item By Lemma~\ref{lem:ccp-hard-feasible}, $\dcu{0}(\thethat)\le\dcu{0}(\thetk{0})=\dcu{0}(\hat{\hw}\,\thetbar)\le\uzbar(\hat{\hw})\le\uzbar(\qa)$ because $\uzbar$ is increasing.
        \item For centered intervals, $\thethat=(\hat{\Amat}_{\Low},\hat{\Amat}_{\Up})$ and for $\bullet\in\{\Low,\Up\}$, $\Regf{\hat{\Amat}_{\bullet}}\le\Reg(\thethat)\le\dcu{0}(\thethat)\le\uzbar(\qa)$ because $\bigl(\mut[\thethat]{1}(x_i),\mut[\thethat]{2}(x_i)\bigr)\in\Mset$. Proposition~\ref{prop:class-bounded-reg}(i) with $B=\uzbar(\qa)$ then gives $\fc{1}\in\Fcl_{\Aop,\rad_{\Low}}$ and $\fc{2}\in\Fcl_{\Aop,\rad_{\Up}}$, with radii $\rad_{\bullet}=\min\Bigl(\frac{\uzbar(\qa)}{\lamone[\bullet]},\ \sqrt{\frac{\uzbar(\qa)}{\lamtwo[\bullet]}}\Bigr)$ independent of the sample and of $n$. We deduce from Lemma~\ref{lem:rademacher} (c) that 
        \begin{equation*}
            \Rad(\Scl) \le \Rad(\Fcl_{\muc,\rad_\Low,\rad_\Up}) + \Rad(\Fcl_{\muw,\rad_\Low,\rad_\Up}) \le \frac{\rad_{\Low}+\rad_{\Up}}{\sqrt{n}}:=\frac{C}{\sqrt{n}}.
        \end{equation*}
        \item For non-centered intervals, $\thethat=(\hat{\alphav}_{\Low},\hat{\Amat}_{\Up})$ and $\Regf{\hat{\alphav}_{\Low}}\le\uzbar(\qa)$, $\Regf{\hat{\Amat}_{\Up}}\le\uzbar(\qa)$ because $\bigl(\mut[\thethat]{1}(x_i),\mut[\thethat]{2}(x_i)\bigr)\in\Mset$. Proposition~\ref{prop:class-bounded-reg}(i) and (ii) yields $\fc{1}\in\Fcl_{\rkhsel,\rad_{\Low}}$ and $\fc{2}\in\Fcl_{\Aop,\rad_{\Up}}$ with $\rad_{\Low}=\sqrt{\frac{\uzbar(\qa)}{\lamg}}$, $
            \rad_{\Up}=\min\Bigl(\frac{\uzbar(\qa)}{\lamone[\Up]},\ \sqrt{\frac{\uzbar(\qa)}{\lamtwo[\Up]}}\Bigr)$ such that by Lemma~\ref{lem:rademacher} (d)
        \begin{equation*}
            \Rad(\Scl) \le \Rad(\Fcl_{\muc,\rad_\Low,\rad_\Up}) + \Rad(\Fcl_{\muw,\rad_\Low,\rad_\Up}) \le \frac{\rad_{\Low}+\rad_{\Up}}{\sqrt{n}}:=\frac{C}{\sqrt{n}}.
        \end{equation*}
    \end{itemize}
    \end{itemize}
    Finally, \Cref{thm:coverage-hard} is item~(ii) of \cref{cor:coverage-hard-intervals}, where the initialization $\thetk{0}=\hat{\hw}\,\thetbar$ is the interval with constant endpoints $-\hat{\hw}$ and $\hat{\hw}$ on the sample
\end{proof}

\section{Technical lemmas}
\label{app:lemmas}

\subsection{Results on \texorpdfstring{\kSoSname{}}{kSoS} and \texorpdfstring{\RKHSname{}}{RKHS} functions}
\label{app:lemmas-ksos}

We will state the results in this section in a generic sense with kernel $\kernel$ with RKHS $\Hk$, kernel matrix $\Kmat=\Vfac^{\top}\Vfac$ and empirical feature map $\Phib$.

\begin{lemma}[Rademacher complexity of \kSoSname{} and \RKHSname{} functions]
\label{lem:rademacher}
Let $\kernel$ be a kernel on $\X$ with RKHS $\Hk$ and canonical feature map $\fmap$, and let $\rad>0$.
\begin{enumerate}
    \item[(a)] The class $\Fcl_{\Aop,\rad}=\bigl\{\ffun{\Aop}:\ \Aop\in\SpsdOp{\Hk},\ \fro{\Aop}\le\rad\bigr\}$ satisfies, for any $x_1,\ldots,x_n\in\X$,
    \begin{equation*}
        \Rad(\Fcl_{\Aop,\rad})\le\frac{\rad}{n}\sqrt{\sum_{i=1}^{n}\kernel(x_i,x_i)^{2}}, \qquad \text{see \citet[Theorem~5]{marteauferey2020nonparametric}}.
    \end{equation*}
    \item[(b)] The class $\Fcl_{\rkhsel,\rad}=\bigl\{\gfun{\rkhsel}:\ \rkhsel\in\Hk,\ \norm{\rkhsel}_{\Hk}\le\rad\bigr\}$ satisfies, for any $x_1,\ldots,x_n\in\X$,
    \begin{equation*}
        \Rad(\Fcl_{\rkhsel,\rad})\le\frac{\rad}{n}\sqrt{\sum_{i=1}^{n}\kernel(x_i,x_i)}, \qquad \text{see \citet[Theorem~6.12]{mohri2018}}.
    \end{equation*}
\end{enumerate}
In particular, if $\kernel(x,x)=1$ for all $x\in\X$, both are bounded by $\rad/\sqrt{n}$. In this case, we also derive, by sub-additivity of the supremum, the following useful bounds on the Rademacher complexity of the interval mean and half-width functions:
\begin{enumerate}
    \item[(c)] For centered intervals, the function classes $\Fcl_{\muc,\rad_1,\rad_2}=\bigl\{\muc=\frac{1}{2}(\ffun{\Aopu}-\ffun{\Aopl}):\ (\ffun{\Aopl},\ffun{\Aopu})\in\Fcl_{\Aopl,\rad_1}\times\Fcl_{\Aopu,\rad_2}\bigr\}$ and $\Fcl_{\muw,\rad_1,\rad_2}=\bigl\{\muw=\frac{1}{2}(\ffun{\Aopu}+\ffun{\Aopl}):\ (\ffun{\Aopl},\ffun{\Aopu})\in\Fcl_{\Aopl,\rad_1}\times\Fcl_{\Aopu,\rad_2}\bigr\}$
    satisfy, for any $x_1,\ldots,x_n\in\X$,
    \begin{equation*}
        \Rad(\Fcl_{\muc,\rad_1,\rad_2})\le\frac{\rad_1+\rad_2}{2\,\sqrt{n}}, \quad
        \Rad(\Fcl_{\muw,\rad_1,\rad_2})\le\frac{\rad_1+\rad_2}{2\,\sqrt{n}}.
    \end{equation*}
    \item[(d)] For non-centered intervals, the function classes $\Fcl_{\muc,\rad_1,\rad_2}=\bigl\{\muc=\gfun{\rkhsel_{\Low}} + \frac{1}{2}\ffun{\Aopu}:\ (\gfun{\rkhsel_{\Low}},\ffun{\Aopu})\in\Fcl_{\rkhsel_{\Low},\rad_1}\times\Fcl_{\Aopu,\rad_2}\bigr\}$ and $\Fcl_{\muw,\rad_1,\rad_2}=\bigl\{\muw=\frac{1}{2}\ffun{\Aopu}:\ \ffun{\Aopu}\in\Fcl_{\Aopu,\rad_2}\bigr\}$
    satisfy, for any $x_1,\ldots,x_n\in\X$,
    \begin{equation*}
        \Rad(\Fcl_{\muc,\rad_1,\rad_2})\le\frac{2\,\rad_1+\rad_2}{2\,\sqrt{n}},\quad
        \Rad(\Fcl_{\muw,\rad_1,\rad_2})\le\frac{\rad_2}{2\,\sqrt{n}}.
    \end{equation*}
    where for consistency with the centered intervals we index $\Fcl_{\muw,\rad_1,\rad_2}$ with $\rad_1$ even if it does not depend on it.
\end{enumerate}
\end{lemma}

Now we will exhibit several useful properties of the \kSoSname{} and \RKHSname{} function spaces. Let us start by defining first,
\begin{equation*}
    \Oop=\Sop^{*}\Vfac^{\top}(\Vfac\Vfac^{\top})^{-1}:\R^{\rk}\to\Hk,
    \qquad\text{where}\qquad
    \Sop^{*}\bs{\beta}=\sum_{i=1}^{n}\beta_i\,\fmap(x_i).
\end{equation*}
By \citet[Proposition~3]{marteauferey2020nonparametric}, $\Oop^{*}\Oop=\Id_{\rk}$, $\Oop\Oop^{*}$ is the orthogonal projection onto the span of $\fmap(x_1),\ldots,\fmap(x_n)$, $\Phib(x)=\Oop^{*}\fmap(x)$, $\Oop$ is an isometry and $\Oop^{*}$ is a contraction. We then have the following Lemma which yields properties between finite- and infinite-dimensional representations of \kSoSname{} and \RKHSname{} functions.

\begin{lemma}[Finite- and infinite-dimensional representation equivalence]
\label{lem:finite-infinite}
With $\Oop$ and $\Oop^{*}$ defined above, we have:
\begin{enumerate}
    \item[(i)] For a \kSoSname{} function $\ffin{\Amat}$, $\Amat\in\Spsd{\rk}$, consider the infinite-dimensional operator $\Aop=\Oop\Amat\Oop^{*}\in\SpsdOp{\Hk}$. Then $\forall x \in\X$, $\ffun{\Aop}(x)=\ffin{\Amat}(x)$ and $\fro{\Aop}=\fro{\Amat}$.
    \item[(ii)] For a \kSoSname{} function $\ffun{\Aop}$, $\Aop\in\SpsdOp{\Hk}$, consider the matrix $\Amat=\Oop^{*}\Aop\Oop\in\Spsd{\rk}$. Then, $\forall x_i,\, i\in \intset{n}$, $\ffin{\Amat}(x_i)=\ffun{\Aop}(x_i)$, $\fro{\Amat}\le\fro{\Aop}$ and $\nuc{\Amat}\le\nuc{\Aop}$.
    \item[(iii)] For a \RKHSname{} function $\gfin{\alphav}$, $\alphav\in\R^{\rk}$, consider the RKHS function $\rkhsel=\Oop\alphav\in\Hk$. Then $\forall x \in\X$, $\gfun{\rkhsel}(x)=\gfin{\alphav}(x)$ and $\norm{\rkhsel}_{\Hk}=\norm{\alphav}_{2}$.
    \item[(iv)] For a \RKHSname{} function $\gfun{\rkhsel}$, $\rkhsel\in\Hk$, consider the vector $\alphav=\Oop^{*}\rkhsel\in\R^{\rk}$. Then, $\forall x_i,\, i\in \intset{n}$, $\gfin{\alphav}(x_i)=\gfun{\rkhsel}(x_i)$ and $\norm{\alphav}_{2}\le\norm{\rkhsel}_{\Hk}$.
\end{enumerate}
\end{lemma}
\begin{proof}\leavevmode
\begin{enumerate}
    \item[(i)] Let $\Aop=\Oop\Amat\Oop^{*}\in\SpsdOp{\Hk}$. Since $\Phib(x)=\Oop^{*}\fmap(x)$,
    \begin{equation*}
        \ffin{\Amat}(x)=\ip{\Oop^{*}\fmap(x)}{\Amat\,\Oop^{*}\fmap(x)}=\ipH{\fmap(x)}{\Aop\fmap(x)}=\ffun{\Aop}(x),
    \end{equation*}
    and, since $\Oop^{*}\Oop=\Id_{\rk}$, $\fro{\Aop}^{2}=\Tr(\Oop\Amat\Oop^{*}\Oop\Amat\Oop^{*})=\Tr(\Amat^{2})=\fro{\Amat}^{2}$.
    \item[(ii)] Let $\Amat=\Oop^{*}\Aop\Oop\in\Spsd{\rk}$. Since $\Oop\Oop^{*}\fmap(x_i)=\fmap(x_i)$,
    \begin{equation*}
        \ffun{\Aop}(x_i) = \ipH{\Oop\Oop^{*}\fmap(x_i)}{\Aop\Oop\Oop^{*}\fmap(x_i)}=\ip{\Oop^{*}\fmap(x_i)}{\Amat\,\Oop^{*}\fmap(x_i)}=\ffin{\Amat}(x_i),
    \end{equation*}
    and, since $\Oproj=\Oop\Oop^{*}$ is an orthogonal projection, $\fro{\Amat}^2=\Tr(\Oop^{*}\Aop\Oop\Oop^{*}\Aop\Oop)=\Tr(\Oproj\Aop\Oproj \Aop)=\fro{\Oproj\Aop\Oproj}^2\le\fro{\Aop}^2$. Similarly, $\nuc{\Amat}=\Tr(\Oop^{*}\Aop\Oop)=\Tr(\Aop^{\frac{1}{2}}\Oproj\Aop^{\frac{1}{2}}) \le \Tr(\Aop^{\frac{1}{2}}\Aop^{\frac{1}{2}})=\Tr(\Aop)=\nuc{\Aop}$ because $0\preceq \Oproj\preceq\mathrm{Id}_{\Hk}$.
    \item[(iii)] Let $\rkhsel=\Oop\alphav\in\Hk$. Then $\gfin{\alphav}(x)=\ip{\Oop^{*}\fmap(x)}{\alphav}=\ipH{\fmap(x)}{\rkhsel}=\gfun{\rkhsel}(x)$, and $\norm{\rkhsel}_{\Hk}=\norm{\alphav}_{2}$ since $\Oop$ is an isometry.
    \item[(iv)] Let $\alphav=\Oop^{*}\rkhsel\in\R^{\rk}$. Then $\gfun{\rkhsel}(x_i)=\ipH{\Oop\Oop^{*}\fmap(x_i)}{\rkhsel}=\ip{\Oop^{*}\fmap(x_i)}{\alphav}=\gfin{\alphav}(x_i)$, and, since $\Oop^{*}$ is a contraction, $\norm{\alphav}_{2}=\norm{\Oop^{*}\rkhsel}_{2}\le\norm{\rkhsel}_{\Hk}$.
\end{enumerate}
    
\end{proof}

\medskip
\noindent The next proposition states, for each function type, how to build a function that is constant on the sample.

\begin{proposition}[Constant \kSoSname{} and \RKHSname{} functions]
    \label{prop:constant-functions}
    Assume \cref{ass:kernel}. Consider a \kSoSname{} function $\ffin{\Amat}$, $\Amat\in\Spsd{\rk}$ and a \RKHSname{} function $\gfin{\alphav}$, $\alphav\in\R^{\rk}$, built on $\Phib$, with regularizations $\Regf{\Amat}=\lamone\nuc{\Amat}+\lamtwo\fro{\Amat}^{2}$, $\lamone\ge0$, $\lamtwo>0$ and $\Regf{\alphav}=\lamg\norm{\alphav}_{2}^{2}$, $\lamg>0$, respectively. Then there exist $\alphabar\in\R^{\rk}$ and a constant $\cnorm{}<\infty$ such that
    \begin{enumerate}
        \item[(i)] For $\kappa\ge0$, the parameter $\Amat=\kappa\,\alphabar\alphabar^{\top}\in\Spsd{\rk}$ satisfies $\ffin{\Amat}(x_i)=\kappa$ for all $i\in\intset{n}$, and $\Regf{\Amat}\le\lamone\cnorm{}^{2}\,\kappa+\lamtwo\cnorm{}^{4}\,\kappa^{2}$.
        \item[(ii)] For $\kappa\in\R$, the parameter $\alphav=\kappa\,\alphabar$ satisfies $\gfin{\alphav}(x_i)=\kappa$ for all $i\in\intset{n}$, and $\Regf{\alphav}\le\lamg\cnorm{}^{2}\,\kappa^{2}$.
    \end{enumerate}
\end{proposition}
\begin{proof}\leavevmode
Take $\chi\in C_c^\infty(\R^d)$ with $\chi\equiv1$ on $\X$. By \cref{ass:kernel}, we use the Matérn kernel, and on $\R^d$ the Matérn RKHS is norm-equivalent to $H^{\nu+d/2}(\R^d)$ such that $\chi$ is in the RKHS on $\R^d$. Its restriction $\omegabar=\chi|_{\X}\equiv1$ is in the RKHS of $\kernel|_{\X\times\X}$, with $\norm{\omegabar}_{\Hk}\le\norm{\chi}<\infty$.
Consider now $\alphabar=\Oop^{*}\omegabar\in\R^{\rk}$, the finite-dimensional representation of $\omegabar$. Since $\Oop\Oop^{*}\fmap(x_i)=\fmap(x_i)$, the reproducing property gives, for all $i\in\intset{n}$,
\begin{equation}
    \label{eq:w-one}
    \ip{\Phib(x_i)}{\alphabar}
    =\ipH{\Oop\Oop^{*}\fmap(x_i)}{\omegabar}
    =\omegabar(x_i)=1,
    \qquad\text{and}\qquad
    \norm{\alphabar}\le\norm{\omegabar}_{\Hk}=\cnorm{},
\end{equation}
where the inequality holds by Lemma~\ref{lem:finite-infinite}~(iv).
\begin{enumerate}
    \item[(i)] By \eqref{eq:w-one}, $\ffin{\Amat}(x_i)=\kappa\,\ip{\Phib(x_i)}{\alphabar}^{2}=\kappa$. The matrix $\kappa\,\alphabar\alphabar^{\top}$ has rank at most one, so $\nuc{\Amat}=\fro{\Amat}=\kappa\norm{\alphabar}^{2}$, and $\norm{\alphabar}\le\cnorm{}$ gives the bound on $\Regf{\Amat}$.
    \item[(ii)] By \eqref{eq:w-one}, $\gfin{\alphav}(x_i)=\kappa\,\ip{\Phib(x_i)}{\alphabar}=\kappa$, and $\Regf{\alphav}=\lamg\kappa^{2}\norm{\alphabar}^{2}\le\lamg\cnorm{}^{2}\,\kappa^{2}$.
\end{enumerate}
\end{proof}
\medskip
\noindent Finally, we highlight in which ball of Lemma~\ref{lem:rademacher} a function with bounded regularization lies. Note that Assumption \ref{ass:kernel} is not needed.

\begin{proposition}[Class of \kSoSname{} and \RKHSname{} functions with bounded regularization]
\label{prop:class-bounded-reg}
Consider a \kSoSname{} function $\ffin{\Amat}$, $\Amat\in\Spsd{\rk}$ and a \RKHSname{} function $\gfin{\alphav}$, $\alphav\in\R^{\rk}$, built on $\Phib$, with regularizations $\Regf{\Amat}=\lamone\nuc{\Amat}+\lamtwo\fro{\Amat}^{2}$, $\lamone\ge0$, $\lamtwo>0$ and $\Regf{\alphav}=\lamg\norm{\alphav}_{2}^{2}$, $\lamg>0$, respectively.
\begin{enumerate}
    \item[(i)] Let $B\ge0$. If $\Regf{\Amat}\le B$, then $\ffin{\Amat}\in\Fcl_{\Aop,\rad}$ on $\Hk$, where $\rad=\min\bigl(B/\lamone,\ \sqrt{B/\lamtwo}\bigr)$ with the convention $B/\lamone=+\infty$ if $\lamone=0$.
    \item[(ii)] Let $B\ge0$. If $\Regf{\alphav}\le B$, then $\gfin{\alphav}\in\Fcl_{\rkhsel,\rad}$ on $\Hk$, with $\rad=\sqrt{B/\lamg}$.
\end{enumerate}
\end{proposition}

\begin{proof}\leavevmode
\begin{enumerate}
    \item[(i)] Since $\fro{\Amat}\le\nuc{\Amat}$ for $\Amat\in\Spsd{\rk}$, $\Regf{\Amat}\le B$ gives $\lamone\fro{\Amat}\le B$ and $\lamtwo\fro{\Amat}^{2}\le B$, that is, $\fro{\Amat}\le\rad$.
    Let $\Aop=\Oop\Amat\Oop^{*}\in\SpsdOp{\Hk}$. By Lemma~\ref{lem:finite-infinite}~(i), $\forall x\in\X$, $\ffin{\Amat}(x)=\ffun{\Aop}(x)$ and $\fro{\Aop}^{2}=\fro{\Amat}^{2}\le\rad^{2}$. Hence $\ffin{\Amat}=\ffun{\Aop}\in\Fcl_{\Aop,\rad}$.
    \item[(ii)] $\Regf{\alphav}\le B$ gives $\norm{\alphav}_{2}\le\rad$. Let $\rkhsel=\Oop\alphav\in\Hk$. By Lemma~\ref{lem:finite-infinite}~(iii), $\forall x\in\X$, $\gfin{\alphav}(x)=\gfun{\rkhsel}(x)$ and $\norm{\rkhsel}_{\Hk}=\norm{\alphav}_{2}\le\rad$. Hence $\gfin{\alphav}=\gfun{\rkhsel}\in\Fcl_{\rkhsel,\rad}$.
\end{enumerate}
\end{proof}

\subsection{Additional technical lemmas}
\label{app:lemmas-additional}

\begin{lemma}
    \label{lem:good-event}
For $\alpha\in(0,1)$ and a real-valued random variable $\TV$ define $\qa=\min\bigl\{\hw\ge0:\ \PP\bigl(|\TV|>\hw\bigr)\le\alpha/2\bigr\}$ the $1-\frac{\alpha}{2}$ quantile of $|\TV|$. Assume that we observe a sample $\tv_1,\ldots,\tv_n$ of i.i.d. realizations of $\TV$ and set $\hat{\hw}=\sigt\{|\tv_i|:\ i\in\intset{n}\}$ for $t = \lfloor\alpha n\rfloor +1$. Then the event $\Eqa=\bigl\{\hat{\hw}\le\qa\bigr\}$ satisfies $\PP(\Eqa)\ge1-e^{-n\alpha^{2}/2}$.
\end{lemma}

\begin{proof}
Let $\Nexc=\#\{i\in\intset{n}:\ |\tv_i|>\qa\}$. Since $\hat{\hw}$ is the $t$-th largest $|\tv_i|$, $\hat{\hw}>\qa$ if and only if $\Nexc\ge t$, and $t>\alpha n$.
The $\tv_i$ are i.i.d.\ with the distribution of $\TV$, so $\Nexc$ is binomial with parameters $n$ and $p_{\alpha}=\PP(|\TV|>\qa)\le\alpha/2$. Hence $\hat{\hw}>\qa$ implies $\Nexc-np_{\alpha}>\alpha n/2$, and Hoeffding's inequality gives $\PP(\Eqa^{c})\le e^{-2(\alpha n/2)^{2}/n}=e^{-n\alpha^{2}/2}$.
\end{proof}

\begin{lemma}[Properties of the conditional risk and of the oracle]
\label{lem:oracle-properties}
Assume \cref{ass:bounded-density}, and let $M_0$, $b_0$ and $b_1$ be the constants defined before Theorem~\ref{thm:coverage-soft-full}. Then, for all $x\in\X$, the following statements hold.
\begin{enumerate}
    \item[(i)] $\crisk\bigl(x,\nuv^{\star}(x)\bigr)\le\crisk\bigl(x,(0,0)\bigr)=\lampin\,\tau\,\EE\bigl[\TV^{2}\mid X=x\bigr]\le M_0$.
    \item[(ii)] For all $\nuv\in\Mset$, $\crisk(x,\nuv)\ge\bw\bigl(b_0\norm{\nuv}_{1}-b_1\bigr)$.
    \item[(iii)] $\norm{\nuv^{\star}(x)}_{1}\le\frac{1}{b_0}\bigl(b_1+\frac{M_0}{\bw}\bigr)$, that is, $\nuv^{\star}(x)$ lies in the compact set $\bar K=\bigl\{\nuv\in\Mset:\ \norm{\nuv}_{1}\le\frac{1}{b_0}\bigl(b_1+\frac{M_0}{\bw}\bigr)\bigr\}$.
    \item[(iv)] If moreover \cref{ass:oracle} holds, then $|\muso{i}(x)|<\Vmax$ for $i\in\{1,2\}$.
\end{enumerate}
\end{lemma}

\begin{proof}
Fix $x\in\X$ and recall that $\crisk(x,\nuv)=\bw(\nu_2-\nu_1)+\lampin\,\EE\bigl[\pinball\bigl((\TV-\nu_1)(\TV-\nu_2)\bigr)\,\big|\,X=x\bigr]$, where the pinball term is non-negative, and that $|\TV|\le\Vmax$ almost surely by \cref{ass:bounded-density}.
\begin{enumerate}
    \item[(i)] Since $(0,0)\in\Mset$ and $\nuv^{\star}(x)$ minimizes $\crisk(x,\cdot)$ over $\Mset$, $\crisk\bigl(x,\nuv^{\star}(x)\bigr)\le\crisk\bigl(x,(0,0)\bigr)=\lampin\,\EE\bigl[\pinball(\TV^{2})\mid X=x\bigr]=\lampin\,\tau\,\EE\bigl[\TV^{2}\mid X=x\bigr]\le\lampin\,\tau\,\Vmax^{2}=M_0$.
    \item[(ii)] We distinguish the two types of intervals. For centered intervals, since $\nu_1\le0\le\nu_2$ for $\nuv\in\Mset$, $\crisk(x,\nuv)\ge\bw(\nu_2-\nu_1)=\bw\bigl(|\nu_1|+|\nu_2|\bigr)=\bw\norm{\nuv}_{1}$, so that the inequality holds with $b_0=1$ and $b_1=0$. For non-centered intervals, we have $\crisk(x,\nuv)\ge\bw\max\Bigl(\nu_2-\nu_1,\ |\nu_1|-\Vmax-\frac{\bw}{4\lampin\tau}\Bigr)$. Indeed, for non-crossing intervals ($\nu_1\le\nu_2$), the bound $\crisk(x,\nuv)\ge\bw(\nu_2-\nu_1)$ is immediate from $\pinball\ge 0$. It remains to show that $\crisk(x,\nuv)\ge\bw\Bigl(|\nu_1|-\Vmax-\frac{\bw}{4\lampin\tau}\Bigr)$. If $|\nu_1|\le\Vmax$, the right-hand side is negative while $\crisk(x,\nuv)\ge 0$, so the bound holds trivially. Otherwise, consider two cases:
            \begin{enumerate}
                \item \emph{$\nu_1>\Vmax$.} Let $u=\nu_1-\Vmax>0$. Since $\nu_2\ge\nu_1>\Vmax\ge\TV$ a.s., we have $(\TV-\nu_1)(\TV-\nu_2)=(\nu_1-\TV)(\nu_2-\TV)\ge u^{2}>0$ a.s., so $\pinball\bigl((\TV-\nu_1)(\TV-\nu_2)\bigr)\ge\tau u^{2}$ a.s. Therefore, $\crisk(x,\nuv)\ge\lampin\tau u^{2}
                    =\bw u-\frac{\bw^{2}}{4\lampin\tau}+\lampin\tau\Bigl(u-\frac{\bw}{2\lampin\tau}\Bigr)^{2}
                    \ge\bw\Bigl(u-\frac{\bw}{4\lampin\tau}\Bigr)$.
                \item \emph{$\nu_1<-\Vmax$.} Let $u=-\nu_1-\Vmax=|\nu_1|-\Vmax>0$.
                \begin{itemize}
                    \item If $\nu_2\ge-\Vmax$, then $\nu_2-\nu_1\ge-\Vmax-\nu_1=u$, so $\crisk(x,\nuv)\ge\bw(\nu_2-\nu_1)\ge\bw u>\bw\bigl(u-\frac{\bw}{4\lampin\tau}\bigr)$.
                    \item If $\nu_1\le\nu_2<-\Vmax$, let $v=-\nu_2-\Vmax>0$, so that $u\ge v>0$ and $\nu_2-\nu_1=u-v$. Since $\TV\ge-\Vmax$ a.s., we have $(\TV-\nu_1)(\TV-\nu_2)\ge u v\ge v^{2}>0$ a.s., hence $\pinball\bigl((\TV-\nu_1)(\TV-\nu_2)\bigr)\ge\tau v^{2}$ a.s. Therefore,$\crisk(x,\nuv)\ge\bw(u-v)+\lampin\tau v^{2}
                        =\bw u-\frac{\bw^{2}}{4\lampin\tau}+\lampin\tau\Bigl(v-\frac{\bw}{2\lampin\tau}\Bigr)^{2}
                        \ge\bw\Bigl(u-\frac{\bw}{4\lampin\tau}\Bigr)$.
                \end{itemize}
            \end{enumerate}
            Combining both cases establishes the inequality $\crisk(x,\nuv)\ge\bw\max\Bigl(\nu_2-\nu_1,\ |\nu_1|-\Vmax-\frac{\bw}{4\lampin\tau}\Bigr)$.
        Therefore, since $\nu_2-\nu_1\ge0$,
        \begin{align*}
            \norm{\nuv}_{1}=|\nu_1|+|\nu_2|
            &\le2|\nu_1|+(\nu_2-\nu_1)
            =(\nu_2-\nu_1)+2\Bigl(|\nu_1|-\Vmax-\frac{\bw}{4\lampin\tau}\Bigr)+2\Bigl(\Vmax+\frac{\bw}{4\lampin\tau}\Bigr)\\
            &\le3\max\Bigl(\nu_2-\nu_1,\ |\nu_1|-\Vmax-\frac{\bw}{4\lampin\tau}\Bigr)+2\Bigl(\Vmax+\frac{\bw}{4\lampin\tau}\Bigr)\\
            &\le\frac{3}{\bw}\,\crisk(x,\nuv)+2\Bigl(\Vmax+\frac{\bw}{4\lampin\tau}\Bigr),
        \end{align*}
        hence $\crisk(x,\nuv)\ge\frac{\bw}{3}\norm{\nuv}_{1}-\frac{2\bw}{3}\Bigl(\Vmax+\frac{\bw}{4\lampin\tau}\Bigr)=\bw\Bigl(\frac{1}{3}\norm{\nuv}_{1}-\frac{2}{3}\Bigl(\Vmax+\frac{\bw}{4\lampin\tau}\Bigr)\Bigr)$,
        so that the inequality holds with $b_0=\frac{1}{3}$ and $b_1=\frac{2}{3}\bigl(\Vmax+\frac{\bw}{4\lampin\tau}\bigr)$.
    \item[(iii)] By (i) and (ii) applied at $\nuv=\nuv^{\star}(x)$, $\bw\bigl(b_0\norm{\nuv^{\star}(x)}_{1}-b_1\bigr)\le\crisk\bigl(x,\nuv^{\star}(x)\bigr)\le M_0$, that is $\norm{\nuv^{\star}(x)}_{1}\le\frac{1}{b_0}\Bigl(b_1+\frac{M_0}{\bw}\Bigr)$.
    \item[(iv)] Under \cref{ass:oracle}, $\nuv^{\star}(x)$ lies in the interior of $\Mset$, so that both partial derivatives of $\crisk(x,\cdot)$ vanish at $\nuv^{\star}(x)$.
    We use the expressions \eqref{eq:dc-dnu1}--\eqref{eq:dc-dnu2} of these derivatives, and write $\mathds{1}^{\star}=\ind{\muso{1}(x)\le\TV\le\muso{2}(x)}$.
    \begin{itemize}
        \item Suppose by contradiction that $\muso{2}(x)\ge\Vmax$. Then $\mathds{1}^{\star}=\ind{\muso{1}(x)\le\TV}$ almost surely, and if $\TV\ge\muso{1}(x)$, $(\tau-\mathds{1}^{\star})\bigl(\TV-\muso{1}(x)\bigr)=(\tau-1)\bigl(\TV-\muso{1}(x)\bigr)\le0$, while if $\TV<\muso{1}(x)$, $(\tau-\mathds{1}^{\star})\bigl(\TV-\muso{1}(x)\bigr)=\tau\bigl(\TV-\muso{1}(x)\bigr)\le0$.
        Hence $\EE\bigl[(\tau-\mathds{1}^{\star})(\TV-\muso{1}(x))\mid X=x\bigr]\le0$, and by \eqref{eq:dc-dnu2}, $\frac{\partial\crisk}{\partial\nu_2}\bigl(x,\nuv^{\star}(x)\bigr)\ge\bw>0$, which cannot be equal to $0$: contradiction.
        \item Suppose by contradiction that $\muso{1}(x)\le-\Vmax$. Then $\mathds{1}^{\star}=\ind{\TV\le\muso{2}(x)}$ almost surely, and if $\TV\le\muso{2}(x)$, $(\tau-\mathds{1}^{\star})\bigl(\TV-\muso{2}(x)\bigr)=(\tau-1)\bigl(\TV-\muso{2}(x)\bigr)\ge0$, while if $\TV>\muso{2}(x)$, $(\tau-\mathds{1}^{\star})\bigl(\TV-\muso{2}(x)\bigr)=\tau\bigl(\TV-\muso{2}(x)\bigr)\ge0$.
        Hence $\EE\bigl[(\tau-\mathds{1}^{\star})(\TV-\muso{2}(x))\mid X=x\bigr]\ge0$, and by \eqref{eq:dc-dnu1}, $\frac{\partial\crisk}{\partial\nu_1}\bigl(x,\nuv^{\star}(x)\bigr)\le-\bw<0$, which cannot be equal to $0$: contradiction.
    \end{itemize}
    Therefore $-\Vmax<\muso{1}(x)\le\muso{2}(x)<\Vmax$, that is $|\muso{i}(x)|<\Vmax$ for $i\in\{1,2\}$.
\end{enumerate}
\end{proof}

\end{document}